\documentclass[letterpaper]{article}
\usepackage{latexml}
\iflatexml
\usepackage{amsmath,amssymb,booktabs,graphicx,cancel,listings}
\else
\usepackage[paperwidth=612bp,paperheight=792bp,margin=0pt]{geometry}
\usepackage{pdfpages}
\usepackage{natbib}
\usepackage{atbegshi}
\fi
\usepackage{hyperref}
\iflatexml\else
\usepackage{bookmark}
\fi
\hypersetup{pdftitle={Sequence-Level Score Centering Stabilizes Off-Policy LLM Reinforcement Learning},pdfauthor={Ruixiang Zhang},pdfsubject={Sequence-level score centering (SeqSC) for sequence-level RL under training-inference mismatch},pdfkeywords={reinforcement learning, LLM post-training, training-inference mismatch, score centering, importance sampling, optional stopping},pdflang={en},pdfdisplaydoctitle=true,pdfpagemode=UseOutlines,pdfstartview={FitH},bookmarksnumbered=false,hidelinks}
\newif\ifprintbib
\printbibfalse
\newif\ifdropshipout
\dropshipoutfalse
\newcounter{sheet}
\iflatexml\else
\makeatletter
\AtBeginShipout{\ifdropshipout\AtBeginShipoutDiscard\else\stepcounter{sheet}\@ifundefined{seqsc@sheet@\the\value{sheet}}{}{\AtBeginShipoutUpperLeft{\@nameuse{seqsc@sheet@\the\value{sheet}}}}\fi}
\makeatother
\input{links}
\fi
\begin{document}
\iflatexml
\providecommand{\htmlClass}[2]{#2}
\title{Sequence-Level Score Centering Stabilizes  Off-Policy LLM Reinforcement Learning}
\author{\href{https://x.com/onloglogn}{Ruixiang Zhang}\\Apple\\\href{mailto:ruixiangz@apple.com}{ruixiangz@apple.com}}
\date{}
\maketitle
\begin{abstract}
Numerical differences between rollout and training engines introduce \emph{drift} into language model reinforcement learning (RL) policy gradients. \textbf{Score centering (SC)} cancels this drift at the token level, where each step independently subtracts the expected score under the sampler. Sequence-level RL methods instead weight an entire response by one bounded importance ratio, enabling mixture-of-experts (MoE) training without routing replay, yet token-level SC leaves substantial drift because each token also shifts that sequence ratio. We introduce \textbf{\emph{sequence-level score centering} (SeqSC)}, which cancels this drift for sequence-level RL by subtracting each token's expected weighted score. Replacing post-hoc bounds with optional stopping on a mean-one running ratio keeps those expected weights in closed form at every prefix, making centering exact for any policy and sampler. Applied to three sequence-level RL methods (Seq-TIS, GSPO, and TOPR), SeqSC trains Qwen3 models from 4B to 30B with \textbf{zero collapses} under quantized, noisy, and stale samplers. Across fifteen mismatch settings, it improves mean evaluation accuracy over SC by 14.6 points for Seq-TIS, 12.7 points for GSPO, and 6.6 points for TOPR. On Qwen3-30B-A3B without routing replay, SeqSC achieves the highest evaluation accuracy and reduces the training steps needed to match SC by roughly half at no extra per-step cost, enabling fast, stable MoE RL post-training.
\end{abstract}
  
\begin{figure}[t]
\centering
\includegraphics[width=\linewidth,alt={SeqSC stabilizes sequence-level RL, improves evaluation accuracy, and reduces 30B MoE training steps.}]{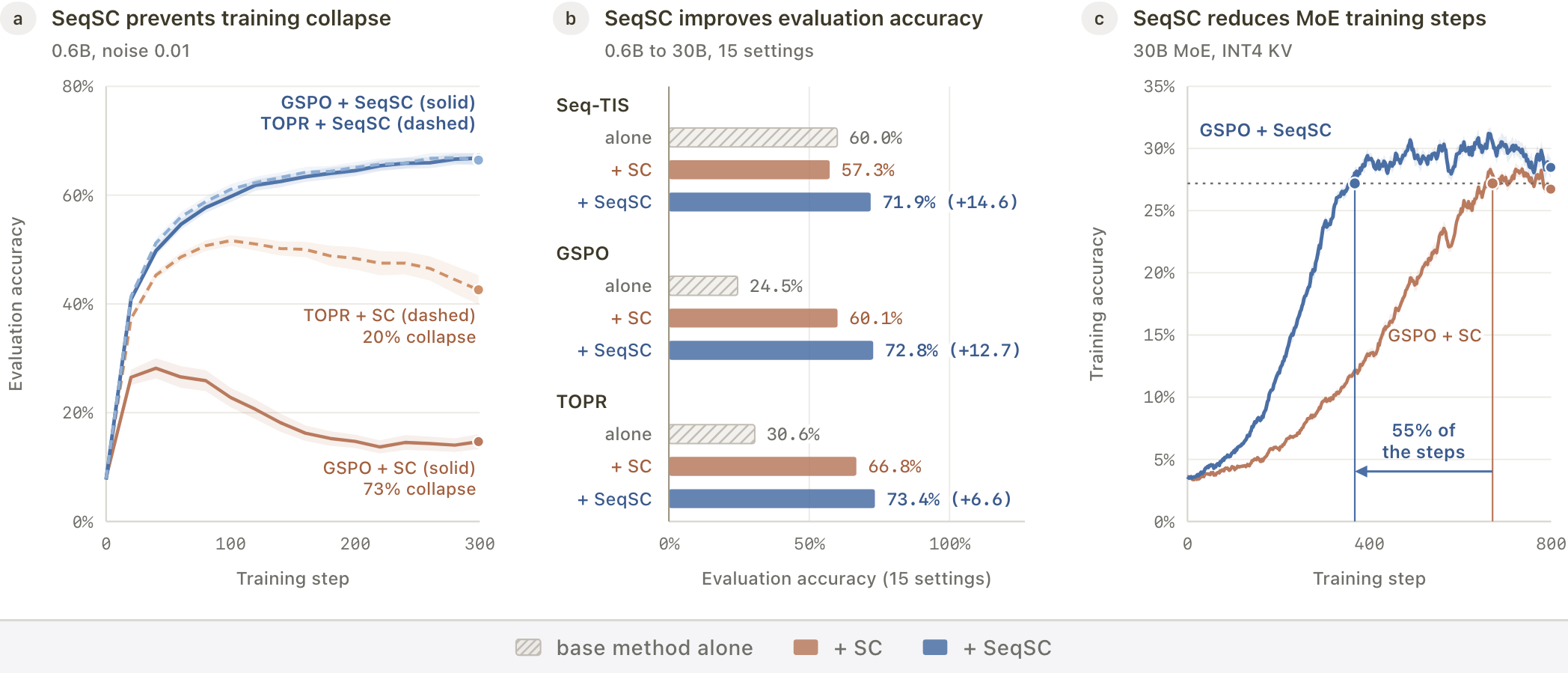}
\caption{\textbf{SeqSC stabilizes sequence-level RL, improves evaluation accuracy, and reduces 30B MoE training steps.} \textbf{(a)}~Evaluation accuracy on Qwen3-0.6B under weight noise (\(\sigma = 0.01\); \(\pm 1\) standard error; solid GSPO, dashed TOPR), where token-level SC collapses and SeqSC trains stably. \textbf{(b)}~Mean evaluation accuracy across fifteen mismatch settings for Seq-TIS, GSPO, and TOPR alone, with SC, and with SeqSC (gains over + SC in parentheses). \textbf{(c)}~Mean training accuracy on Qwen3-30B-A3B without routing replay (INT4 KV), reaching GSPO + SC's final accuracy in 55\% of the training steps.}\label{fig-headline}
\end{figure}
 
\section{Introduction}\label{sec-intro}

Reinforcement learning (RL) post-training of large language models (LLMs) separates rollout generation from gradient computation: an inference engine samples responses at high throughput, while a training engine evaluates log-probabilities and updates model parameters. In practice, the two engines never produce identical token distributions. Differences arise from quantized weights or low-precision KV caches~(\hyperlink{ref-flashrl}{Liu et~al., 2025b}; \hyperlink{ref-fp8_rl}{Qiu et~al., 2026}; \hyperlink{ref-jet_rl}{Xi et~al., 2026}), kernel and precision mismatches~(\hyperlink{ref-speed_kills_stability}{Liu et~al., 2025a}; \hyperlink{ref-fp16_rl}{Qi et~al., 2025}), divergent expert routing in mixture-of-experts (MoE) models~(\hyperlink{ref-r3}{Ma et~al., 2026}), and asynchronous policy staleness~(\hyperlink{ref-areal}{Fu et~al., 2025}; \hyperlink{ref-pipelineRL}{Piché et~al., 2025}). Even small training-inference mismatch can destabilize policy optimization. \hyperlink{ref-score_centering}{Marek \& Ryabinin (2026}) traced this instability to \emph{drift}, a reward-independent bias in the expected policy gradient that pushes the trained policy toward or away from the sampler, and showed that score centering (SC) removes this drift completely when tokens carry no weight or independent per-token importance weights.

Large-scale RL systems, however, increasingly weight responses at the sequence level. Because rewards are assigned to complete responses rather than individual tokens, sequence-level methods weight every token in a rollout by a single bounded function of the sequence importance ratio. Group Sequence Policy Optimization (GSPO) masks rollouts whose geometric-mean importance ratio leaves a narrow band, stabilizing Qwen3 and large MoE RL training without the memory and communication overhead of routing replay~(\hyperlink{ref-gspo}{Zheng et~al., 2025b}; \hyperlink{ref-qwen3}{Yang et~al., 2025}). Likewise, Tapered Off-Policy REINFORCE (TOPR) and sequence-level truncated importance sampling (Seq-TIS) clip the sequence importance ratio at an upper bound~(\hyperlink{ref-topr}{Le~Roux et~al., 2025}; \hyperlink{ref-verl_rollout_correction}{verl contributors, 2026}), and DeepSeek-V3.2 filters off-policy negative responses using a sequence-level threshold~(\hyperlink{ref-deepseek_v32}{DeepSeek-AI, 2025}).

Applying token-level score centering to these sequence-level methods leaves substantial drift. When every token in a response shares one sequence-level weight, choosing a token at step \(t\) affects both its own score \(\nabla_\theta \log p_\theta(y_t \mid y_{<t})\) and the final weight of the response. Canceling drift at step \(t\) therefore requires each candidate token's expected final weight over all future continuations, whereas token-level SC treats the response weight as fixed and misses its correlation with the token score. Under mild sampler noise on Qwen3-0.6B (\hyperref[fig-headline]{Figure~1}a), this remaining drift causes GSPO + SC and TOPR + SC to collapse at rates of 73\% and 20\%, whereas exact token-level SC trains without collapse.

Our key observation is that sequence-level bounds retain closed-form expected weights at every prefix when post-hoc bounding at the end of generation is replaced with sequential \emph{optional stopping}. An unclipped sequence importance ratio is a product of mean-one token factors under the sampler, forming a martingale along the response: given any prefix and candidate next token, the expected final ratio over all future continuations equals the updated prefix ratio. Bounding the completed ratio after generation breaks this property because later tokens can cross the bound and alter earlier tokens' weights retroactively. If we instead track a mean-one running ratio along the response and stop updating it the first time it leaves the bound, either masking out-of-bound suffixes at zero or clipping them at the stopped ratio, optional stopping~(\hyperlink{ref-wald_sprt}{Wald, 1945}; \hyperlink{ref-williams_martingales}{Williams, 1991}) keeps every candidate token's expected weight in closed form at the prefix.

Based on this principle, we introduce \emph{sequence-level score centering} (SeqSC), which cancels drift for sequence-level RL by subtracting each token's expected weighted score in closed form. Each sequence-level RL method maps directly to its SeqSC counterpart using its own ratio scale, bound, and boundary behavior. In \hyperref[thm-exact]{Theorem~1}, we prove that SeqSC eliminates drift for every policy, every sampler, and any source of mismatch while recovering standard SC at the token level. SeqSC reads the same top-\(k\) sampler log-probabilities logged for SC and adds no extra per-step cost, keeping step time within 1\% of SC on Qwen3-30B-A3B.

Applied to three sequence-level RL methods (Seq-TIS, GSPO, and TOPR), SeqSC trains Qwen3 models from 4B to 30B and every quantized sampler from 0.6B to 30B with zero collapses (\hyperref[fig-collapse]{Figure~4}). Across fifteen mismatch settings (\hyperref[fig-headline]{Figure~1}b and \hyperref[tab-main]{Table~2}), it improves mean evaluation accuracy over SC by 14.6, 12.7, and 6.6 points for Seq-TIS, GSPO, and TOPR, with TOPR + SeqSC reaching the highest overall accuracy (73.4\%). On Qwen3-30B-A3B without routing replay (\hyperref[fig-headline]{Figure~1}c and \hyperref[fig-speed]{Figure~6}), GSPO + SeqSC achieves the best evaluation accuracy (54.8\%) and reduces the training steps needed to match GSPO + SC by roughly half.

\section{Preliminaries}\label{sec-background}
 
\subsection{Policy Gradient Drift and Score Centering}\label{sec-drift}

Suppose we generate a rollout \(y = (y_1, \dots, y_T)\) of length \(T \le L\) from an inference sampler \(q\) and update a language model policy \(p = p_\theta\) on a trainer. At token position \(t\) after prefix \(y_{<t}\), let \(q_t(v) = q(v \mid y_{<t})\) and \(p_t(v) = p_\theta(v \mid y_{<t})\) denote the next-token distributions over vocabulary tokens \(v\), \(r_t(v) = p_t(v) / q_t(v)\) the token importance ratio, \(s_t(v) = \nabla_\theta \log p_t(v)\) the score function, and \(\bar{s}_t = \sum_v q_t(v)\, s_t(v)\) the expected score under the sampler.

\phantomsection\label{sec-notation}\noindent\textbf{Core Notation.} Prefix \(y_{<t} = (y_1,\dots,y_{t-1})\);  token ratio \(r_t(v) = p_t(v)/q_t(v)\);  sequence ratio \(r(y) = \prod_{t=1}^{T} r_t(y_t)\);  token score \(s_t(v) = \nabla_\theta \log p_t(v)\);  sampler mean score \(\bar{s}_t = \sum_v q_t(v) s_t(v)\);  rollout advantage \(A\).

On-policy (\(q = p\)), the expected score vanishes at every prefix because \(\sum_v p_t(v)\, s_t(v) = \nabla_\theta \sum_v p_t(v) = 0\). Under training-inference mismatch (\(q \ne p\)), however, tokens are sampled from \(q_t\), where \(\bar{s}_t\) is generally nonzero. For any rollout advantage \(A\), conditioning on prefix \(y_{<t}\) splits token \(t\)'s expected update over the remaining rollout \(y_{\ge t} \sim q\) via the covariance identity:

\begin{equation}
\mathbb{E}_q\!\big[A\, s_t(y_t) \,\big|\, y_{<t}\big] \;=\; \htmlClass{tc-driftcoral}{\underbrace{\mathbb{E}_q[A \mid y_{<t}]\; \bar{s}_t}_{\text{drift}}} \;+\; \htmlClass{tc-signalteal}{\underbrace{\mathrm{Cov}_q\!\big(A,\, s_t(y_t) \,\big|\, y_{<t}\big)}_{\text{signal}}}.
\tag{1}\label{eq-drift}
\end{equation}

Only the covariance signal reflects how token choice \(y_t\) affects reward; under a constant advantage \(A\)~(\hyperlink{ref-score_centering}{Marek \& Ryabinin, 2026}), this signal vanishes and an unbiased update has zero expectation, making constant-advantage expectation a direct test for mismatch drift. Since \(\bar{s}_t = -\nabla_\theta \mathcal{H}(q_t, p_t)\) is the negative gradient of the cross-entropy \(\mathcal{H}(q_t, p_t)\), drift pulls \(p_\theta\) toward \(q\) at prefixes with positive expected advantage and pushes it away where expected advantage is negative. Centering advantages across a prompt group (as in GRPO~(\hyperlink{ref-grpo}{Shao et~al., 2024})) does not cancel this bias because \(\mathbb{E}_q[A \mid y_{<t}]\) is generally nonzero once a partial prefix \(y_{<t}\) is fixed~(\hyperlink{ref-score_centering}{Marek \& Ryabinin, 2026}).

Score centering (SC) removes this bias by subtracting \(\bar{s}_t\) from every token's score so that the centered score has zero mean under \(q_t\) at every prefix:

\begin{equation}
\mathbb{E}_q\!\big[A\, \big(s_t(y_t) - \bar{s}_t\big) \,\big|\, y_{<t}\big] \;=\; \htmlClass{tc-driftcoral}{\mathbb{E}_q[A \mid y_{<t}]\; \cancel{\big(\bar{s}_t - \bar{s}_t\big)}} \;+\; \htmlClass{tc-signalteal}{\mathrm{Cov}_q\!\big(A,\, s_t(y_t) \,\big|\, y_{<t}\big)}.
\tag{2}\label{eq-sc}
\end{equation}

We call a centering rule \emph{exact} when its expected update vanishes under any constant advantage \(A\) for every policy \(p_\theta\) and every sampler \(q\). Evaluating \(\bar{s}_t\) requires only the sampler's next-token probabilities at each prefix, which can be approximated accurately from top-\(k\) logged probabilities (\hyperref[sec-topk_ablation]{Appendix~B.2}).

\subsection{Token-Level and Sequence-Level Methods}\label{sec-weights}

All policy-gradient methods we consider take a common importance-weighted and centered form. For a rollout \(y\) with advantage \(A\), the parameter update is

\begin{equation}
\hat{g} \;=\; A \sum_{t=1}^{T} \big(\, w_t\, s_t(y_t) \;-\; c_t \,\big),
\tag{3}\label{eq-form}
\end{equation}

where \(w_t\) is the importance weight on position \(t\) and \(c_t\) is its centering term. A \emph{base method} specifies \(w_t\) and is run either alone (\(c_t = 0\)) or with a centering term \(c_t\); centering is exact whenever \(\mathbb{E}_q[w_t\, s_t(y_t) \mid y_{<t}] = \mathbb{E}_q[c_t \mid y_{<t}]\) at every prefix.

At the token level, importance weights depend only on the current step, such as \(w_t = 1\) in unweighted REINFORCE or \(w_t = \min(r_t(y_t), 2)\) in truncated importance sampling (TIS)~(\hyperlink{ref-tis}{Yao et~al., 2025}; \hyperlink{ref-cispo}{MiniMax, 2025}). In this paper, we focus on three sequence-level RL methods, where every token in \(y\) shares a single bounded weight built from the sequence importance ratio \(r(y) = \prod_{t=1}^{T} r_t(y_t)\)~(\hyperlink{ref-stabilizing_rl}{Zheng et~al., 2025a}). Seq-TIS~(\hyperlink{ref-topr}{Le~Roux et~al., 2025}; \hyperlink{ref-verl_rollout_correction}{verl contributors, 2026}) clips \(r(y)\) at \(2\) on all rollouts. GSPO~(\hyperlink{ref-gspo}{Zheng et~al., 2025b}) normalizes for length via \(r(y)^{1/T}\) and \emph{masks} rollouts (\(w_t = 0\)) outside \([\ell, h]\) under PPO's one-sided pessimistic rule~(\hyperlink{ref-ppo}{Schulman et~al., 2017}), checking \(h\) for \(A \ge 0\) and \(\ell\) for \(A < 0\). TOPR~(\hyperlink{ref-topr}{Le~Roux et~al., 2025}) clips \(r(y)\) at \(1\) on negative-advantage rollouts while leaving positive rollouts unweighted (\(w_t = 1\) for \(A \ge 0\)). Related off-policy and MoE RL methods are surveyed in \hyperref[sec-related]{Appendix~F}.

\section{Why Sequence-Level Weights Break Score Centering}\label{sec-limit}

\textbf{Token-level SC leaves covariance drift under sequence-level weights.} Standard score centering is exact for token-level methods, yet fails when every token in a response shares one sequence-level weight \(w(y)\). Applying token-level SC directly to a sequence-level method multiplies each centered token score by the realized weight \(w(y)\), setting \(c_t = w(y)\, \bar{s}_t\) (denoted X + SC for base method X). That centering would cancel drift only if the weight were independent of the token chosen at step \(t\). Instead, choosing candidate \(y_t = v\) enters the sequence ratio \(r(y)\) and shifts the expected final weight \(W_t(v) = \mathbb{E}_q[w(y) \mid y_{<t},\, y_t = v]\) averaged over future continuations \(y_{>t} \sim q\). Because \(W_t(y_t)\) covaries with the token score \(s_t(y_t)\), the covariance identity (\hyperref[prop-scseq]{Proposition~1}) shows that X + SC leaves nonzero drift under a constant advantage \(A\):

\begin{equation}
A\, \mathbb{E}_q\!\big[w(y)\,\big(s_t(y_t) - \bar{s}_t\big) \,\big|\, y_{<t}\big] \;=\; \htmlClass{tc-driftcoral}{A\; \mathrm{Cov}_{q_t}\!\big(W_t(y_t),\, s_t(y_t)\big)}.
\tag{4}\label{eq-residual}
\end{equation}

This residual drift is large in both exact calculations and LLM training. In a tabular MDP (\hyperref[fig-limit]{Figure~2}a and \hyperref[tab-toy]{Table~4}), an unclipped sequence ratio \(r(y)\) has zero drift on its own, yet naively applying token-level SC \emph{creates} drift nearly as large as unweighted REINFORCE; across bounded sequence-level methods (Seq-TIS, GSPO, and TOPR), token-level SC likewise leaves substantial drift. In LLM RL (\hyperref[fig-headline]{Figure~1}a and \hyperref[sec-need]{Section~5.2}), this drift causes GSPO + SC and TOPR + SC to collapse at rates of 73\% and 20\% under mild weight noise (\(\sigma = 0.01\)) on Qwen3-0.6B, whereas exact token-level SC trains without collapse.

\begin{figure}[t]
\centering
\includegraphics[width=\linewidth,alt={Sequence ratios break token-level SC, and post-hoc bounds prevent prefix centering.}]{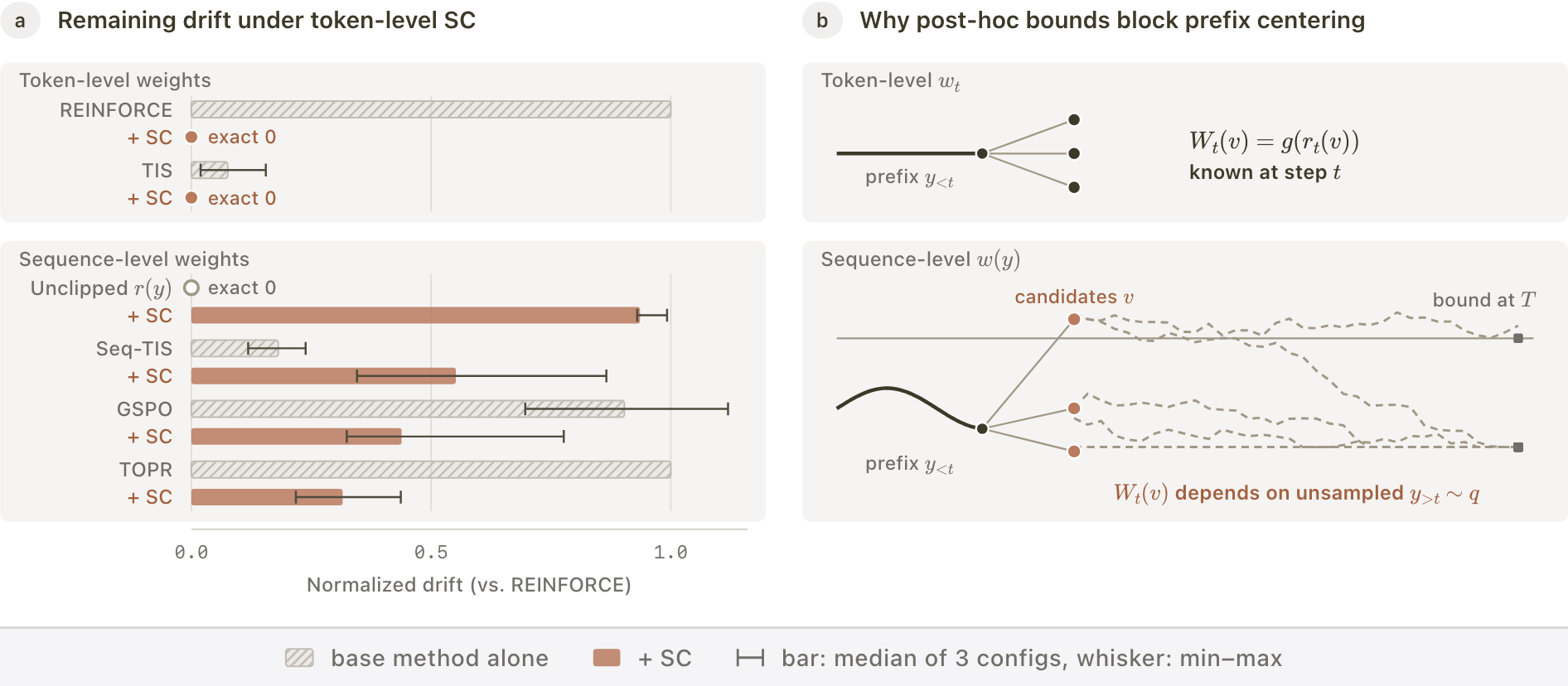}
\caption{\textbf{Sequence ratios break token-level SC, and post-hoc bounds prevent prefix centering.} \textbf{(a)}~Normalized drift in a tabular MDP (\hyperref[sec-toy]{Appendix~A.3}): token-level SC cancels drift on REINFORCE and TIS, whereas sequence-level methods with SC retain large drift. \textbf{(b)}~Token-level weights fix \(W_t(v)\) at step \(t\), whereas post-hoc bounds make \(W_t(v)\) depend on unsampled continuations \(y_{>t} \sim q\).}\label{fig-limit}
\end{figure}

\textbf{Post-hoc sequence bounds block exact prefix centering.} Eliminating drift at each prefix in \hyperref[eq-form]{Equation~(3)} requires subtracting each candidate token's expected weighted score rather than scaling \(\bar{s}_t\) by \(w(y)\):

\begin{equation}
c_t \;=\; \mathbb{E}_q\!\big[w_t\, s_t(y_t) \,\big|\, y_{<t}\big] \;=\; \sum_v q_t(v)\, W_t(v)\, s_t(v),
\qquad W_t(v) \;=\; \mathbb{E}_q\!\big[w_t \,\big|\, y_{<t},\, y_t = v\big].
\tag{5}\label{eq-exactterm}
\end{equation}

Whether \hyperref[eq-exactterm]{Equation~(5)} is tractable depends on whether \(W_t(v)\) can be computed at step \(t\) without simulating future tokens. For a token-level weight \(w_t = g(r_t(y_t))\), later tokens never alter \(w_t\), so \(W_t(v) = g(r_t(v))\) is known immediately and \hyperref[eq-exactterm]{Equation~(5)} reduces to importance-weighted SC, \(c_t = \sum_v q_t(v)\, g(r_t(v))\, s_t(v)\)~(\hyperlink{ref-score_centering}{Marek \& Ryabinin, 2026}). Even for an \emph{unclipped} sequence ratio \(w(y) = r(y)\), every future token ratio has unit conditional mean under the sampler (\(\mathbb{E}_{q_u}[r_u] = 1\)), so the prefix ratio forms a martingale whose future continuations average out to one, giving the closed form \(W_t(v) = r(y_{<t})\, r_t(v)\) (\hyperref[prop-scseq]{Proposition~1}). What breaks this closed form is bounding the ratio \emph{post hoc} after generation finishes (\hyperref[fig-limit]{Figure~2}b): whether the completed ratio crosses a bound at step \(T\) depends on future continuations \(y_{>t} \sim q\) that are never sampled for unchosen candidates \(v \ne y_t\). Making sequence-level score centering exact therefore requires enforcing sequence bounds \emph{without} breaking the martingale property of the running ratio.

\section{Sequence-Level Score Centering}\label{sec-method}
 
\begin{figure}[t]
\centering
\includegraphics[width=\linewidth,alt={Optional stopping turns sequence bounds into closed-form expected token weights.}]{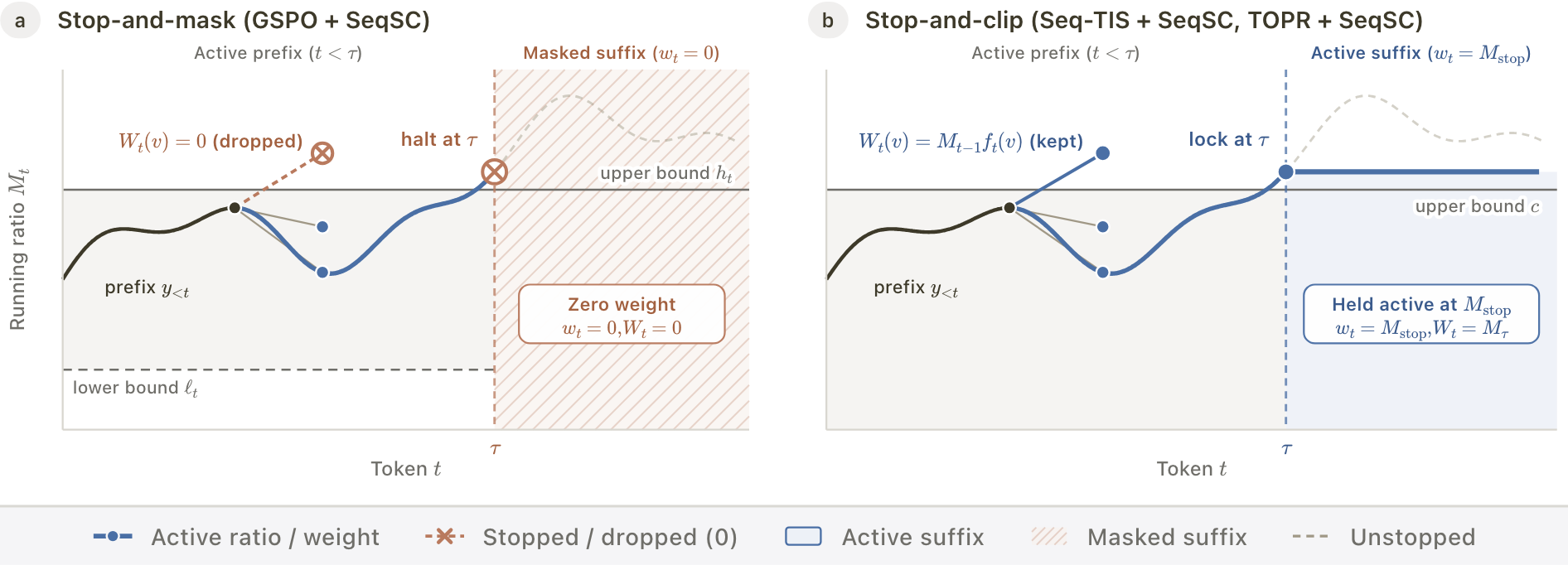}
\caption{\textbf{Optional stopping turns sequence bounds into closed-form expected token weights.} \textbf{(a)}~Stop-and-mask (GSPO + SeqSC) halts at \(\tau\), sets \(W_t(v) = 0\) outside \(\mathcal{B}_t\), and masks the suffix (\(w_t = 0\)). \textbf{(b)}~Stop-and-clip (Seq-TIS + SeqSC and TOPR + SeqSC) keeps \(W_t(v) = M_{t-1} f_t(v)\) up to \(\tau\) and holds the suffix at \(M_{\mathrm{stop}}\).}\label{fig-schematic}
\end{figure}

Sequence-level score centering (SeqSC) resolves this obstacle by replacing post-hoc bounding at the end of generation with sequential \emph{optional stopping} along the prefix. Scanning a rollout from left to right, SeqSC tracks a mean-one running ratio \(M_t\) that preserves the martingale property from \hyperref[sec-limit]{Section~3} and halts updates at the first position \(\tau\) where \(M_t\) leaves the base method's bound \(\mathcal{B}_t\) (\hyperref[fig-schematic]{Figure~3}). Because stopping a martingale at a prefix-determined step preserves its conditional expectation over future continuations, both the realized token weight \(w_t\) and each candidate's expected weight \(W_t(v)\) follow directly at step \(t\). Substituting these closed-form weights into \hyperref[eq-exactterm]{Equation~(5)} gives the SeqSC policy gradient below, which we construct in \hyperref[sec-stop]{Section~4.1}, prove exact in \hyperref[sec-exactness_thm]{Section~4.2}, apply to Seq-TIS, GSPO, and TOPR in \hyperref[sec-instances]{Section~4.3}, and implement as a drop-in policy loss in \hyperref[sec-impl]{Section~4.4}:

\begin{equation}
\hat{g}_{\mathrm{SeqSC}} \;=\; A \sum_{t=1}^{T} \Big(\, \htmlClass{tc-deep0}{w_t}\, s_t(y_t) \;-\; \htmlClass{tc-driftcoral}{c_t} \,\Big), \qquad
\htmlClass{tc-driftcoral}{c_t} \;=\; \sum_v q_t(v)\, W_t(v)\, s_t(v).
\tag{6}\label{eq-estimator}
\end{equation}
 
\subsection{Optional Stopping on Running Ratios}\label{sec-stop}

\textbf{Mean-one running ratio.} Sequence-level RL methods scale the sequence ratio by an exponent \(a \ge 0\): \(a = 1\) for unnormalized ratios (as in TOPR and Seq-TIS), \(a = 1/L\) for length-normalized ratios over the fixed maximum rollout length \(L\) (since realized length \(T\) is unknown at step \(t\), as in GSPO), and \(a = 0\) for token-level methods. At \(a = 1\), each token ratio already has unit conditional mean under the sampler (\(\mathbb{E}_{q_t}[r_t] = 1\)), so the prefix product \(\prod_{u=1}^{t} r_u(y_u)\) is automatically a martingale. At \(0 < a < 1\), however, \(r_t^{a}\) has mean \(\mu_t = \mathbb{E}_{q_t}[r_t^{a}] \le 1\); dividing each step factor by \(\mu_t\) restores unit conditional mean for every scale \(a \ge 0\):

\begin{equation}
M_t \;=\; \prod_{u=1}^{t} f_u(y_u), \qquad
f_t(v) \;=\; \frac{r_t(v)^{a}}{\mu_t}, \qquad
\mu_t \;=\; \mathbb{E}_{q_t}\!\big[r_t^{a}\big] \;=\; \sum_v q_t(v)^{1-a}\, p_t(v)^{a},
\tag{7}\label{eq-factor}
\end{equation}

initialized at \(M_0 = 1\). Because \(\mathbb{E}_{q_t}[f_t] = 1\) at every prefix, \(M_t\) forms a mean-one martingale under the sampler \(q\); at \(a = 1/L\), dividing by \(\mu_t \le 1\) also counteracts the downward KL shift of geometric-mean ratios analyzed in \hyperref[sec-negatives]{Section~6.1} (\hyperref[prop-special]{Proposition~2}(c)).

\textbf{Optional stopping and closed-form weights.} Let \(\mathcal{B}_t\) denote the base method's bound at step \(t\), determined by prefix \(y_{<t}\) and the sign of \(A\). The stopping step is the first position where \(M_t\) leaves \(\mathcal{B}_t\):

\begin{equation}
\tau \;=\; \min\big\{t \le T : M_t \notin \mathcal{B}_t\big\},
\tag{8}\label{eq-stop}
\end{equation}

with \(\tau = T + 1\) if \(M_t\) stays inside \(\mathcal{B}_t\) throughout, and stopped value \(M_{\mathrm{stop}} = M_{\min(\tau, T)}\). By Doob's optional stopping theorem~(\hyperlink{ref-williams_martingales}{Williams, 1991}), stopping \(M_t\) at \(\tau\) preserves its conditional expectation, \(\mathbb{E}_q[M_{\mathrm{stop}} \mid y_{\le t}] = M_t\) for all \(t < \tau\). Before stopping (\(t \le \tau\)), selecting candidate \(v\) moves the running ratio to \(M_{t-1} f_t(v)\), which directly yields \((w_t, W_t(v))\) in closed form under both boundary rules from \hyperref[sec-weights]{Section~2.2}:

\begin{equation}
\begin{aligned}
&\text{\textbf{Stop-and-mask:}} & w_t &= M_{\mathrm{stop}}\,\boldsymbol{1}\{t < \tau\}, &
W_t(v) &= \left\{\!\begin{array}{ll} M_{t-1} f_t(v)\,\boldsymbol{1}\{M_{t-1} f_t(v) \in \mathcal{B}_t\}, & t \le \tau, \\[2pt] 0, & t > \tau, \end{array}\right.  \\[4pt]
&\text{\textbf{Stop-and-clip:}} & w_t &= M_{\mathrm{stop}}, &
W_t(v) &= \left\{\!\begin{array}{ll} M_{t-1} f_t(v), & t \le \tau, \\[2pt] M_\tau, & t > \tau. \end{array}\right.

\end{aligned}
\tag{9}\label{eq-expweight}
\end{equation}

Under \emph{stop-and-mask} (\hyperref[fig-schematic]{Figure~3}a), tokens from \(\tau\) onward are masked (\(w_t = 0\)), while \(c_\tau\) is still subtracted at step \(\tau\) because candidates \(v\) that stay inside \(\mathcal{B}_\tau\) retain positive expected weight before \(y_\tau\) is sampled. Under \emph{stop-and-clip} (\hyperref[fig-schematic]{Figure~3}b), tokens from \(\tau\) onward remain active at \(M_{\mathrm{stop}}\), so positions \(t > \tau\) apply standard score centering scaled by \(M_\tau\) (\(c_t = M_\tau\, \bar{s}_t\)).

\subsection{Exactness Guarantee}\label{sec-exactness_thm}

Substituting \hyperref[eq-expweight]{Equation~(9)} into \hyperref[eq-estimator]{Equation~(6)} cancels drift identically at every prefix under both boundary rules.

\phantomsection\label{thm-exact}\noindent\textbf{Theorem 1 (Exactness of SeqSC).} Fix either sign of \(A\), and suppose at each step \(t\) the ratio scale \(a \ge 0\) and bound \(\mathcal{B}_t\) depend only on prefix \(y_{<t}\), with rollout length \(T \le L\). Under both stop-and-mask and stop-and-clip in \hyperref[eq-expweight]{Equation~(9)}, the centering term \(c_t\) in \hyperref[eq-estimator]{Equation~(6)} equals \(\mathbb{E}_q[w_t\, s_t(y_t) \mid y_{<t}]\) at every prefix \(y_{<t}\) (\(t \le T\)). Therefore, for every policy \(p_\theta\), every sampler \(q\), and every constant advantage \(A\) of that sign, \(\mathbb{E}_{y \sim q}[\hat{g}_{\mathrm{SeqSC}}] = 0\).

\hyperref[thm-exact]{Theorem~1} eliminates reward-independent drift from the rollout sum under any source of training-inference mismatch, leaving only conditional covariance signals between \(A\) and the weighted scores even for general signed advantages (\hyperref[cor-signal]{Corollary~1} and \hyperref[prop-special]{Proposition~2} in \hyperref[sec-proofs]{Appendix~A}). The same estimator also unifies token-level and sequence-level centering. Whenever \(1 \in \mathcal{B}_t\), setting \(a = 0\) fixes \(M_t \equiv 1\) (\(\tau = T + 1\), \(w_t = W_t(v) = 1\)) and recovers unweighted token-level SC as a special case; multiplying \(w_t\) by any prefix-dependent token factor \(g_t(y_t)\) (such as per-token TIS clipping \(g_t(v) = \min(r_t(v), 2)\)) replaces \(W_t(v)\) with \(W_t(v)\, g_t(v)\) in \(c_t\), preserving exactness (\hyperref[prop-special]{Proposition~2}(g)) and recovering importance-weighted token-level SC at \(a = 0\).

\subsection{Applying SeqSC to Sequence-Level RL Methods}\label{sec-instances}

Each base method in \hyperref[sec-weights]{Section~2.2} maps directly to its SeqSC counterpart (\hyperref[tab-seqsc_map]{Table~1}) using its own scale \(a\), bound \(\mathcal{B}_t\), and boundary rule.

\begin{table}[t]
\caption{\textbf{One unified rule maps token-level and sequence-level RL methods to SeqSC.} Token-level methods set \(a = 0\), where SeqSC reduces to SC; sequence-level methods enforce their bounds via optional stopping in \hyperref[eq-estimator]{Equations~(6)} and~\hyperref[eq-expweight]{(9)} with per-token factor \(g_t\) (GSPO uses PPO's one-sided band \(\mathcal{B}(A)\); full comparison in \hyperref[tab-grid]{Table~5}).}\label{tab-seqsc_map}
\centering
\begin{tabular}{llllll}
\toprule
\lxBeginTableHead
\lxTableColumnHead \textbf{Base method} & \lxTableColumnHead \textbf{Base weight \(w_t\)} & \lxTableColumnHead \textbf{Scale \(a\)} & \lxTableColumnHead \textbf{Prefix bound \(\mathcal{B}_t\)} & \lxTableColumnHead \textbf{Boundary rule} & \lxTableColumnHead \textbf{Token clip \(g_t\)} \\
\lxEndTableHead
\midrule
REINFORCE & \(1\) & \(0\) & \((0, \infty)\) & no stop & \(1\) \\
TIS & \(\min(r_t(y_t),\, 2)\) & \(0\) & \((0, \infty)\) & no stop & \(\min(r_t, 2)\) \\
\midrule
Seq-TIS & \(\min(r(y),\, 2)\) & \(1\) & \((0, 2]\) & stop-and-clip & \(\min(r_t, 2)\) \\
GSPO & \(r(y)^{1/T}\) if \(\in \mathcal{B}(A)\), else \(0\) & \(1/L\) & widened \([\ell_t, h_t]\) & stop-and-mask & \(1\) \\
TOPR & \(\min(r(y),\, 1)\) on \(A < 0\) & \(1\) (\(0\) on \(A \ge 0\)) & \((0, 1]\) & stop-and-clip & \(\min(r_t, 2)\) \\
\bottomrule
\end{tabular}
\end{table}

\textbf{GSPO + SeqSC (stop-and-mask).} GSPO + SeqSC uses GSPO's length-normalized scale (\(a = 1/L\)) and one-sided clipping bounds (\(\ell = 0.9997\) for \(A < 0\) and \(h = 1.0004\) for \(A \ge 0\)) under stop-and-mask (\hyperref[fig-schematic]{Figure~3}a). Because short prefixes average fewer tokens than completed rollouts and fluctuate more around one, we widen the band in log space by one standard deviation (\(z = 1\)) of the remaining log-ratio variance so \(\mathcal{B}_t\) narrows smoothly toward the target bound along the rollout (\hyperref[sec-widening]{Appendix~B.1}). This single configuration (\(g_t \equiv 1\), \(z = 1\)) is used unchanged across every model and mismatch setting.

\textbf{TOPR + SeqSC and Seq-TIS + SeqSC (stop-and-clip).} Both methods clip the unnormalized sequence ratio (\(a = 1\)): TOPR clips negative-advantage rollouts at \(c = 1\) while leaving positive rollouts unweighted (\(a = 0\)), and Seq-TIS clips all rollouts at \(c = 2\). Under stop-and-clip (\hyperref[fig-schematic]{Figure~3}b), tokens from \(\tau\) onward remain active at \(M_{\mathrm{stop}}\). To prevent a single high-ratio token from jumping \(M_t\) far past \(c\) at step \(\tau\), we cap each step factor at \(c / M_{t-1}\) and add back the truncated mean as a prefix-dependent shift so \(\mathbb{E}_{q_t}[f_t] = 1\) (\hyperref[sec-widening]{Appendix~B.1}, \hyperref[eq-room]{Equation~(13)}). Both methods also compose with per-token TIS clipping \(g_t(v) = \min(r_t(v), 2)\) to bound single-token policy shifts under stale samplers (\hyperref[sec-setup]{Sections~5.1} and~\hyperref[sec-choosing]{6.3}).

The same prefix-stopping construction extends directly to any prefix-defined sequence filter, such as DeepSeek-V3.2's negative-rollout log-ratio threshold~(\hyperlink{ref-deepseek_v32}{DeepSeek-AI, 2025}).

\subsection{Practical Implementation}\label{sec-impl}

\textbf{Only the policy loss changes.} \hyperref[alg-seqsc]{Algorithm~1} compares one training step of GSPO + SeqSC against standard GSPO; TOPR + SeqSC and Seq-TIS + SeqSC follow the same five steps (\hyperref[alg-topr]{Algorithms~2} and~\hyperref[alg-seqtis]{3}). Steps~1 and~2 are unchanged: the inference engine decodes completed responses without early termination or MoE routing replay, logging the same top-\(k\) (\(k = 128\)) next-token probabilities used by token-level SC, and the trainer runs its standard parallel forward pass. SeqSC modifies only Steps~3 to~5 inside the scalar loss: a prefix scan in place of the completed sequence ratio, optional stopping in place of the post-hoc mask, and the centering term.

\textbf{Top-\(k\) tail approximation and cost.} Evaluating \(\mu_t\) and \(c_t\) over the full vocabulary \(V\) would require logging every sampler probability. Instead, we approximate unlogged tail tokens by rescaling the trainer's unlogged tail mass \(\bar{p}_t\) by the sampler-to-trainer tail ratio \(\beta_t = \bar{q}_t / \bar{p}_t\) (\hyperref[sec-topk_ablation]{Appendix~B.2}), where \(\bar{q}_t\) is the sampler's unlogged tail mass. This reduces both \(\mu_t\) and the centering sum to \(O(k)\) vector operations per token alongside the trainer's \(O(V)\) log-softmax, matching full-vocabulary centering by \(k = 32\) (\hyperref[tab-topk]{Table~6}) and keeping trainer step time within 1\% of GSPO + SC on Qwen3-30B-A3B (\hyperref[sec-speed]{Section~5.4}).

\phantomsection\label{alg-seqsc}\noindent\textbf{Algorithm 1: GSPO + SeqSC changes only the policy loss of a GSPO training step.}

\begin{tabular}{llll}
\toprule
1 & Rollout (\(q\)) & \multicolumn{2}{l}{Sample group \(\{y_i\}_{i=1}^{G} \sim q(\cdot \mid x)\), advantages \(A_i\), log top-\(k\) probabilities \(q_t\) \emph{(completed; no MoE routing replay)}} \\
2 & Forward (\(p_\theta\)) & \multicolumn{2}{l}{For each rollout \((y, A)\), one parallel pass gives \(\log p_t(v)\) and \(r_t(v) = p_t(v)/q_t(v)\) for all \(t \le T\)} \\
 &  & GSPO & GSPO + SeqSC \\
3 & Ratio & Completed sequence ratio\(R(y) = \big(\prod_{t=1}^{T} r_t(y_t)\big)^{1/T}\) & Mean-one prefix scan (\(a = 1/L,\; M_0 = 1\))\(\mu_t = \mathbb{E}_{q_t}[r_t^{a}]\),~ \(M_t = M_{t-1}\, r_t(y_t)^{a}/\mu_t\) \\
4 & Bound & Post-hoc sequence mask\(w_t = R(y)\,\boldsymbol{1}\{R(y) \in \mathcal{B}(A)\}\) & Prefix optional stopping\(\tau = \min\{t : M_t \notin \mathcal{B}_t\}\),~ \(\htmlClass{tc-deep0}{w_t} = M_{\mathrm{stop}}\,\boldsymbol{1}\{t < \tau\}\) \\
5 & Loss & Uncentered surrogate loss\(\mathcal{L} = -A \sum_{t=1}^{T} \operatorname{sg}[w_t]\log p_t(y_t)\) & Centered surrogate loss (\(W_t\) in Eq.~\hyperref[eq-expweight]{9})\(\mathcal{L} = -A \sum_{t=1}^{T} \big(\operatorname{sg}[\htmlClass{tc-deep0}{w_t}]\log p_t(y_t)\)\(-\,\htmlClass{tc-driftcoral}{\sum_v \operatorname{sg}[q_t(v)\, W_t(v)]\log p_t(v)}\big)\) \\
\bottomrule
\end{tabular}

1--2 unchanged3--5 GSPO + SeqSC, inside the lossSame top-\(k\) probabilities SC logs (\(k = 128\)) \(\cdot\) \(O(k)\) per token \(\cdot\) step time within 1\% of GSPO + SC on Qwen3-30B-A3B

Steps~1 and~2 are unchanged; GSPO + SeqSC changes only Steps~3 to~5, all inside the scalar policy loss (shaded; \(\operatorname{sg}\) denotes stop-gradient, and \(R(y)\) is GSPO's geometric-mean sequence ratio). GSPO's band \(\mathcal{B}(A)\) is one-sided: \((0, h]\) for \(A \ge 0\) and \([\ell, 3]\) for \(A < 0\) (\hyperref[sec-widening]{Appendix~B.1}). GSPO + SC keeps GSPO's Steps~3 and~4 and subtracts \(\operatorname{sg}[w_t]\sum_v q_t(v)\log p_t(v)\) in Step~5; with \(a = 1\) and stop-and-clip, the same three steps give TOPR + SeqSC and Seq-TIS + SeqSC (\hyperref[alg-topr]{Algorithms~2} and~\hyperref[alg-seqtis]{3}).

Steps~3 to~5 of \hyperref[alg-seqsc]{Algorithm~1} fit in one loss function: the minimal JAX snippet below vectorizes them over the \(k\) logged head tokens on a single rollout, and \hyperref[sec-implementation]{Appendix~B.3} provides the full GSPO + SeqSC implementation with padding masks, prefix band widening, and sequence-parallel chunking:

\begin{lstlisting}
import jax.numpy as jnp
from jax.lax import stop_gradient as sg

def seqsc_mask_loss(train_head_lp, train_tok_lp, samp_head_lp, samp_tok_lp, adv, a, in_bound):
    T = len(train_tok_lp)
    p_h, q_h = sg(jnp.exp(train_head_lp)), jnp.exp(samp_head_lp)          # top-k [T, k]
    q_tail = 1 - q_h.sum(-1, keepdims=True)
    beta = q_tail / (1 - p_h.sum(-1, keepdims=True))                      # tail ratio
    mu = (q_h**(1 - a) * p_h**a).sum(-1, keepdims=True) + q_tail * beta**(-a)
    m = jnp.cumprod(jnp.exp(a * (sg(train_tok_lp) - samp_tok_lp)) / mu[:, 0])  # Step 3: M_t
    alive = jnp.cumprod(in_bound(m) * 1.0)                                # Step 4: 1{t < tau}
    reached = jnp.concatenate([jnp.ones(1), alive[:T-1]])[:, None]        # 1{t <= tau}
    m_prev = jnp.concatenate([jnp.ones(1), m[:T-1]])[:, None]             # M_{t-1}
    w_fn = lambda r: reached * jnp.where(in_bound(m_prev * r**a / mu), m_prev * r**a / mu, 0.0)
    corr = (sg(q_h * w_fn(p_h / q_h) - beta * w_fn(1 / beta) * p_h) * train_head_lp).sum(-1)
    m_stop = jnp.where(alive[-1] > 0, m[-1], m[jnp.argmin(alive)])
    return -adv * (sg(m_stop * alive) * train_tok_lp - corr).sum()        # Step 5: loss
\end{lstlisting}
   
\section{Experiments}\label{sec-experiments}

We evaluate SeqSC applied to three sequence-level RL methods (Seq-TIS, GSPO, and TOPR) across Qwen3-0.6B, Qwen3-4B, Qwen3-8B, and Qwen3-30B-A3B under fifteen training-inference mismatch settings, comparing each base method with SeqSC directly against the same method run alone and with token-level SC. Our experiments test three questions: whether SeqSC stabilizes training under mismatch in \hyperref[sec-need]{Section~5.2}, how much it improves evaluation accuracy across base methods and scales in \hyperref[sec-exact_results]{Section~5.3}, and whether it enables fast, stable MoE RL training without routing replay in \hyperref[sec-speed]{Section~5.4}.

\subsection{Experimental Setup}\label{sec-setup}

\textbf{Models and tasks.} Following \hyperlink{ref-score_centering}{Marek \& Ryabinin (2026}) and scaling their benchmark from two models to four, we train dense Qwen3-0.6B, Qwen3-4B, and Qwen3-8B models~(\hyperlink{ref-qwen3}{Yang et~al., 2025}) on Countdown~(\hyperlink{ref-stream_of_search}{Gandhi et~al., 2024}), and the mixture-of-experts model Qwen3-30B-A3B on the mathematics subset of INTELLECT-2~(\hyperlink{ref-intellect2}{Prime Intellect Team et~al., 2025}). All methods share the same group-centered advantages and plain SGD optimizer~(\hyperlink{ref-rl_sgd}{Mukherjee et~al., 2026}), taking one gradient step per rollout batch so that only the mismatch correction varies. As in \hyperlink{ref-score_centering}{Marek \& Ryabinin (2026}), Qwen3-30B-A3B is trained without routing replay~(\hyperlink{ref-r3}{Ma et~al., 2026}).

\textbf{Mismatch settings.} We evaluate three sources of training-inference mismatch: relative Gaussian noise added to sampler weights, low-precision inference quantization, and policy staleness from refreshing the bf16 sampler every 64 steps~(\hyperlink{ref-score_centering}{Marek \& Ryabinin, 2026}). Quantization uses 8-bit integer weights, activations, and KV cache on the dense models (int8), and FP8 or INT8 weights and activations with FP4 or INT4 KV caches on Qwen3-30B-A3B. Qwen3-0.6B is evaluated under three weight-noise levels (\(\sigma \in \{0.01, 0.02, 0.05\}\)), int8 quantization, and policy staleness; Qwen3-4B and Qwen3-8B under mild and strong weight noise, int8 quantization, and policy staleness; and Qwen3-30B-A3B under FP4 and INT4 KV-cache quantization. Together, these fifteen settings span more than two orders of magnitude in early-training per-token KL divergence (\hyperref[tab-settings]{Table~7}).

\textbf{Methods and hyperparameters.} Each base method in \hyperref[tab-seqsc_map]{Table~1} uses its published bound. Seq-TIS, GSPO, and TOPR are each evaluated alone, with token-level SC, and with SeqSC. Each SeqSC method uses one fixed configuration across all mismatch settings of a given model (\hyperref[sec-tuning]{Appendix~C.3}): GSPO + SeqSC uses a single configuration across all four models, while TOPR + SeqSC omits per-token TIS clipping at 30B and Seq-TIS + SeqSC uses stop-and-mask on negative rollouts at 0.6B and 30B.

\textbf{Evaluation metrics.} We measure \emph{evaluation accuracy} on held-out prompts using the trained bf16 policy and report the final median, which stays informative when baselines destabilize; \emph{training accuracy} denotes the mean accuracy of sampler rollouts during training. Training collapses when mean training accuracy over the final 5\% of steps falls below half of its peak value. Learning curves plot the mean with \(\pm 1\) standard error shading; full protocol details appear in \hyperref[sec-experimental_details]{Appendix~C}.

\subsection{Training Stability Under Mismatch}\label{sec-need}

\textbf{SeqSC eliminates training collapse from 4B to 30B and across every quantized sampler.} Across Qwen3-4B, Qwen3-8B, and Qwen3-30B-A3B (\hyperref[fig-collapse]{Figure~4} and \hyperref[tab-collapse]{Table~8}), GSPO and TOPR alone collapse on every model (61\% and 39\% of runs across the three models), whereas all three sequence-level RL methods with SeqSC train with zero collapses across every setting. The same holds across all five quantized samplers from 0.6B to 30B (\hyperref[tab-collapse]{Table~8}): GSPO and TOPR alone collapse in 78\% and 67\% of runs, yet every method with SeqSC maintains 0\% collapse.

\begin{figure}[t]
\centering
\includegraphics[width=\linewidth,alt={SeqSC lowers collapse rates across models and eliminates collapse from 4B to 30B.}]{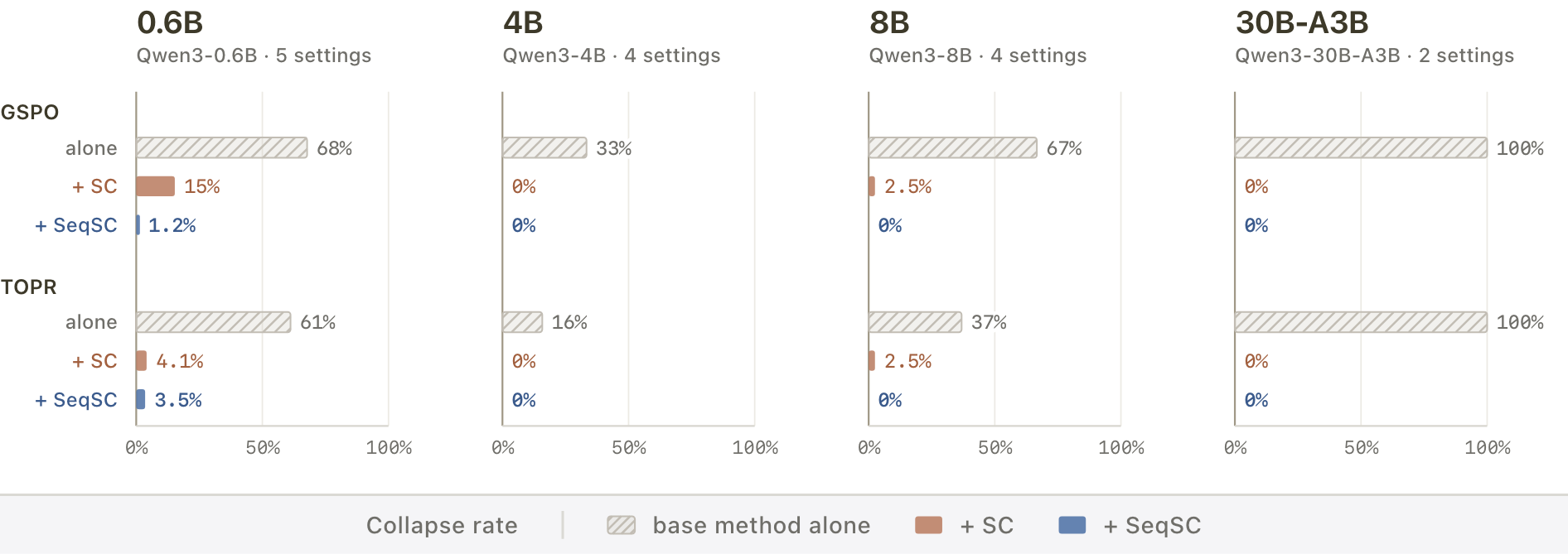}
\caption{\textbf{SeqSC lowers collapse rates across models and eliminates collapse from 4B to 30B.} Collapse rates of GSPO and TOPR alone, with SC, and with SeqSC on each Qwen3 model, pooled over that model's mismatch settings (Seq-TIS rarely collapses because clipping stalls updates under strong mismatch; all methods in \hyperref[tab-collapse]{Table~8}, run counts in \hyperref[sec-experimental_details]{Appendix~C}).}\label{fig-collapse}
\end{figure}

\textbf{GSPO + SeqSC achieves the lowest overall collapse rate across sequence-level methods.} Pooled across all fifteen mismatch settings (\hyperref[tab-collapse]{Table~8}), SeqSC lowers GSPO's collapse rate from 66\% alone and 9.3\% with token-level SC to 0.7\%. On Qwen3-0.6B (\hyperref[fig-collapse]{Figure~4}), where remaining drift is sharpest, GSPO's collapse rate drops from 68\% alone and 15\% with SC to 1.2\%, eliminating the 73\% collapse rate of GSPO + SC at \(\sigma = 0.01\) in \hyperref[fig-headline]{Figure~1}a. Across the learning trajectories in \hyperref[fig-curves]{Figure~5}e--h, GSPO + SeqSC improves smoothly at every scale, whereas GSPO + SC plateaus more than 15 points lower at 0.6B (\hyperref[fig-curves]{Figure~5}e) and degrades late in training at 8B in \hyperref[fig-curves]{Figure~5}g.

\begin{figure}[t]
\centering
\includegraphics[width=\linewidth,alt={SeqSC stabilizes training and leads in evaluation accuracy across sequence-level RL methods.}]{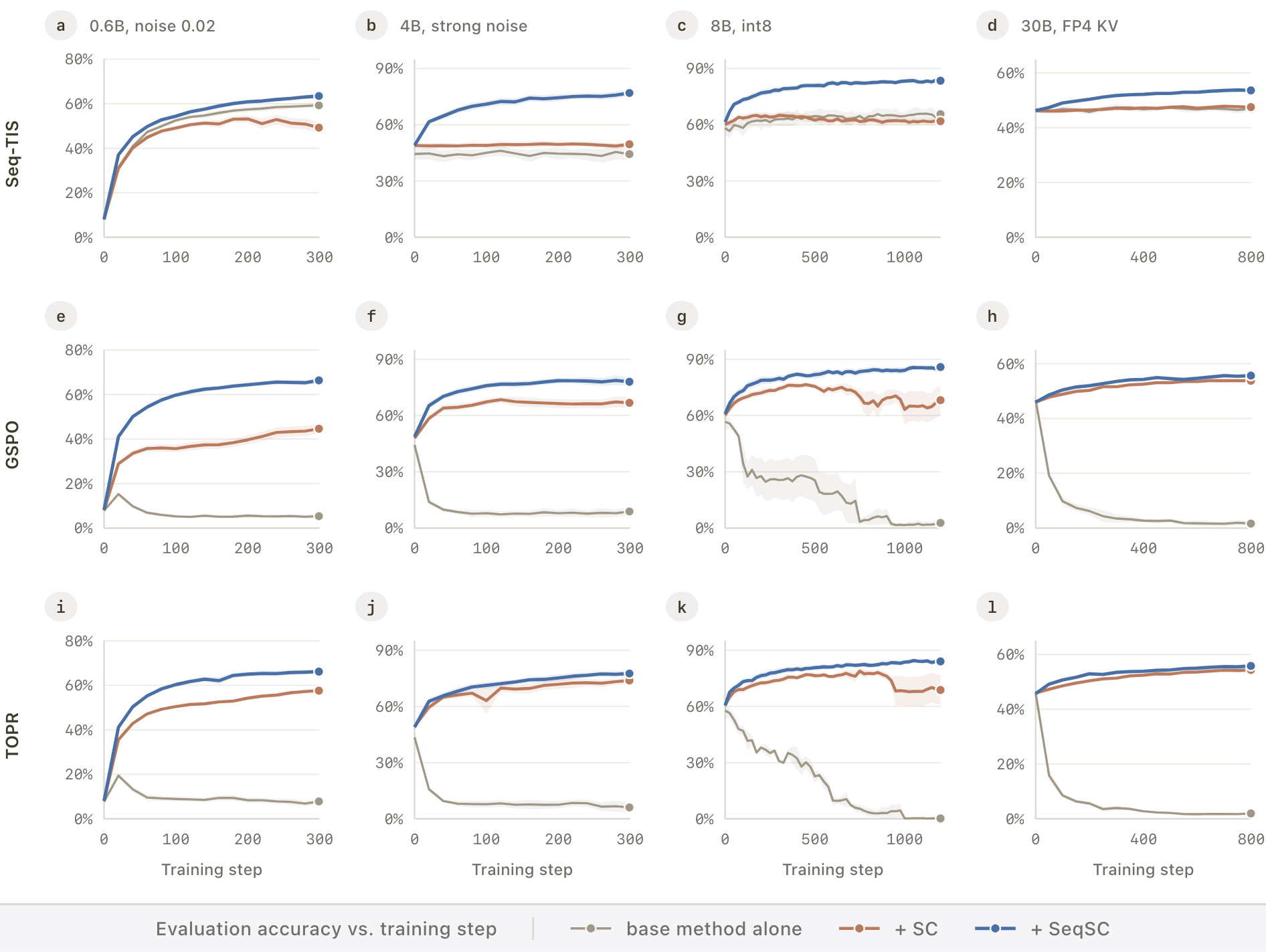}
\caption{\textbf{SeqSC stabilizes training and leads in evaluation accuracy across sequence-level RL methods.} Mean evaluation accuracy over training (\(\pm 1\) standard error) for Seq-TIS \textbf{(a--d)}, GSPO \textbf{(e--h)}, and TOPR \textbf{(i--l)} alone, with SC, and with SeqSC in one representative setting on each Qwen3 model (\hyperref[tab-main]{Table~2}).}\label{fig-curves}
\end{figure}

\textbf{TOPR + SeqSC trains without collapse across every quantized and stale sampler.} In \hyperref[tab-collapse]{Table~8}, SeqSC lowers TOPR's overall collapse rate from 54\% alone and 2.8\% with SC to 2.1\%, achieving 0\% collapse across every quantized and stale sampler from 0.6B to 30B. On Qwen3-0.6B (\hyperref[fig-collapse]{Figure~4}), TOPR + SeqSC reduces collapse from 61\% alone to 3.5\% and eliminates the 20\% collapse rate of TOPR + SC at \(\sigma = 0.01\) (\hyperref[fig-headline]{Figure~1}a), while also preventing the late-training drop of TOPR + SC at 8B in \hyperref[fig-curves]{Figure~5}k.

\textbf{Stopping keeps Seq-TIS active under strong mismatch where clipping stalls.} Unlike GSPO and TOPR, Seq-TIS and Seq-TIS + SC appear low-collapse in \hyperref[tab-collapse]{Table~8} (5.1\% and 3.1\%, vs. 3.1\% with SeqSC) only because under strong mismatch their post-hoc clipped ratio \(\min(r(y), 2)\) decays near zero and freezes updates (\hyperref[sec-negatives]{Section~6.1}). Under strong weight noise at 4B and 8B and under both 4-bit KV caches at 30B, the batch-mean clipped ratio falls below 0.02 and stalls evaluation accuracy within 2 points of initialization (\hyperref[fig-curves]{Figure~5}b,d), whereas SeqSC's stopped ratio maintains an active batch mean between 1.00 and 1.01.

\textbf{Under policy staleness, bounded sequence ratios with SeqSC maintain stability.} Refreshing the sampler only every 64 steps allows substantial policy shift between updates: unweighted token-level SC (REINFORCE + SC, \(a = 0\)) cannot bound that shift and reaches a 35\% collapse rate under stale samplers (\hyperref[tab-halves]{Table~10} in \hyperref[sec-exactness]{Appendix~E.1}). Bounded sequence ratios combined with SeqSC control policy shift and mismatch drift together, keeping stale-sampler collapse rates at 0\% for TOPR + SeqSC and Seq-TIS + SeqSC and 2.5\% for GSPO + SeqSC.

\subsection{Evaluation Accuracy Across Models and Samplers}\label{sec-exact_results}

\textbf{SeqSC improves GSPO's evaluation accuracy at every model scale.} Across all fifteen mismatch settings in \hyperref[tab-main]{Table~2}, SeqSC lifts GSPO's mean evaluation accuracy from 24.5\% alone and 60.1\% with SC to 72.8\%, an average gain of 12.7 points over GSPO + SC, raising model-averaged accuracy by 5.3 to 17.6 points across all four scales from 0.6B to 30B. Gains are largest where remaining drift destabilizes GSPO + SC (15.0\% to 66.6\% at \(\sigma = 0.01\) on 0.6B), yet remain substantial even where GSPO + SC trains stably, such as 4B int8 (62.7\% to 85.4\%). Across the evaluation trajectories in \hyperref[fig-curves]{Figure~5}e--h and \hyperref[fig-qwen_heldout]{Figure~9}, GSPO + SeqSC consistently outperforms GSPO + SC.

\begin{table}[t]
\caption{\textbf{SeqSC raises evaluation accuracy for every sequence-level RL method from 0.6B to 30B.} Median final evaluation accuracy (\%) across all fifteen mismatch settings for Seq-TIS, GSPO, and TOPR alone, with SC, and with SeqSC (Qwen3-30B-A3B without routing replay); bold marks the highest accuracy in each column, gray denotes baselines without SeqSC, and deltas beside each average show gains over + SC.}\label{tab-main}
\centering
\begin{tabular}{llllllllllll}
\toprule
\lxBeginTableHead
\lxTableColumnHead  & \multicolumn{6}{l}{\lxTableColumnHead \textbf{Qwen3-0.6B}} & \multicolumn{5}{l}{\lxTableColumnHead \textbf{Qwen3-4B}} \\
\lxTableColumnHead  & \multicolumn{3}{l}{\lxTableColumnHead noise} & \lxTableColumnHead  & \lxTableColumnHead  & \lxTableColumnHead  & \multicolumn{2}{l}{\lxTableColumnHead noise} & \lxTableColumnHead  & \lxTableColumnHead  & \lxTableColumnHead  \\
\lxTableColumnHead \textbf{Method} & \lxTableColumnHead 0.01 & \lxTableColumnHead 0.02 & \lxTableColumnHead 0.05 & \lxTableColumnHead int8 & \lxTableColumnHead stale & \lxTableColumnHead \emph{average} & \lxTableColumnHead mild & \lxTableColumnHead strong & \lxTableColumnHead int8 & \lxTableColumnHead stale & \lxTableColumnHead \emph{average} \\
\lxEndTableHead
\midrule
Seq-TIS & 59.9 & 59.6 & 11.3 & 65.1 & 68.5 & 52.9\textsubscript{ +19.7} & 75.0 & 44.5 & 69.1 & 77.5 & 66.6\textsubscript{ +19.7} \\
Seq-TIS + SC & 59.2 & 53.0 & 30.2 & 26.5 & 59.3 & 45.6\textsubscript{ +19.7} & 76.3 & 48.6 & 58.3 & 79.0 & 65.6\textsubscript{ +19.7} \\
Seq-TIS + SeqSC & 66.3 & 63.8 & 56.5 & 68.6 & 71.1 & 65.3\textsubscript{ +19.7}\textsubscript{ +19.7} & 78.6 & 76.2 & 81.5 & \textbf{85.5} & 80.5\textsubscript{ +14.9}\textsubscript{ +19.7} \\
\midrule
GSPO & 07.1 & 04.4 & 02.9 & 16.4 & 57.3 & 17.6\textsubscript{ +19.7} & 32.6 & 10.7 & 55.3 & 68.8 & 41.8\textsubscript{ +19.7} \\
GSPO + SC & 15.0 & 48.5 & 59.1 & 66.2 & 57.3 & 49.2\textsubscript{ +19.7} & 59.2 & 63.9 & 62.7 & 73.5 & 64.8\textsubscript{ +19.7} \\
GSPO + SeqSC & 66.6 & 66.3 & 61.1 & 70.7 & 56.6 & 64.3\textsubscript{ +15.1}\textsubscript{ +19.7} & 79.7 & \textbf{79.5} & \textbf{85.4} & 85.1 & \textbf{82.4\textsubscript{ +17.6}\textsubscript{ +19.7}} \\
\midrule
TOPR & 06.5 & 05.2 & 03.9 & 19.7 & 68.3 & 20.7\textsubscript{ +19.7} & 65.8 & 04.3 & 59.6 & 79.5 & 52.3\textsubscript{ +19.7} \\
TOPR + SC & 46.1 & 57.0 & 58.9 & \textbf{72.0} & 40.6 & 54.9\textsubscript{ +19.7} & 76.1 & 72.9 & 82.4 & 81.2 & 78.1\textsubscript{ +19.7} \\
TOPR + SeqSC & \textbf{67.2} & \textbf{66.7} & \textbf{62.4} & 64.2 & \textbf{75.8} & \textbf{67.2\textsubscript{ +12.3}\textsubscript{ +19.7}} & \textbf{80.8} & 76.0 & 85.3 & \textbf{85.5} & 81.9\textsubscript{ +3.8}\textsubscript{ +19.7} \\
\bottomrule
\end{tabular}
\begin{tabular}{llllllllll}
\toprule
\lxBeginTableHead
\lxTableColumnHead  & \multicolumn{5}{l}{\lxTableColumnHead \textbf{Qwen3-8B}} & \multicolumn{3}{l}{\lxTableColumnHead \textbf{Qwen3-30B-A3B}} & \lxTableColumnHead \textbf{All settings} \\
\lxTableColumnHead  & \multicolumn{2}{l}{\lxTableColumnHead noise} & \lxTableColumnHead  & \lxTableColumnHead  & \lxTableColumnHead  & \multicolumn{2}{l}{\lxTableColumnHead KV cache} & \lxTableColumnHead  & \lxTableColumnHead  \\
\lxTableColumnHead \textbf{Method} & \lxTableColumnHead mild & \lxTableColumnHead strong & \lxTableColumnHead int8 & \lxTableColumnHead stale & \lxTableColumnHead \emph{average} & \lxTableColumnHead FP4 & \lxTableColumnHead INT4 & \lxTableColumnHead \emph{average} & \lxTableColumnHead \emph{average} \\
\lxEndTableHead
\midrule
Seq-TIS & 73.0 & 59.8 & 66.0 & 78.5 & 69.3\textsubscript{ +19.7} & 45.8 & 46.1 & 45.9\textsubscript{ +19.7} & 60.0\textsubscript{ +19.7} \\
Seq-TIS + SC & 74.8 & 60.9 & 59.4 & 81.0 & 69.0\textsubscript{ +19.7} & 47.5 & 45.4 & 46.5\textsubscript{ +19.7} & 57.3\textsubscript{ +19.7} \\
Seq-TIS + SeqSC & 78.6 & 75.5 & 84.1 & 85.4 & 80.9\textsubscript{ +11.9}\textsubscript{ +19.7} & 54.0 & 52.4 & 53.2\textsubscript{ +6.7}\textsubscript{ +19.7} & 71.9\textsubscript{ +14.6}\textsubscript{ +19.7} \\
\midrule
GSPO & 21.1 & 09.0 & 00.4 & 71.9 & 25.6\textsubscript{ +19.7} & 01.5 & 07.8 & 04.6\textsubscript{ +19.7} & 24.5\textsubscript{ +19.7} \\
GSPO + SC & 69.8 & 77.1 & 76.8 & 74.0 & 74.4\textsubscript{ +19.7} & 54.1 & 44.9 & 49.5\textsubscript{ +19.7} & 60.1\textsubscript{ +19.7} \\
GSPO + SeqSC & \textbf{79.4} & \textbf{82.4} & 84.6 & 84.9 & \textbf{82.8\textsubscript{ +8.4}\textsubscript{ +19.7}} & 56.5 & \textbf{53.1} & \textbf{54.8\textsubscript{ +5.3}\textsubscript{ +19.7}} & 72.8\textsubscript{ +12.7}\textsubscript{ +19.7} \\
\midrule
TOPR & 48.8 & 08.2 & 00.2 & 79.7 & 34.2\textsubscript{ +19.7} & 02.0 & 06.5 & 04.3\textsubscript{ +19.7} & 30.6\textsubscript{ +19.7} \\
TOPR + SC & 76.0 & 77.3 & 76.8 & 79.5 & 77.4\textsubscript{ +19.7} & 54.5 & 50.4 & 52.5\textsubscript{ +19.7} & 66.8\textsubscript{ +19.7} \\
TOPR + SeqSC & 79.0 & 77.2 & \textbf{85.1} & \textbf{86.3} & 81.9\textsubscript{ +4.5}\textsubscript{ +19.7} & \textbf{57.0} & 52.2 & 54.6\textsubscript{ +2.1}\textsubscript{ +19.7} & \textbf{73.4\textsubscript{ +6.6}\textsubscript{ +19.7}} \\
\bottomrule
\end{tabular}
\end{table}

\textbf{SeqSC raises evaluation accuracy for TOPR and Seq-TIS across model scales.} In \hyperref[tab-main]{Table~2}, combining TOPR with SeqSC improves overall mean evaluation accuracy from 30.6\% alone and 66.8\% with SC to 73.4\% (a 6.6-point gain over TOPR + SC), improving model-averaged accuracy across 0.6B, 4B, 8B, and 30B. Its largest gains appear on Qwen3-0.6B under policy staleness (40.6\% to 75.8\%) and \(\sigma = 0.01\) weight noise (46.1\% to 67.2\%). For Seq-TIS, adding token-level SC lowers mean evaluation accuracy from 60.0\% alone to 57.3\%, consistent with \hyperref[sec-limit]{Section~3} where token-level SC injects drift onto sequence ratios. SeqSC removes that drift and outperforms both Seq-TIS baselines in every mismatch setting, lifting accuracy at 4B strong noise from 44.5\% alone and 48.6\% with SC to 76.2\% (\hyperref[fig-curves]{Figure~5}b) and raising overall mean evaluation accuracy to 71.9\% (14.6 points over Seq-TIS + SC).

\textbf{Exact centering brings sequence-level RL to the best overall accuracy.} In \hyperref[fig-headline]{Figure~1}b and \hyperref[tab-main]{Table~2}, TOPR + SeqSC (73.4\%) leads in overall mean evaluation accuracy across methods, while GSPO + SeqSC (72.8\%) and Seq-TIS + SeqSC (71.9\%) also surpass the strongest token-level SC baseline, TOPR + SC (66.8\%). Across all four model scales, SeqSC achieves the highest model-averaged evaluation accuracy. Removing drift also curbs late-training degradation for GSPO in \hyperref[fig-qwen_heldout]{Figure~9} (\hyperref[sec-heldout]{Appendix~D.3}), shrinking the drop from peak evaluation accuracy from 16.1 to 1.5 points under 4B int8 and from 7.5 to 1.8 points under 30B INT4 KV.

\subsection{Mixture-of-Experts Training Without Routing Replay}\label{sec-speed}

\textbf{On the 30B MoE model, SeqSC achieves the best evaluation accuracy.} Without routing replay on Qwen3-30B-A3B, GSPO and TOPR alone collapse in every run under both FP4 and INT4 KV-cache quantization, whereas both train stably with SeqSC. In \hyperref[tab-main]{Table~2}, GSPO + SeqSC (54.8\%) and TOPR + SeqSC (54.6\%) achieve the highest model-averaged evaluation accuracies, improving over GSPO + SC (49.5\%) and TOPR + SC (52.5\%), while Seq-TIS + SeqSC raises accuracy by 6.7 points over Seq-TIS + SC (53.2\% vs. 46.5\%). Under stronger INT4 KV-cache quantization, GSPO + SeqSC lifts evaluation accuracy by 8.2 points over GSPO + SC (53.1\% vs. 44.9\%), and both GSPO + SeqSC (56.5\%) and TOPR + SeqSC (57.0\%) also lead under FP4 KV quantization.

\begin{figure}[t]
\centering
\includegraphics[width=\linewidth,alt={Without routing replay, SeqSC reduces 30B MoE training steps by roughly half.}]{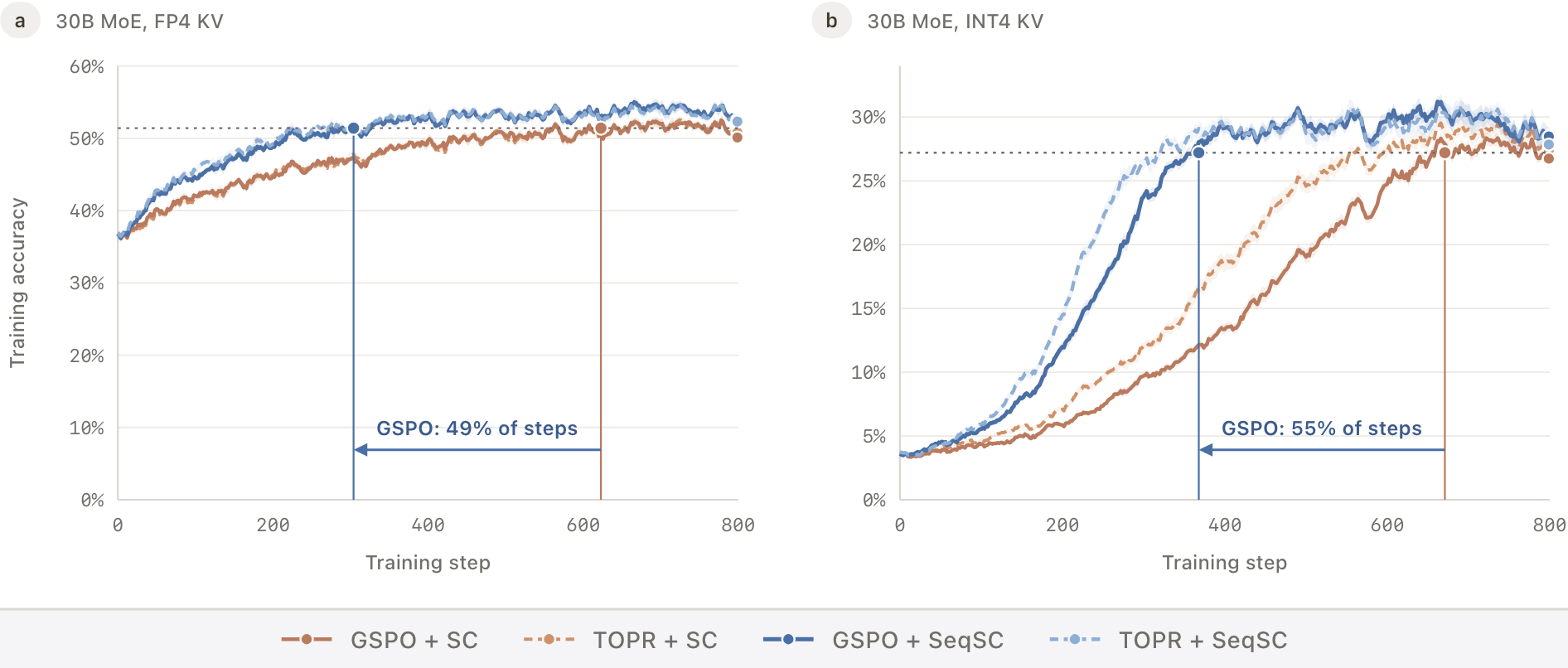}
\caption{\textbf{Without routing replay, SeqSC reduces 30B MoE training steps by roughly half.} Mean training accuracy (\(\pm 1\) standard error) on Qwen3-30B-A3B without routing replay for GSPO and TOPR with SC and with SeqSC under FP4 \textbf{(a)} and INT4 \textbf{(b)} KV-cache quantization; vertical lines mark when GSPO + SeqSC and GSPO + SC reach GSPO + SC's final accuracy (dotted).}\label{fig-speed}
\end{figure}

\textbf{SeqSC reduces 30B MoE training steps by roughly half at no extra per-step cost.} In \hyperref[fig-speed]{Figure~6}, GSPO + SeqSC reaches GSPO + SC's final training accuracy on Qwen3-30B-A3B in 49\% of the steps under FP4 KV and 55\% under INT4 KV, and TOPR + SeqSC reaches TOPR + SC's final training accuracy in 45\% and 58\% of the steps. Because SeqSC reads the same top-\(k\) sampler log-probabilities as SC, trainer step time for GSPO + SeqSC stays within 1\% of GSPO + SC, translating step reductions directly into wall-clock speedups.

\section{How and Why SeqSC Works}\label{sec-analysis}

We now examine three mechanisms behind SeqSC's stability and accuracy gains: how SeqSC keeps negative rollouts and sequence weights active in \hyperref[sec-negatives]{Section~6.1}, how optional stopping and exact centering each contribute to stability and zero drift in \hyperref[sec-ladder]{Section~6.2}, and how prefix band widening and per-token clipping further protect training under strong noise and staleness in \hyperref[sec-choosing]{Section~6.3}.

\subsection{SeqSC Keeps Negative Rollouts and Sequence Weights Active}\label{sec-negatives}

\textbf{Mean-one normalization preserves negative rollouts under mismatch.} Under the sampler \(q_t\), the expected log-ratio of a sampled token is strictly negative whenever trainer and sampler disagree: \(\mathbb{E}_{q_t}[\log r_t(y_t)] = -\mathrm{KL}(q_t \,\|\, p_t) < 0\). Averaging token log-ratios across a long response shrinks step-to-step variance while leaving that negative KL shift intact. On Qwen3-30B-A3B under FP4 KV quantization (\hyperref[fig-decay]{Figure~7}a, top), early-training mismatch averages 0.061 nats per token, pushing GSPO's length-averaged log-ratio well below its lower bound (\(\log 0.9997 \approx -3 \times 10^{-4}\)). Because PPO's one-sided rule checks the lower bound only when \(A < 0\), \hyperref[fig-decay]{Figure~7}a (bottom) shows that GSPO + SC masks 99 to 100\% of tokens on negative rollouts versus under 1\% (0.2\% on average) on positive rollouts. Dividing each step factor by \(\mu_t = \mathbb{E}_{q_t}[r_t^{a}]\) counteracts that downward shift (\hyperref[prop-special]{Proposition~2}(c); \hyperref[sec-exactness]{Appendix~E.1}): GSPO + SeqSC masks only 14\% of negative-rollout tokens and 8 to 10\% (9.3\% on average) of positive-rollout tokens, continuing to learn from incorrect solutions.

\textbf{Optional stopping keeps sequence weights active under strong mismatch.} For unnormalized sequence ratios (\(a = 1\)), \(\mu_t = 1\) leaves individual factors unchanged, yet the completed product \(r(y)\) concentrates near \(\exp(-\mathrm{KL} \times T)\) on typical responses of length \(T\). In \hyperref[fig-decay]{Figure~7}b (top), \(\mathrm{KL} \times T\) remains small (0.6 to 2.0 nats) only under mild noise (\(\sigma \in \{0.01, 0.02\}\) at 0.6B, and mild noise at 4B and 8B); in stronger settings (6.0 to 212 nats), completed ratios in Seq-TIS + SC decay toward zero and stall training. Optional stopping avoids this exponential decay by locking the ratio whenever a rollout crosses its upper bound early: 85 to 98\% of negative rollouts in TOPR + SeqSC reach the bound of 1 within their initial tokens, and 35 to 45\% of negative and 24 to 48\% of positive rollouts in Seq-TIS + SeqSC reach the bound of 2. This keeps Seq-TIS + SeqSC mean weights near one across all fifteen settings (\hyperref[fig-decay]{Figure~7}b, top) and restores accuracy across all four stalled settings (\hyperref[fig-decay]{Figure~7}b, bottom).

\begin{figure}[t]
\centering
\includegraphics[width=\linewidth,alt={Mean-one normalization preserves GSPO negative rollouts, and stopping keeps weights active.}]{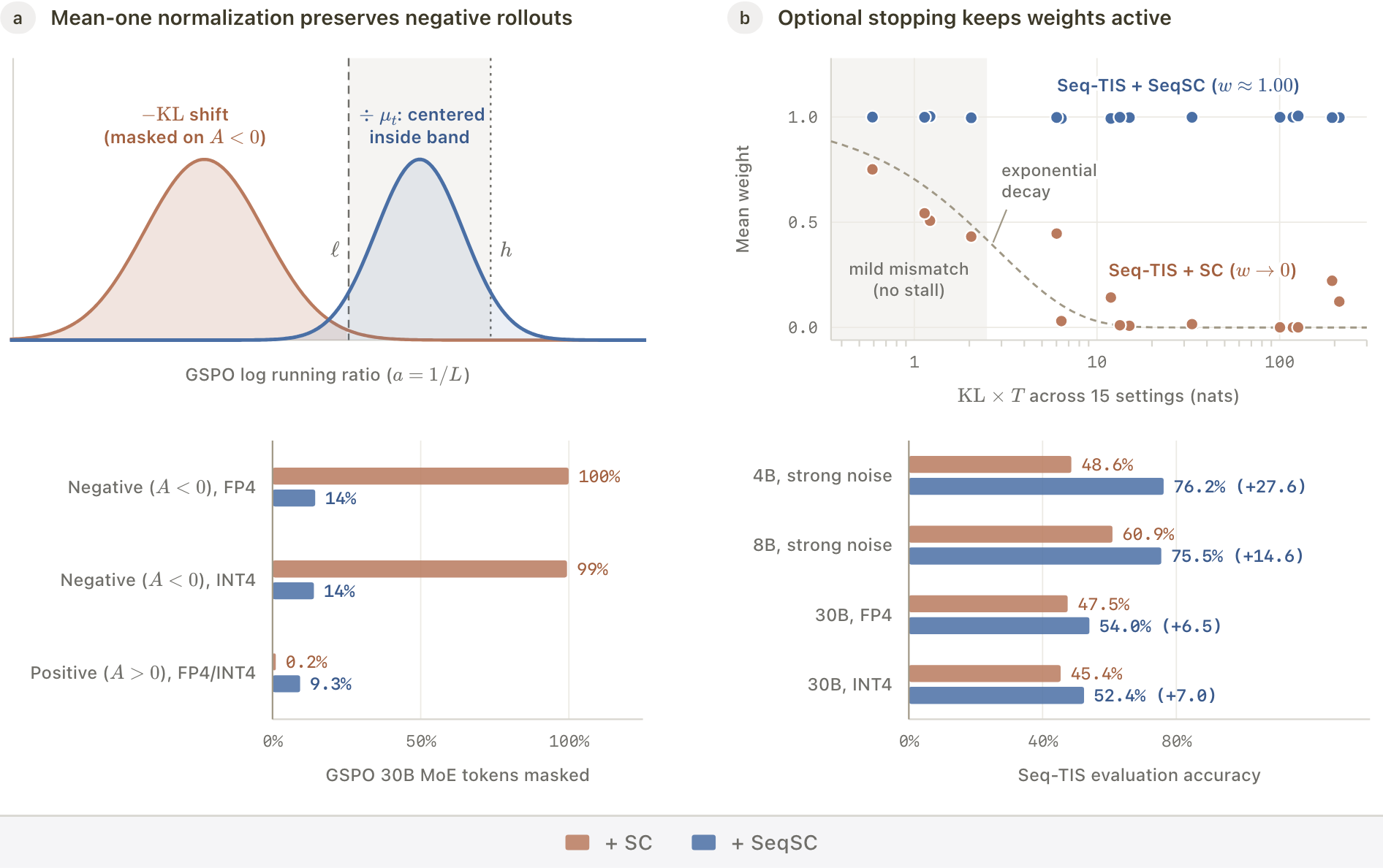}
\caption{\textbf{Mean-one normalization preserves GSPO negative rollouts, and stopping keeps weights active.} \textbf{(a)}~Dividing by \(\mu_t\) counteracts the \(-\mathrm{KL}\) shift in GSPO's log running ratio (\(a = 1/L\), top), so GSPO + SeqSC masks only 14\% of Qwen3-30B-A3B negative-rollout tokens versus 99 to 100\% under GSPO + SC (bottom). \textbf{(b)}~Optional stopping (\(a = 1\)) keeps Seq-TIS + SeqSC mean weights near \(1.0\) across fifteen settings while Seq-TIS + SC decays toward zero as \(\mathrm{KL} \times T\) grows (top), rescuing accuracy in the four stalled settings (bottom; gains over + SC in parentheses).}\label{fig-decay}
\end{figure}
  
\subsection{Optional Stopping Prevents Collapse and Exact Centering Removes Drift}\label{sec-ladder}

\textbf{On length-normalized GSPO (\(a = 1/L\)), optional stopping prevents collapse and exact centering removes remaining drift.} In \hyperref[tab-ladder]{Table~3}, moving from GSPO + SC to GSPO + SeqSC combines two changes: enforcing the band by optional stopping on a mean-one running ratio, and replacing SC's term with the closed-form centering term \(c_t\). Pairing the stopped mean-one ratio with standard token-level SC already lowers normalized drift in the tabular MDP (0.13 to 0.25, versus 0.32 to 0.78 under GSPO + SC), prevents collapse at both \(\sigma = 0.01\) and \(\sigma = 0.02\) on Qwen3-0.6B (since \(a = 1/L\) keeps single-token variations in \(W_t(v)\) small across candidates \(v\)), and masks only 7 to 12\% of tokens compared with 17 to 41\% of whole rollouts under GSPO. Replacing token-level SC with SeqSC's exact centering then eliminates the remaining drift (\(< 10^{-14}\)) and further improves median evaluation accuracy at both noise levels (\hyperref[tab-ladder]{Table~3} and \hyperref[sec-exactness]{Appendix~E.1}).

\begin{table}[t]
\caption{\textbf{On GSPO, optional stopping prevents collapse and exact centering removes remaining drift.} Stepwise ablation from GSPO to GSPO + SeqSC: tabular MDP drift (\hyperref[sec-toy]{Appendix~A.3}) and Qwen3-0.6B median final evaluation accuracy (\%) and collapse rate under weight noise \(\sigma \in \{0.01, 0.02\}\) (\(^*\)mean-one stopped ratio with \(z = 1\)).}\label{tab-ladder}
\centering
\begin{tabular}{lllllll}
\toprule
\lxBeginTableHead
\lxTableColumnHead  & \lxTableColumnHead  & \lxTableColumnHead \textbf{Tabular MDP} & \multicolumn{2}{l}{\lxTableColumnHead \textbf{0.6B, noise 0.01}} & \multicolumn{2}{l}{\lxTableColumnHead \textbf{0.6B, noise 0.02}} \\
\lxTableColumnHead  & \lxTableColumnHead  & \lxTableColumnHead normalized & \lxTableColumnHead evaluation & \lxTableColumnHead collapse & \lxTableColumnHead evaluation & \lxTableColumnHead collapse \\
\lxTableColumnHead \textbf{Method} & \lxTableColumnHead \textbf{Change} & \lxTableColumnHead drift & \lxTableColumnHead accuracy & \lxTableColumnHead rate & \lxTableColumnHead accuracy & \lxTableColumnHead rate \\
\lxEndTableHead
\midrule
GSPO & -- & 0.70 to 1.12 & 7.1 & 70\% & 4.4 & 73\% \\
GSPO + SC & + SC & 0.32 to 0.78 & 15.0 & 73\% & 48.5 & 7\% \\
Stopped ratio + SC & + optional stopping\(^*\) & 0.13 to 0.25 & 65.3 & 0\% & 65.7 & 0\% \\
GSPO + SeqSC & + exact centering & \(< 10^{-14}\) & 66.6 & 0\% & 66.3 & 0\% \\
\bottomrule
\end{tabular}
\end{table}

\textbf{On unnormalized sequence ratios (\(a = 1\)), exact centering is essential to remove the large drift.} By contrast, at \(a = 1\), each candidate token's expected weight \(W_t(v)\) varies across the vocabulary in full proportion to \(r_t(v)\) and covaries strongly with \(s_t(v)\). In the tabular MDP at Seq-TIS's bound of 2 (\hyperref[sec-toy]{Appendix~A.3}), stopping the ratio while retaining token-level SC still leaves 0.80 to 0.98 of REINFORCE's drift, whereas SeqSC's exact centering eliminates the remaining drift (\(< 10^{-14}\)).

\subsection{Prefix Widening Prevents Premature Stopping and Token Clipping Curbs Staleness}\label{sec-choosing}

\textbf{One standard deviation of prefix band widening prevents premature stopping.} Applying GSPO's narrow full-sequence band \([0.9997, 1.0004]\) unchanged to short prefixes stops rollouts prematurely on normal early-token fluctuations. Under \(\sigma = 0.05\) weight noise on Qwen3-0.6B (\hyperref[sec-grid]{Appendix~E.2}), widening the prefix log-band by one standard deviation (\(z = 1\)) improves final training accuracy from 48\% (\(z = 0\)) to 65\%, and remains robust across larger \(z\) and wider base bands.

\textbf{SeqSC composes cleanly with token-level ratio clipping.} Composing per-token TIS clipping \(g_t(v) = \min(r_t(v), 2)\) with \hyperref[eq-estimator]{Equation~(6)} preserves zero expected drift (\hyperref[thm-exact]{Theorem~1} and \hyperref[prop-special]{Proposition~2}(g)) while bounding single-token policy shifts under stale samplers. On the dense models, adding this token clip to TOPR + SeqSC eliminates staleness collapses and lifts evaluation accuracy over TOPR + SC across 0.6B, 4B, and 8B (by up to 35.2 points at 0.6B, \hyperref[tab-steps_ablation]{Table~11}), with only a small trade-off under noise and quantization. On Qwen3-30B-A3B (\hyperref[sec-tuning]{Appendix~C.3}), however, per-token clipping lowers accuracy from 54.6\% to 52.2\%, so TOPR + SeqSC omits it there. Seq-TIS + SeqSC retains per-token clipping on every model to curb strong-mismatch collapses (\hyperref[tab-steps_ablation]{Table~11}). Default GSPO + SeqSC omits it, and adding it under 64-step staleness at 0.6B (\hyperref[sec-grid]{Appendix~E.2}) lifts evaluation accuracy from 56.6\% to 75.1\%, mirroring how token-level SC pairs with TIS under staleness~(\hyperlink{ref-score_centering}{Marek \& Ryabinin, 2026}).

\section{Conclusion}\label{sec-conclusion}

Training-inference mismatch introduces reward-independent drift into language model policy gradients, and existing score centering cancels that drift only for unweighted or token-level methods. Sequence-level score centering (SeqSC) brings exact score centering to sequence-level RL: where SC subtracts the expected score, SeqSC subtracts the expected weighted score. By enforcing each base method's sequence bound sequentially via optional stopping, either masking out-of-bound suffixes at zero or clipping them at the stopped ratio, SeqSC keeps every candidate token's expected weight in closed form at each prefix, eliminating drift for any policy and sampler at no extra per-step cost.

Applied to Seq-TIS, GSPO, and TOPR, SeqSC trains Qwen3 models from 4B to 30B and every quantized sampler with zero collapses, while improving mean evaluation accuracy over token-level SC across fifteen mismatch settings by 14.6, 12.7, and 6.6 points, respectively. Overall, TOPR + SeqSC achieves the highest evaluation accuracy across methods, and on Qwen3-30B-A3B without routing replay GSPO + SeqSC leads in evaluation accuracy while reducing the training steps needed to match SC by roughly half. Where RL post-training uses token-level weights, standard SC suffices; where it uses sequence-level weights, SeqSC provides its exact counterpart.

\phantomsection\label{note-2}\noindent\textbf{Appendix Contents} \begin{center}
\begin{tabular}{lll}
\toprule
\textbf{\hyperref[sec-proofs]{Appendix~A}} & Formal Proofs and Exact Tabular Drift & expands \hyperref[sec-limit]{Sections~3}, \hyperref[sec-stop]{4.1} and~\hyperref[sec-exactness_thm]{4.2} \\
\textbf{\hyperref[sec-instances_full]{Appendix~B}} & Method Configurations and Implementation & expands \hyperref[sec-instances]{Sections~4.3} and~\hyperref[sec-impl]{4.4} \\
\textbf{\hyperref[sec-experimental_details]{Appendix~C}} & Experimental Setup and Protocol & expands \hyperref[sec-setup]{Section~5.1} \\
\textbf{\hyperref[sec-results_full]{Appendix~D}} & Complete Experimental Results & expands \hyperref[sec-need]{Sections~5.2} to~\hyperref[sec-speed]{5.4} \\
\textbf{\hyperref[sec-analysis_full]{Appendix~E}} & Extended Analysis and Ablations & expands \hyperref[sec-analysis]{Section~6} \\
\textbf{\hyperref[sec-related]{Appendix~F}} & Related Work & expands \hyperref[sec-intro]{Sections~1} and~\hyperref[sec-background]{2} \\
\bottomrule
\end{tabular}
\end{center}

\appendix

\section{Formal Proofs and Exact Tabular Drift}\label{sec-proofs}

This appendix provides the formal martingale setup, exactness proofs, and exact tabular drift enumeration supporting \hyperref[sec-limit]{Sections~3}, \hyperref[sec-stop]{4.1} and~\hyperref[sec-exactness_thm]{4.2}.

\textbf{Probabilistic setup.} Fix an input prompt and a finite vocabulary \(\mathcal{V}\). The sampler \(q\) generates tokens \(y_1, y_2, \dots\) autoregressively until emitting an end-of-sequence token or reaching the maximum length \(L\), so the response length \(T \le L\) is a bounded stopping time with respect to the natural filtration \(\mathcal{F}_t = \sigma(y_1, \dots, y_{\min(t, T)})\). Conditioning on a live prefix \(y_{<t}\) (\(t \le T\)) is conditioning on \(\mathcal{F}_{t-1}\); we call any quantity determined by \(y_{<t}\) alone predictable (\(\mathcal{F}_{t-1}\)-measurable). At every live prefix, we assume that the differentiable policy \(p_t(\cdot) = p_\theta(\cdot \mid y_{<t})\) and the sampler \(q_t(\cdot) = q(\cdot \mid y_{<t})\) are strictly positive on a common support \(\mathcal{S}_t \subseteq \mathcal{V}\) (summing over \(\mathcal{S}_t\), where \(\sum_{v \in \mathcal{S}_t} p_t(v) = \sum_{v \in \mathcal{S}_t} q_t(v) = 1\)), and we take the score \(s_t(v) = \nabla_\theta \log p_t(v)\) with the prefix \(y_{<t}\) and sampler \(q\) held fixed. This ensures both \(\mathbb{E}_{q_t}[r_t] = \sum_{v \in \mathcal{S}_t} q_t(v)\,(p_t(v) / q_t(v)) = 1\) and \(\sum_{v \in \mathcal{S}_t} p_t(v)\, s_t(v) = \nabla_\theta \sum_{v \in \mathcal{S}_t} p_t(v) = 0\); throughout this appendix, all expectations and centering sums are evaluated under the full distribution \(q_t\) (the top-\(k\) tail model used in training is analyzed in \hyperref[sec-topk_ablation]{Appendix~B.2}). For \(t > T\), we set \(f_t \equiv 1\) and assign zero score and zero centering after the end of the response. Fixing either advantage sign (\(A \ge 0\) or \(A < 0\)), sign-dependent bounds (such as PPO's one-sided rule) select a predictable bound \(\mathcal{B}_t\) at each step, matching the exactness convention for sign-dependent token-level clipping in \hyperlink{ref-score_centering}{Marek \& Ryabinin (2026}). When both the exponent \(a_t\) and bound \(\mathcal{B}_t\) are \(\mathcal{F}_{t-1}\)-measurable, \(\tau = \min\{t \le T : M_t \notin \mathcal{B}_t\}\) (with \(\tau = T + 1\) if \(M_t \in \mathcal{B}_t\) for all \(t \le T\)) is a stopping time satisfying \(\min(\tau, T) \le L\).

\subsection{Token-Level SC Drift on Sequence-Level Weights}\label{sec-3}

\phantomsection\label{prop-scseq}\noindent\textbf{Proposition 1 (Drift of token-level SC on sequence-level weights).} Let \(w(y)\) be any sequence-level weight and, on \(\{t \le T\}\), define \(W_t(v) = \mathbb{E}_q[w(y) \mid \mathcal{F}_{t-1},\, y_t = v]\).

\begin{itemize}
\item[(a)] On \(\{t \le T\}\), weighting token-level centered scores by \(w(y)\) leaves conditional expectation \(\mathbb{E}_q[w(y)(s_t(y_t) - \bar{s}_t) \mid \mathcal{F}_{t-1}] = \mathrm{Cov}_{q_t}(W_t(y_t),\, s_t(y_t))\), establishing \hyperref[eq-residual]{Equation~(4)}.
\item[(b)] For the unclipped sequence ratio \(w(y) = r(y)\), this conditional covariance on \(\{t \le T\}\) equals \(-M_{t-1}\, \bar{s}_t\) with \(M_{t-1} = \prod_{u < t} r_u(y_u)\). Averaged over prefixes under a constant advantage \(A\), position \(t\) acquires drift \(-A\, \mathbb{E}_p[\boldsymbol{1}\{t \le T\}\, \bar{s}_t]\), equal in form and opposite in sign to unweighted REINFORCE's drift \(+A\, \mathbb{E}_q[\boldsymbol{1}\{t \le T\}\, \bar{s}_t]\), whereas unclipped \(r(y)\) alone has zero drift.
\end{itemize}

\phantomsection\label{proof-4}\emph{Proof.} (a)~On \(\{t \le T\}\), conditioning on \(\mathcal{F}_t\) gives \(\mathbb{E}_q[w(y)\, s_t(y_t) \mid \mathcal{F}_{t-1}] = \mathbb{E}_{q_t}[W_t\, s_t]\), while predictability of \(\bar{s}_t\) gives \(\mathbb{E}_q[w(y)\, \bar{s}_t \mid \mathcal{F}_{t-1}] = \mathbb{E}_{q_t}[W_t]\, \mathbb{E}_{q_t}[s_t]\); subtracting yields \(\mathrm{Cov}_{q_t}(W_t(y_t), s_t(y_t))\). (b)~Because prefix importance ratios form a martingale with \(r_u \equiv 1\) for \(u > T\), \(W_t(v) = M_{t-1}\, r_t(v)\) on \(\{t \le T\}\). Hence \(\mathbb{E}_{q_t}[W_t\, s_t] = M_{t-1} \sum_v p_t(v)\, s_t(v) = 0\) and \(\mathbb{E}_{q_t}[W_t] = M_{t-1}\), giving covariance \(-M_{t-1}\, \bar{s}_t\); since \(\{t \le T\} \in \mathcal{F}_{t-1}\) and \(M_{t-1} = p(y_{<t}) / q(y_{<t})\) on \(\{t \le T\}\), prefix change of measure gives \(\mathbb{E}_q[\boldsymbol{1}\{t \le T\}\, M_{t-1}\, \bar{s}_t] = \mathbb{E}_p[\boldsymbol{1}\{t \le T\}\, \bar{s}_t]\).□

\subsection{Exactness of SeqSC and Special Cases}\label{sec-5}

\phantomsection\label{proof-6}\emph{Proof of \hyperref[thm-exact]{Theorem~1}.} Fix either sign of \(A\) so that \((a_t, \mathcal{B}_t)\) is \(\mathcal{F}_{t-1}\)-measurable at every step (writing \(a_t\) for the general predictable exponent of \hyperref[prop-special]{Proposition~2}(c), with \(a_t \equiv a\) in \hyperref[thm-exact]{Theorem~1}), and let \(M_{\mathrm{stop}} = M_{\min(\tau, T)}\). For any predictable per-token factor \(g_t(v)\) (\(g_t \equiv 1\) in \hyperref[thm-exact]{Theorem~1}, and general predictable \(g_t\) in \hyperref[prop-special]{Proposition~2}(g)), we establish the prefix-level identity

\begin{equation}
\mathbb{E}_q\!\big[\, \boldsymbol{1}\{t \le T\}\; w_t\; g_t(y_t)\; s_t(y_t) \,\big|\, \mathcal{F}_{t-1} \big] \;=\; \boldsymbol{1}\{t \le T\}\; c_t
\tag{10}\label{eq-exact}
\end{equation}

for every \(t \in \{1, \dots, L\}\), where \(c_t = \sum_v q_t(v)\, W_t(v)\, g_t(v)\, s_t(v)\) with \((w_t, W_t(v))\) given by \hyperref[eq-expweight]{Equation~(9)}. Because \(\mu_t = \sum_v q_t(v)\, r_t(v)^{a_t} > 0\) is \(\mathcal{F}_{t-1}\)-measurable on \(\{t \le T\}\) and \(\mathbb{E}_{q_t}[f_t] = 1\) (with \(f_t \equiv 1\) for \(t > T\)), the running product \(M_t = \prod_{u=1}^{t} f_u(y_u)\) is a martingale under \(q\) with \(M_0 = 1\). Since \(\min(\tau, T) \le L\) is a bounded stopping time, Doob's optional stopping theorem implies that the stopped process \(N_s = M_{\min(s, \tau, T)}\) (\(s = 0, \dots, L\)) is also a martingale with terminal value \(N_L = M_{\mathrm{stop}}\) and \(\mathbb{E}_q[M_{\mathrm{stop}} \mid \mathcal{F}_t] = N_t\).

Fix \(t \le L\). Because \(T\) is a stopping time, \(\{t \le T\} = \{T \le t - 1\}^{\mathrm{c}} \in \mathcal{F}_{t-1}\); restricting ``no earlier boundary crossing'' to live prefixes gives \(\{t \le T,\, t \le \tau\} = \{t \le T\} \cap \bigcap_{u < t} \{M_u \in \mathcal{B}_u\} \in \mathcal{F}_{t-1}\) and \(\{t \le T,\, t > \tau\} = \{t \le T\} \setminus \{t \le T,\, t \le \tau\} \in \mathcal{F}_{t-1}\) (accounting for early termination \(T < t - 1\), where \(\tau = T + 1 < t\)). First consider stop-and-mask, where \(w_t = M_{\mathrm{stop}}\, \boldsymbol{1}\{t < \tau\}\). On \(\{t \le T\}\), \(\{t < \tau\} = \{t \le \tau\} \cap \{M_t \in \mathcal{B}_t\} \in \mathcal{F}_t\) is determined once \(y_t\) is drawn, and \(N_t = M_t\) on \(\{t \le T,\, t < \tau\}\); since \(g_t(y_t)\, s_t(y_t)\) is \(\mathcal{F}_t\)-measurable, conditioning through \(\mathcal{F}_t\) gives

\phantomsection\label{eq-7}
\begin{equation*}
\begin{aligned}
&\mathbb{E}_q\!\big[\boldsymbol{1}\{t \le T\}\, M_{\mathrm{stop}}\, \boldsymbol{1}\{t < \tau\}\, g_t(y_t)\, s_t(y_t) \,\big|\, \mathcal{F}_{t-1}\big] \\
&\quad= \mathbb{E}_q\!\big[\boldsymbol{1}\{t \le T,\, t \le \tau\}\, \boldsymbol{1}\{M_t \in \mathcal{B}_t\}\, g_t(y_t)\, s_t(y_t)\, \mathbb{E}_q[N_L \mid \mathcal{F}_t] \,\big|\, \mathcal{F}_{t-1}\big] \\
&\quad= \boldsymbol{1}\{t \le T,\, t \le \tau\} \sum_v q_t(v)\, M_{t-1} f_t(v)\, \boldsymbol{1}\!\big\{M_{t-1} f_t(v) \in \mathcal{B}_t\big\}\, g_t(v)\, s_t(v),
\end{aligned}
\end{equation*}

matching \(\boldsymbol{1}\{t \le T\}\, c_t\) under stop-and-mask in \hyperref[eq-expweight]{Equation~(9)} (at a crossing \(t = \tau\), \(w_\tau = 0\) whereas \(c_\tau\) can remain nonzero; for \(t > \tau\), \(W_t(v) = 0\)).

Next consider stop-and-clip, where \(w_t = M_{\mathrm{stop}}\) for all \(t \le T\). On \(\{t \le T,\, t \le \tau\}\), \(\min(t, \tau, T) = t\), so \(\mathbb{E}_q[N_L \mid \mathcal{F}_t] = N_t = M_t = M_{t-1} f_t(y_t)\); on \(\{t \le T,\, t > \tau\}\), \(\min(t, \tau, T) = \tau\), so \(\mathbb{E}_q[N_L \mid \mathcal{F}_t] = N_t = M_\tau\). Averaging over \(y_t \sim q_t\) yields \(\sum_v q_t(v)\, M_{t-1} f_t(v)\, g_t(v)\, s_t(v)\) on \(\{t \le T,\, t \le \tau\}\) and \(\sum_v q_t(v)\, M_\tau\, g_t(v)\, s_t(v)\) on \(\{t \le T,\, t > \tau\}\), matching \(\boldsymbol{1}\{t \le T\}\, c_t\) under stop-and-clip in \hyperref[eq-expweight]{Equation~(9)}. Setting \(g_t \equiv 1\), summing \hyperref[eq-exact]{Equation~(10)} over \(t = 1, \dots, L\), and taking expectations under \(q\) gives \(\mathbb{E}_{y \sim q}[\hat{g}_{\mathrm{SeqSC}}] = 0\) for any constant advantage \(A\) of the fixed sign.□

\phantomsection\label{remark-8}Remark (Rollout sum versus realized token-count normalization). \hyperref[thm-exact]{Theorem~1} applies directly to the rollout sum \(\hat{g}_{\mathrm{SeqSC}}\) (and to any batch sum divided by a fixed constant). When a batch sum \(G = \sum_i \hat{g}_{\mathrm{SeqSC}, i}\) is divided by the realized batch token count \(N = \sum_i T_i > 0\) as in \hyperref[eq-batch_obj]{Equation~(17)} (\hyperref[sec-experimental_details]{Appendix~C}), a constant advantage implies \(\mathbb{E}_q[G] = 0\) and hence the exact identity \(\mathbb{E}_q[G / N] = \mathrm{Cov}_q(G,\, N^{-1})\), which can be nonzero in finite batches when \(T_i\) is random and vanishes under a fixed divisor.

\phantomsection\label{cor-signal}\noindent\textbf{Corollary 1 (Covariance form of the learning signal).} If the advantage \(A\) selects the same sign rule almost surely under \(q\) (\(A \ge 0\) a.s. or \(A < 0\) a.s.), token \(t\)'s centered update \(\hat{g}_t = A\, w_t\, g_t(y_t)\, s_t(y_t) - A\, c_t\) on \(\{t \le T\}\) satisfies

\begin{equation}
\mathbb{E}_q\!\big[\hat{g}_t \,\big|\, \mathcal{F}_{t-1}\big] \;=\; \mathrm{Cov}_q\!\big(A,\; w_t\, g_t(y_t)\, s_t(y_t) \,\big|\, \mathcal{F}_{t-1}\big).
\tag{11}\label{eq-cor}
\end{equation}

More generally, for any signed advantage \(A\), let \(A^{\pm} = \max(\pm A, 0)\) and let \(X_t^{\pm} = w_t^{\pm} g_t^{\pm}(y_t)\, s_t(y_t) - c_t^{\pm}\) denote the centered score evaluated on every continuation under the fixed predictable rule for \(A \ge 0\) and for \(A < 0\), respectively. Then on \(\{t \le T\}\),

\phantomsection\label{eq-9}
\begin{equation*}
\mathbb{E}_q\!\big[\hat{g}_t \,\big|\, \mathcal{F}_{t-1}\big] \;=\; \mathrm{Cov}_q\!\big(A^{+},\; X_t^{+} \,\big|\, \mathcal{F}_{t-1}\big) \;-\; \mathrm{Cov}_q\!\big(A^{-},\; X_t^{-} \,\big|\, \mathcal{F}_{t-1}\big).
\end{equation*}

\phantomsection\label{proof-10}\emph{Proof of \hyperref[cor-signal]{Corollary~1}.} When \(A\) selects a single sign rule almost surely under \(q\), \((a_t, \mathcal{B}_t, g_t)\) is predictable and \hyperref[eq-exact]{Equation~(10)} gives \(\mathbb{E}_q[X_t \mid \mathcal{F}_{t-1}] = 0\) on \(\{t \le T\}\) for \(X_t = w_t\, g_t(y_t)\, s_t(y_t) - c_t\). By the covariance identity, \(\mathbb{E}_q[A\, X_t \mid \mathcal{F}_{t-1}] = \mathrm{Cov}_q(A, X_t \mid \mathcal{F}_{t-1})\); since \(c_t\) is \(\mathcal{F}_{t-1}\)-measurable, dropping it from the second argument yields \hyperref[eq-cor]{Equation~(11)} (when \(a = 0\), \(g_t \equiv 1\), and \(1 \in \mathcal{B}_t\) on \(\{t \le T\}\), \(w_t \equiv 1\), recovering \hyperref[eq-sc]{Equation~(2)}). For a general advantage taking both signs, \(\hat{g}_t = A^{+} X_t^{+} - A^{-} X_t^{-}\) holds pointwise on \(\{t \le T\}\) (including when \(A = 0\), where \(A^{+} = A^{-} = 0\)). Applying \hyperref[eq-exact]{Equation~(10)} once to the fixed positive-sign rule and once to the fixed negative-sign rule on every continuation under \(q\) (without conditioning on the realized sign of \(A\), which could alter the future token law) gives \(\mathbb{E}_q[X_t^{+} \mid \mathcal{F}_{t-1}] = \mathbb{E}_q[X_t^{-} \mid \mathcal{F}_{t-1}] = 0\) on \(\{t \le T\}\), and linearity with the covariance identity yields the two-term decomposition.□

\phantomsection\label{prop-special}\noindent\textbf{Proposition 2 (Special cases and step-factor properties).} Under the setup of \hyperref[thm-exact]{Theorem~1}, for the SeqSC update of \hyperref[eq-estimator]{Equation~(6)}:

\begin{itemize}
\item[(a)] If \(a = 0\), \(g_t \equiv 1\), and \(1 \in \mathcal{B}_t\) at every live prefix, then \(\hat{g}_{\mathrm{SeqSC}} = A \sum_{t=1}^{T} (s_t(y_t) - \bar{s}_t)\), recovering unweighted score centering (REINFORCE + SC).
\item[(b)] On-policy (\(p = q\)), if \(g_t \equiv 1\) and \(1 \in \mathcal{B}_t\) at every live prefix, then \(\hat{g}_{\mathrm{SeqSC}} = A \sum_{t=1}^{T} s_t(y_t)\), recovering standard REINFORCE.
\item[(c)] \hyperref[thm-exact]{Theorem~1} holds for any predictable step-dependent exponent \(a_t \ge 0\). For \(0 < a_t < 1\), Jensen's inequality gives \(\mu_t \le (\mathbb{E}_{q_t}[r_t])^{a_t} = 1\) and \(a_t\,\mathbb{E}_{q_t}[\log r_t] \le \mathbb{E}_{q_t}[\log f_t] \le 0\); under small mismatch \(r_t = 1 + \epsilon h\) (\(\mathbb{E}_{q_t}[h] = 0\)) at a fixed prefix and \(a_t\), \(\log \mu_t = -\tfrac{1}{2} a_t(1 - a_t)\,\epsilon^{2}\,\mathbb{E}_{q_t}[h^{2}] + O(\epsilon^{3}) = -a_t(1 - a_t)\,\mathrm{KL}(q_t \,\|\, p_t) + O(\epsilon^{3})\), so \(\mathbb{E}_{q_t}[\log f_t] = -a_t^{2}\,\mathrm{KL}(q_t \,\|\, p_t) + O(\epsilon^{3})\).
\item[(d)] Setting \(a = 1\) in \hyperref[eq-factor]{Equation~(7)} gives \(\mu_t = 1\) and \(M_t = \prod_{u=1}^{t} r_u(y_u)\), the exact prefix importance ratio.
\item[(e)] For any upper stopping threshold \(c > 0\), \hyperref[thm-exact]{Theorem~1} holds unchanged when \(f_t\) at \(a = 1\) is replaced by the overshoot-capped unit-mean factor \(\tilde{f}_t(v) = \min(r_t(v), c / M_{t-1}) + \eta_t\) with \(\eta_t = 1 - \mathbb{E}_{q_t}[\min(r_t, c / M_{t-1})]\).
\item[(f)] Stop-and-clip (\(w_t = M_{\mathrm{stop}}\) for all \(t \le T\)) equivalently corresponds to setting the predictable exponent \(a'_t = a_t\, \boldsymbol{1}\{t \le \tau\}\) under an unbounded set \(\mathcal{B}'_t = (0, \infty)\), centering positions \(t \le \tau\) by \(\sum_v q_t(v)\, M_{t-1} f_t(v)\, s_t(v)\) and positions \(t > \tau\) by \(M_\tau\, \bar{s}_t\).
\item[(g)] If for each candidate \(v\), \(g_t(v)\) is determined by prefix \(y_{<t}\) (such as \(g_t(v) = \min(r_t(v), c_{\mathrm{tok}})\)), then \(c_t = \sum_v q_t(v)\, W_t(v)\, g_t(v)\, s_t(v)\) satisfies \hyperref[eq-exact]{Equation~(10)} under both stop-and-mask and stop-and-clip, centering positions \(t > \tau\) under stop-and-clip by \(M_\tau \sum_v q_t(v)\, g_t(v)\, s_t(v)\) and recovering token-level SC composed with \(g_t\)~(\hyperlink{ref-score_centering}{Marek \& Ryabinin, 2026}) at \(a = 0\) whenever \(1 \in \mathcal{B}_t\) on \(\{t \le T\}\).
\end{itemize}

\phantomsection\label{proof-11}\emph{Proof.} (a)~At \(a = 0\) with \(g_t \equiv 1\), \(f_t \equiv 1\) gives \(M_t \equiv 1 \in \mathcal{B}_t\) on \(\{t \le T\}\), so \(\tau = T + 1\), \(w_t = W_t(v) = 1\), and \(c_t = \bar{s}_t\). (b)~When \(p = q\) with \(g_t \equiv 1\), \(r_t \equiv 1\) gives \(f_t \equiv 1\) and \(M_t \equiv 1 \in \mathcal{B}_t\) on \(\{t \le T\}\), so \(\tau = T + 1\) and \(c_t = \sum_v p_t(v)\, s_t(v) = 0\). (c)~The proof of \hyperref[thm-exact]{Theorem~1} uses only \(\mathbb{E}_{q_t}[f_t] = 1\) and that \(\tau\) is a stopping time, both preserved when \(a_t\) is \(\mathcal{F}_{t-1}\)-measurable. For \(0 < a_t < 1\), concavity of \(x \mapsto x^{a_t}\) on \((0, \infty)\) gives \(\mu_t = \mathbb{E}_{q_t}[r_t^{a_t}] \le (\mathbb{E}_{q_t}[r_t])^{a_t} = 1\) (so \(\log \mu_t \le 0\) and \(\mathbb{E}_{q_t}[\log f_t] = a_t\,\mathbb{E}_{q_t}[\log r_t] - \log \mu_t \ge a_t\,\mathbb{E}_{q_t}[\log r_t]\)), while concavity of \(\log\) gives \(\mathbb{E}_{q_t}[\log f_t] \le \log \mathbb{E}_{q_t}[f_t] = 0\). Expanding \((1 + \epsilon h)^{a_t} = 1 + a_t \epsilon h - \tfrac{1}{2} a_t(1 - a_t)\epsilon^{2} h^{2} + O(\epsilon^{3})\) and \(-\log(1 + \epsilon h) = -\epsilon h + \tfrac{1}{2}\epsilon^{2} h^{2} + O(\epsilon^{3})\) under \(\mathbb{E}_{q_t}[h] = 0\) yields \(\log \mu_t = -\tfrac{1}{2}a_t(1 - a_t)\epsilon^{2}\mathbb{E}_{q_t}[h^{2}] + O(\epsilon^{3})\) and \(\mathrm{KL}(q_t \,\|\, p_t) = \mathbb{E}_{q_t}[-\log r_t] = \tfrac{1}{2}\epsilon^{2}\mathbb{E}_{q_t}[h^{2}] + O(\epsilon^{3})\). (d)~At \(a = 1\), \(\mu_t = \sum_v p_t(v) = 1\). (e)~On \(\{t \le T\}\), \(M_{t-1} > 0\), so both \(c / M_{t-1}\) and \(\eta_t = 1 - \mathbb{E}_{q_t}[\min(r_t, c / M_{t-1})]\) are \(\mathcal{F}_{t-1}\)-measurable with \(\mathbb{E}_{q_t}[\tilde{f}_t] = 1\) and \(\tilde{f}_t > 0\), so \hyperref[thm-exact]{Theorem~1} applies directly. (f)~Since \(\{t \le T,\, t \le \tau\} \in \mathcal{F}_{t-1}\), \(a'_t\) is predictable on \(\{t \le T\}\); setting \(f'_t = f_t\) for \(t \le \tau\) and \(f'_t = 1\) for \(t > \tau\) preserves unit conditional mean with terminal product \(M'_T = M_{\mathrm{stop}}\). (g)~Because \(g_t(v)\) is \(\mathcal{F}_{t-1}\)-measurable for each \(v \in \mathcal{V}\), \(g_t(y_t)\, s_t(y_t)\) is \(\mathcal{F}_t\)-measurable, so \hyperref[eq-exact]{Equation~(10)} applies directly with \(W_t(v) = M_\tau\) for \(t > \tau\) under stop-and-clip and \(W_t(v) \equiv 1\) at \(a = 0\) when \(1 \in \mathcal{B}_t\).□

\subsection{Exact Drift in a Tabular MDP}\label{sec-toy}

To verify \hyperref[prop-scseq]{Proposition~1} and \hyperref[thm-exact]{Theorem~1} numerically without Monte Carlo sampling error, we evaluate exact expected gradients in a tabular autoregressive MDP over vocabulary size \(V\) and horizon \(T\) with prefix-indexed logits, paired with a sampler that perturbs trainer logits by fixed Gaussian noise of scale \(\sigma\). Enumerating all \(V^T\) rollouts gives the exact expected gradient under constant advantage, normalized by unweighted REINFORCE's drift across three \((V, T, \sigma)\) configurations: (4, 6, 0.3), (4, 6, 1), and (3, 9, 0.5), averaged over three random initializations per configuration (\hyperref[tab-toy]{Table~4}).

Unclipped sequence importance sampling (\(w = r(y)\)) has zero drift alone, whereas adding token-level SC introduces 0.93 to 0.99 of REINFORCE's drift (\hyperref[prop-scseq]{Proposition~1}). Bounded sequence-level methods (Seq-TIS, GSPO, and TOPR) leave substantial drift both alone and with token-level SC: for example, on negative rollouts in GSPO, token-level SC leaves normalized drift of 0.78, 0.44, and 0.32 from the lowest to highest noise scale. By contrast, every SeqSC configuration eliminates drift up to floating-point precision (\(< 10^{-14}\)), whether masking tokens from \(\tau\) onward under stop-and-mask (which masks 3 to 6\% of tokens in GSPO + SeqSC and 4 to 24\% of negative-rollout tokens when negative rollouts use stop-and-mask in Seq-TIS), holding them at \(M_{\mathrm{stop}}\) under stop-and-clip, or composing with per-token clipping.

\begin{table}[t]
\caption{\textbf{SeqSC cancels the tabular MDP drift left by token-level SC on sequence ratios.} Exact constant-advantage drift normalized by unweighted REINFORCE (worst-case sign of \(A\)), reported as the range across three \((V, T, \sigma)\) configurations.}\label{tab-toy}
\centering
\begin{tabular}{lll}
\toprule
\lxBeginTableHead
\lxTableColumnHead \textbf{Base method} & \lxTableColumnHead \textbf{Centering variant} & \lxTableColumnHead \textbf{Normalized drift} \\
\lxEndTableHead
\midrule
Unclipped sequence ratio & none & \(<10^{-14}\) \\
 & token-level SC & 0.93 to 0.99 \\
\midrule
REINFORCE & SC & \(<10^{-14}\) \\
TIS & none & 0.02 to 0.16 \\
 & SC & \(<10^{-14}\) \\
\midrule
Seq-TIS & none & 0.12 to 0.24 \\
 & token-level SC & 0.35 to 0.87 \\
 & stopped ratio + token-level SC & 0.80 to 0.98 \\
 & SeqSC (stop-and-clip) & \(<10^{-14}\) \\
 & SeqSC (stop-and-clip) + TIS & \(<10^{-14}\) \\
 & SeqSC (clip on \(A \ge 0\), mask on \(A < 0\)) + TIS & \(<10^{-14}\) \\
\midrule
GSPO & none & 0.70 to 1.12 \\
 & token-level SC & 0.32 to 0.78 \\
 & stopped ratio + token-level SC & 0.13 to 0.25 \\
 & SeqSC (stop-and-mask) & \(<10^{-14}\) \\
\midrule
TOPR & none & 1.00 \\
 & token-level SC & 0.22 to 0.44 \\
 & stopped ratio + token-level SC & 0.28 to 0.50 \\
 & SeqSC (stop-and-clip) & \(<10^{-14}\) \\
 & SeqSC (stop-and-clip) + TIS & \(<10^{-14}\) \\
\bottomrule
\end{tabular}
\end{table}
   
\section{Method Configurations and Implementation}\label{sec-instances_full}

This appendix provides the finite-length prefix calibration formulas, complete method comparison, configuration-level exactness verification, top-\(k\) evaluation, and reference JAX implementation supporting \hyperref[sec-instances]{Sections~4.3} and~\hyperref[sec-impl]{4.4}.

\subsection{Prefix Calibration and Complete Method Comparison}\label{sec-widening}

\textbf{Prefix band widening for GSPO.} Because GSPO's band \([\ell, h]\) is calibrated for completed rollouts of up to \(L\) tokens, GSPO + SeqSC widens the log-band at prefix \(t\) according to the remaining fluctuation of \(\log M\):

\begin{equation}
\mathcal{B}_t \;=\; \big[\ell\, e^{-\delta_t},\; h\, e^{\delta_t}\big], \qquad
\delta_t \;=\; z\, a \sqrt{(L - n_t)_+\, S_t / n_t}, \qquad S_t \;=\; \sum_{u \le t} \mathrm{Var}_{q_u}(\log r_u),
\tag{12}\label{eq-band}
\end{equation}

where \(n_t\) counts completion tokens generated up to position \(t\) and \(S_t / n_t\) estimates the average per-token log-ratio variance along the prefix. Over \((L - n_t)_+\) remaining steps, \(\log M\) accumulates variance approximately equal to \(a^2 (L - n_t)_+ S_t / n_t\); setting \(z = 1\) widens the band by one standard deviation (\hyperref[fig-band]{Figure~8}). Because \(\mathrm{Var}_{q_u}(\log r_u)\) is computed from next-token candidate distributions at prefix \(y_{<u}\) rather than the sampled token \(y_u\), \(\mathcal{B}_t\) is predictable. Under PPO's one-sided rule, \(A \ge 0\) checks only the upper bound \(h\, e^{\delta_t}\), while \(A < 0\) checks the lower bound \(\ell\, e^{-\delta_t}\) together with dual clipping at \(3\) from \texttt{verl}'s GSPO implementation~(\hyperlink{ref-verl}{Sheng et~al., 2024}).

\begin{figure}[t]
\centering
\includegraphics[width=\linewidth,alt={Widened prefix bands absorb early variance and narrow to GSPO's target band.}]{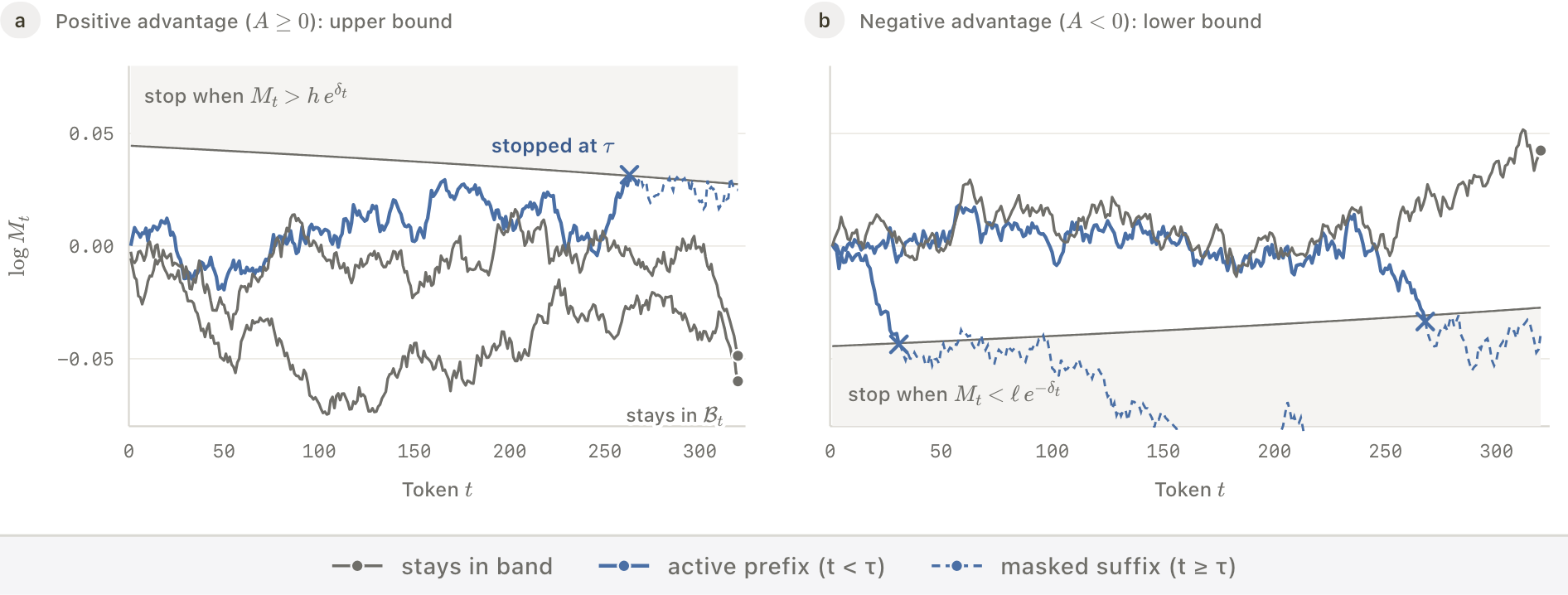}
\caption{\textbf{Widened prefix bands absorb early variance and narrow to GSPO's target band.} Illustrative \(\log M_t\) trajectories for positive \textbf{(a)} and negative \textbf{(b)} rollout advantages; crosses mark stopping at \(\tau\), after which tokens are masked (dashed).}\label{fig-band}
\end{figure}

\textbf{Overshoot capping for TOPR and Seq-TIS.} When bounding an unnormalized sequence ratio (\(a = 1\)) at an upper stopping threshold \(c > 0\) (\(c = 2\) for Seq-TIS and \(c = 1\) for negative rollouts in TOPR), an uncapped factor \(f_t(v) = r_t(v)\) could jump from \(M_{t-1} \le c\) to \(M_\tau \gg c\) in one high-ratio step and inflate \(M_{\mathrm{stop}}\) across the rollout. To bound single-step overshoot while preserving unit conditional mean, we cap each step factor at \(c / M_{t-1}\) and add back the truncated probability mass as a predictable shift \(\eta_t\):

\begin{equation}
\tilde{f}_t(v) \;=\; \min\!\big(r_t(v),\, c / M_{t-1}\big) + \eta_t, \qquad
\eta_t \;=\; 1 - \mathbb{E}_{q_t}\!\big[\min(r_t,\, c / M_{t-1})\big],
\tag{13}\label{eq-room}
\end{equation}

setting \(M_t = \prod_{u=1}^{t} \tilde{f}_u(y_u)\). Because both \(c / M_{t-1}\) and \(\eta_t \in [0, 1]\) depend only on prefix \(y_{<t}\), \(\mathbb{E}_{q_t}[\tilde{f}_t] = 1\) holds identically for every \(c > 0\) (\hyperref[prop-special]{Proposition~2}(e)). When \(M_0 = 1 \le c\), \(M_{\mathrm{stop}} \le 2c\) for any trainer and sampler: without a boundary crossing \(M_T \le c \le 2c\), and at a crossing \(\tau \ge 1\) we have \(M_{\tau - 1} \le c\) and hence \(M_\tau = \min(M_{\tau - 1} r_\tau, c) + M_{\tau - 1}\, \eta_\tau \le c + c\, \eta_\tau \le 2c\) (at most \(4\) for Seq-TIS and at most \(2\) for TOPR; see \hyperref[alg-topr]{Algorithms~2} and~\hyperref[alg-seqtis]{3}). \hyperref[tab-grid]{Table~5} summarizes the token-level and sequence-level policy-gradient methods in a unified comparison extending \hyperlink{ref-score_centering}{Marek \& Ryabinin (2026}).

\begin{table}[t]
\caption{\textbf{Closed-form prefix weights unify token-level SC and sequence-level SeqSC estimators.} Statistic, bound, boundary rule, target rollouts, and centering term \(c_t\) in \hyperref[eq-form]{Equation~(3)}, with \(g_t(v) = \min(r_t(v), 2)\) (omitted at 30B for TOPR + SeqSC; \(^{*}\)Seq-TIS + SeqSC uses stop-and-mask on \(A < 0\) at 0.6B and 30B; \hyperref[sec-tuning]{Appendix~C.3}).}\label{tab-grid}
\centering
\begin{tabular}{llllll}
\toprule
\lxBeginTableHead
\lxTableColumnHead \textbf{Method} & \lxTableColumnHead \textbf{Statistic} & \lxTableColumnHead \textbf{Bound} & \lxTableColumnHead \textbf{At bound} & \lxTableColumnHead \textbf{Rollouts} & \lxTableColumnHead \textbf{Centering term \(c_t\)} \\
\lxEndTableHead
\midrule
REINFORCE + SC & none & unbounded & no stop & all & \(\bar{s}_t\) (exact) \\
TIS + SC & \(r_t(y_t)\) & \(\le 2\) & clip & all & \(\sum_v q_t(v)\, g_t(v)\, s_t(v)\) (exact) \\
\midrule
Seq-TIS & \(r(y)\) & \(\le 2\) & clip & all & \(0\) \\
Seq-TIS + SC & \(r(y)\) & \(\le 2\) & clip & all & \(w(y)\, \bar{s}_t\) \\
Seq-TIS + SeqSC & \(M_t\) (\(a = 1\)) & \(\le 2\) & stop-and-clip\(^{*}\) & all & \(\sum_v q_t(v)\, W_t(v)\, g_t(v)\, s_t(v)\) (exact) \\
\midrule
GSPO & \(r(y)^{1/T}\) & \([0.9997, 1.0004]\) & mask rollout & one-sided (PPO) & \(0\) \\
GSPO + SC & \(r(y)^{1/T}\) & \([0.9997, 1.0004]\) & mask rollout & one-sided (PPO) & \(w(y)\, \bar{s}_t\) \\
GSPO + SeqSC & \(M_t\) (\(a = 1/L\)) & widened (\(z = 1\)) & stop-and-mask & one-sided (PPO) & \(\sum_v q_t(v)\, W_t(v)\, s_t(v)\) (exact) \\
\midrule
TOPR & \(r(y)\) & \(\le 1\) & clip & \(A < 0\) & \(0\) \\
TOPR + SC & \(r(y)\) & \(\le 1\) & clip & \(A < 0\) & \(w(y)\, \bar{s}_t\) \\
TOPR + SeqSC & \(M_t\) (\(a = 1\)) & \(\le 1\) & stop-and-clip & \(A < 0\) (\(a = 0\) else) & \(\sum_v q_t(v)\, W_t(v)\, g_t(v)\, s_t(v)\) (exact) \\
\bottomrule
\end{tabular}
\end{table}

\phantomsection\label{cor-instances}\noindent\textbf{Corollary 2 (Exactness of method configurations).} Under the assumptions of \hyperref[thm-exact]{Theorem~1}, each SeqSC method configuration in \hyperref[tab-seqsc_map]{Tables~1} and~\hyperref[tab-grid]{5} satisfies \(\mathbb{E}_{y \sim q}[\hat{g}] = 0\) for every policy \(p_\theta\), every sampler \(q\), and every constant advantage \(A\) of either sign:

\begin{itemize}
\item[(a)] Seq-TIS + SeqSC: \(a = 1\), \(\mathcal{B}_t = (0, c]\) (\(c = 2\)), and overshoot-capped factor \(\tilde{f}_t\) of \hyperref[eq-room]{Equation~(13)}, under either stop-and-mask or stop-and-clip (which may depend on \(\mathrm{sign}(A)\)). With \(g_t \equiv 1\), under stop-and-mask, \(c_t = M_{t-1}\big(\eta_t\, \bar{s}_t - \sum_v (p_t(v) + \eta_t\, q_t(v))\, \boldsymbol{1}\{M_{t-1}(r_t(v) + \eta_t) > c\}\, s_t(v)\big)\) for \(t \le \min(\tau, T)\); under stop-and-clip, \(c_t = M_{t-1}\, \eta_t\, \bar{s}_t - \sum_v q_t(v)\, (M_{t-1}\, r_t(v) - c)_{+}\, s_t(v)\) for \(t \le \tau\) and \(c_t = M_\tau\, \bar{s}_t\) for \(t > \tau\). Composing with \(g_t(v) = \min(r_t(v), 2)\) preserves exactness via \hyperref[prop-special]{Proposition~2}(g).
\item[(b)] GSPO + SeqSC: \(a = 1/L\), stop-and-mask, and the prefix-widened band of \hyperref[eq-band]{Equation~(12)} under PPO's one-sided rule.
\item[(c)] TOPR + SeqSC: for \(A < 0\), configuration (a) at \(c = 1\) with stop-and-clip; for \(A \ge 0\), \(a = 0\) with \(\mathcal{B}_t = (0, \infty)\) (\(1 \in \mathcal{B}_t\)), composed with \(g_t(v) = \min(r_t(v), 2)\) where used.
\end{itemize}

\phantomsection\label{proof-12}\emph{Proof.} (a)~Predictability of \(c / M_{t-1}\) and \(\eta_t\) yields exactness via \hyperref[thm-exact]{Theorem~1} and \hyperref[prop-special]{Proposition~2}(e). With \(g_t \equiv 1\) under stop-and-mask, candidates with \(r_t(v) > c / M_{t-1}\) give \(\eta_t > 0\) and \(M_{t-1}\tilde{f}_t(v) = c + M_{t-1}\eta_t > c\), leaving \((0, c]\) alongside any candidate with \(M_{t-1}(r_t(v) + \eta_t) > c\); summing over remaining candidates and using \(\sum_v p_t(v) s_t(v) = 0\) gives the first expression. Under stop-and-clip, \(c_t = \sum_v q_t(v)[\min(M_{t-1} r_t(v), c) + M_{t-1}\eta_t] s_t(v)\) for \(t \le \tau\); substituting \(\min(x, c) = x - (x - c)_+\) and \(\sum_v p_t(v) s_t(v) = 0\) gives the second expression (both vanish whenever \(\max_v M_{t-1} r_t(v) \le c\)). (b)~The prefix variance sum \(S_t\) in \hyperref[eq-band]{Equation~(12)} depends only on next-token distributions along \(y_{<t}\), making \(\mathcal{B}_t\) predictable for each sign of \(A\). (c)~Follows from \hyperref[prop-special]{Proposition~2}(a,g) for \(A \ge 0\) and part (a) at \(c = 1\) for \(A < 0\).□

\subsection{Top-\(k\) Approximation and Computational Overhead}\label{sec-topk_ablation}

In all main experiments, the inference engine logs top-\(k\) (\(k = 128\)) next-token log-probabilities, with maximum sequence length \(L = 512\) on Qwen3-0.6B and \(L = 1{,}024\) on 4B, 8B, and 30B. At position \(t\), let \(H_t\) denote the set of top-\(k\) tokens returned by the sampler, with tail masses \(\bar{q}_t = 1 - \sum_{v \in H_t} q_t(v)\) and \(\bar{p}_t = 1 - \sum_{v \in H_t} p_t(v)\) and tail ratio \(\beta_t = \bar{q}_t / \bar{p}_t\) when \(\bar{q}_t > 0\). Following top-\(k\) SC~(\hyperlink{ref-score_centering}{Marek \& Ryabinin, 2026}), we model sampler probabilities by \(\widehat{q}_t(v) = q_t(v)\) for \(v \in H_t\) and \(\widehat{q}_t(v) = \beta_t\, p_t(v)\) for \(v \notin H_t\) (so every tail token shares modeled importance ratio \(\widehat{r}_t(v) = p_t(v) / \widehat{q}_t(v) = 1 / \beta_t\); when \(\bar{q}_t = 0\), the tail is empty and the head sum is used directly):

\begin{equation}
\widehat{\mu}_t \;=\; \sum_{v \in H_t} q_t(v)\, r_t(v)^{a} + \bar{q}_t^{\,1-a}\, \bar{p}_t^{\,a},
\qquad
\widehat{f}_t(\mathrm{tail}) \;=\; \frac{\beta_t^{-a}}{\widehat{\mu}_t},
\tag{14}\label{eq-topk_mu}
\end{equation}

evaluating \(\bar{q}_t^{\,1-a}\, \bar{p}_t^{\,a}\) directly so \(\widehat{\mu}_t = 1\) holds identically at \(a = 1\) (\(\bar{q}_t (1/\beta_t) = \bar{p}_t\)) even when \(\bar{q}_t\) underflows. Writing \(\widehat{u}_t(v) = \widehat{W}_t(v)\, \widehat{g}_t(v)\) for the candidate weight evaluated under \(\widehat{q}_t\), every ratio-based factor in \hyperref[tab-grid]{Table~5} shares a common modeled value \(\widehat{u}_t(\mathrm{tail})\) across \(v \notin H_t\); using \(\sum_{v \notin H_t} p_t(v)\, s_t(v) = -\sum_{v \in H_t} p_t(v)\, s_t(v)\), the modeled centering term reduces to a sum over the \(k\) head tokens alone:

\begin{equation}
\begin{aligned}
\widehat{c}_t &= \sum_{v \in H_t} q_t(v)\, \widehat{u}_t(v)\, s_t(v) \;+\; \widehat{u}_t(\mathrm{tail}) \sum_{v \notin H_t} \beta_t\, p_t(v)\, s_t(v)  \\
&= \sum_{v \in H_t} \big( q_t(v)\, \widehat{u}_t(v) - \alpha_t\, p_t(v) \big)\, s_t(v),
\qquad \alpha_t \;=\; \beta_t\, \widehat{u}_t(\mathrm{tail}).

\end{aligned}
\tag{15}\label{eq-topk_center}
\end{equation}

The realized step factor always uses the exact logged probability \(q_t(y_t)\) of the sampled token (computing \(r_t(y_t)^{a} / \widehat{\mu}_t\)), even when \(y_t \notin H_t\), and for Seq-TIS and TOPR (\hyperref[eq-room]{Equation~(13)}) the overshoot cap \(\min(\cdot, c / M_{t-1})\) and \(\widehat{\eta}_t = 1 - \mathbb{E}_{\widehat{q}_t}[\min(\widehat{r}_t, c / M_{t-1})]\) are likewise evaluated over the \(k\) head tokens and aggregate tail term in a left-to-right scan across token positions.

Whereas \hyperref[thm-exact]{Theorem~1} uses the exact normalizer \(\mu_t\) and centering term \(c_t\) under the full distribution \(q_t\) (at \(a = 1\), uncapped \(\widehat{\mu}_t = 1\) is exact, while overshoot capping still approximates \(\eta_t\) by \(\widehat{\eta}_t\)), for \(0 < a < 1\) the realized step factor \(r_t(y_t)^{a} / \widehat{\mu}_t\) has one-step conditional mean deficit

\phantomsection\label{eq-13}
\begin{equation*}
1 - \mathbb{E}_{q_t}\!\left[\frac{r_t(y_t)^{a}}{\widehat{\mu}_t}\right]
\;=\; \frac{\bar{q}_t^{\,1-a}\, \bar{p}_t^{\,a} - \sum_{v \notin H_t} q_t(v)\, r_t(v)^{a}}{\widehat{\mu}_t} \;\ge\; 0,
\end{equation*}

non-negative by Jensen's inequality on the tail (zero when \(\bar{q}_t = 0\) or when \(q_t \propto p_t\) outside \(H_t\)). For fixed \(p_t, q_t\) with nonempty tail (\(\bar{q}_t > 0\)) as \(a \downarrow 0\), this step-factor mean deficit has leading term \(a\, \bar{q}_t \big(\log \mathbb{E}_{\mathrm{tail}}[r_t] - \mathbb{E}_{\mathrm{tail}}[\log r_t]\big) + O(a^{2})\), where \(\mathbb{E}_{\mathrm{tail}}\) averages under \(q_t(\cdot) / \bar{q}_t\) over \(v \notin H_t\), becoming negligible once \(H_t\) captures nearly all probability mass. In \hyperref[tab-topk]{Table~6} on Qwen3-0.6B (reporting mean training accuracy over the final 10\% of steps, vs. \(k = 128\) in main runs), \(k = 32\) logged tokens already finishes within noise of exact full-vocabulary evaluation. Comparing median trainer step times after the initial 10\% warmup steps, the step-time ratio of GSPO + SeqSC to GSPO + SC is 0.97 under int8 quantization on Qwen3-0.6B, 1.01 under FP4 KV quantization on Qwen3-30B-A3B, and 1.01 under INT4 KV quantization on Qwen3-30B-A3B, as SeqSC adds only \(O(k)\) vector operations per token alongside the \(O(V)\) vocabulary log-softmax already computed during training.

\begin{table}[t]
\caption{\textbf{Top-32 sampler probabilities match full-vocabulary SeqSC training accuracy.} Mean final training accuracy (\%, \(\pm 1\) standard error) for GSPO + SeqSC on Qwen3-0.6B under int8 quantization and policy staleness (main runs log \(k = 128\)).}\label{tab-topk}
\centering
\begin{tabular}{llll}
\toprule
\lxBeginTableHead
\lxTableColumnHead \textbf{Setting} & \lxTableColumnHead \textbf{Method} & \lxTableColumnHead \textbf{\(k = 32\)} & \lxTableColumnHead \textbf{full vocabulary} \\
\lxEndTableHead
\midrule
0.6B, int8 & GSPO + SeqSC & 67.5 \(\pm\) 0.7 & 67.7 \(\pm\) 0.6 \\
0.6B, stale & GSPO + SeqSC & 60.7 \(\pm\) 0.9 & 57.2 \(\pm\) 3.8 \\
\bottomrule
\end{tabular}
\end{table}
  
\subsection{Surrogate Loss and Reference Implementation}\label{sec-implementation}

As in token-level SC, composing SeqSC with any per-token factor \(g_t(v)\) is implemented as a scalar differentiable surrogate loss using stop-gradient (\(\operatorname{sg}\)) operators on the weights and centering coefficients:

\begin{equation}
\mathcal{L}_{\mathrm{SeqSC}} \;=\; -A \sum_{t=1}^{T} \left( \operatorname{sg}\!\big[w_t\, g_t(y_t)\big] \log p_t(y_t) \;-\; \sum_v \operatorname{sg}\!\big[ q_t(v)\, W_t(v)\, g_t(v) \big] \log p_t(v) \right),
\tag{16}\label{eq-loss}
\end{equation}

where \((w_t, W_t(v))\) are given by \hyperref[eq-expweight]{Equation~(9)} (\hyperref[alg-seqsc]{Algorithm~1} at \(g_t \equiv 1\)). Under the top-\(k\) tail model \(\widehat{q}_t\) in \hyperref[eq-topk_center]{Equation~(15)}, replacing the vocabulary sum by the head-only expression \(\sum_{v \in H_t} \operatorname{sg}\!\big[q_t(v)\, \widehat{u}_t(v) - \alpha_t\, p_t(v)\big] \log p_t(v)\) produces the identical parameter gradient \(\widehat{c}_t\): with stop-gradient coefficients held fixed, the difference between the two centering sums has gradient \(\alpha_t \sum_v p_t(v)\, s_t(v) = 0\) (although their scalar loss values can differ). Matching \hyperref[alg-seqsc]{Algorithm~1} for GSPO in the main text, \hyperref[alg-topr]{Algorithms~2} and~\hyperref[alg-seqtis]{3} contrast one RL training step of TOPR against TOPR + SeqSC and of Seq-TIS against Seq-TIS + SeqSC.

\phantomsection\label{alg-topr}\noindent\textbf{Algorithm 2: TOPR + SeqSC changes only the policy loss of a TOPR training step.}

\begin{tabular}{llll}
\toprule
1 & Rollout (\(q\)) & \multicolumn{2}{l}{Sample group \(\{y_i\}_{i=1}^{G} \sim q(\cdot \mid x)\), advantages \(A_i\), log top-\(k\) probabilities \(q_t\) \emph{(completed; no MoE routing replay)}} \\
2 & Forward (\(p_\theta\)) & \multicolumn{2}{l}{For each rollout \((y, A)\), one parallel pass gives \(\log p_t(v)\) and \(r_t(v) = p_t(v)/q_t(v)\) for all \(t \le T\)} \\
 &  & TOPR & TOPR + SeqSC \\
3 & Ratio & Completed sequence ratio\(r(y) = \prod_{t=1}^{T} r_t(y_t)\) & Overshoot-capped scan (\(M_0 = 1\), Eq.~\hyperref[eq-room]{13})\(\tilde{f}_t(v) = \min\big(r_t(v),\, 1 / M_{t-1}\big) + \eta_t \;\; (1 \text{ on } A \ge 0)\)\(M_t = M_{t-1}\,\tilde{f}_t(y_t)\) \\
4 & Bound & Post-hoc negative-rollout clip\(w_t = \begin{cases} 1, & A \ge 0, \\ \min\big(r(y),\, 1\big), & A < 0 \end{cases}\) & Prefix stop-and-clip (Eq.~\hyperref[eq-expweight]{9})\(\tau = \min\{t : M_t > 1\}\),~ \(\htmlClass{tc-deep0}{w_t} = M_{\mathrm{stop}}\)\(W_t(v) = M_{t-1}\tilde{f}_t(v)\) (\(t \le \tau\)),  \(M_\tau\) (\(t > \tau\)) \\
5 & Loss & Uncentered surrogate loss\(\mathcal{L} = -A \sum_{t=1}^{T} \operatorname{sg}[w_t]\log p_t(y_t)\) & Centered loss (\(\widetilde{W}_t = W_t\, g_t\), Eq.~\hyperref[eq-loss]{16})\(\mathcal{L} = -A \sum_{t=1}^{T} \big(\operatorname{sg}[\htmlClass{tc-deep0}{w_t}\, g_t(y_t)]\log p_t(y_t)\)\(-\,\htmlClass{tc-driftcoral}{\sum_v \operatorname{sg}[q_t(v)\, \widetilde{W}_t(v)]\log p_t(v)}\big)\) \\
\bottomrule
\end{tabular}

1--2 as in \hyperref[alg-seqsc]{Algorithm~1}3--5 TOPR + SeqSC, inside the loss

Steps~1 and~2 are those of \hyperref[alg-seqsc]{Algorithm~1}; TOPR + SeqSC changes only Steps~3 to~5, all inside the scalar policy loss (shaded). Here \(\eta_t = 1 - \mathbb{E}_{q_t}[\min(r_t, 1 / M_{t-1})]\) (Eq.~\hyperref[eq-room]{13}), and \(g_t(v) = \min(r_t(v), 2)\) on 0.6B, 4B, and 8B (\(g_t \equiv 1\) at 30B; \hyperref[sec-tuning]{Appendix~C.3}). TOPR + SC keeps TOPR's Steps~3 and~4 and subtracts \(\operatorname{sg}[w_t]\sum_v q_t(v)\log p_t(v)\) in Step~5.

\phantomsection\label{alg-seqtis}\noindent\textbf{Algorithm 3: Seq-TIS + SeqSC changes only the policy loss of a Seq-TIS training step.}

\begin{tabular}{llll}
\toprule
1 & Rollout (\(q\)) & \multicolumn{2}{l}{Sample group \(\{y_i\}_{i=1}^{G} \sim q(\cdot \mid x)\), advantages \(A_i\), log top-\(k\) probabilities \(q_t\) \emph{(completed; no MoE routing replay)}} \\
2 & Forward (\(p_\theta\)) & \multicolumn{2}{l}{For each rollout \((y, A)\), one parallel pass gives \(\log p_t(v)\) and \(r_t(v) = p_t(v)/q_t(v)\) for all \(t \le T\)} \\
 &  & Seq-TIS & Seq-TIS + SeqSC \\
3 & Ratio & Completed sequence ratio\(r(y) = \prod_{t=1}^{T} r_t(y_t)\) & Overshoot-capped scan (\(a = 1, c = 2\), Eq.~\hyperref[eq-room]{13})\(\tilde{f}_t(v) = \min\big(r_t(v),\, 2 / M_{t-1}\big) + \eta_t\)\(M_t = M_{t-1}\,\tilde{f}_t(y_t) \quad (M_0 = 1)\) \\
4 & Bound & Post-hoc sequence clip\(w_t = \min\big(r(y),\, 2\big)\) & Prefix stop-and-clip (Eq.~\hyperref[eq-expweight]{9})\(\tau = \min\{t : M_t > 2\}\),~ \(\htmlClass{tc-deep0}{w_t} = M_{\mathrm{stop}}\)\(W_t(v) = M_{t-1}\tilde{f}_t(v)\) (\(t \le \tau\)),  \(M_\tau\) (\(t > \tau\)) \\
5 & Loss & Uncentered surrogate loss\(\mathcal{L} = -A \sum_{t=1}^{T} \operatorname{sg}[w_t]\log p_t(y_t)\) & Centered loss (\(\widetilde{W}_t = W_t\, g_t\), Eq.~\hyperref[eq-loss]{16})\(\mathcal{L} = -A \sum_{t=1}^{T} \big(\operatorname{sg}[\htmlClass{tc-deep0}{w_t}\, g_t(y_t)]\log p_t(y_t)\)\(-\,\htmlClass{tc-driftcoral}{\sum_v \operatorname{sg}[q_t(v)\, \widetilde{W}_t(v)]\log p_t(v)}\big)\) \\
\bottomrule
\end{tabular}

1--2 as in \hyperref[alg-seqsc]{Algorithm~1}3--5 Seq-TIS + SeqSC, inside the loss

Steps~1 and~2 are those of \hyperref[alg-seqsc]{Algorithm~1}; Seq-TIS + SeqSC changes only Steps~3 to~5, all inside the scalar policy loss (shaded). Here \(\eta_t = 1 - \mathbb{E}_{q_t}[\min(r_t, 2 / M_{t-1})]\) (Eq.~\hyperref[eq-room]{13}) and \(g_t(v) = \min(r_t(v), 2)\); at 0.6B and 30B, negative rollouts (\(A < 0\)) apply stop-and-mask (\(w_t = M_{\mathrm{stop}}\,\boldsymbol{1}\{t < \tau\}\), \(W_t(v) = M_{t-1}\tilde{f}_t(v)\,\boldsymbol{1}\{M_{t-1}\tilde{f}_t(v) \le 2\}\,\boldsymbol{1}\{t \le \tau\}\); \hyperref[cor-instances]{Corollary~2} and \hyperref[sec-tuning]{Appendix~C.3}). Seq-TIS + SC keeps Seq-TIS's Steps~3 and~4 and subtracts \(\operatorname{sg}[w_t]\sum_v q_t(v)\log p_t(v)\) in Step~5.

The self-contained JAX function below implements \hyperref[eq-topk_center]{Equations~(15)} and~\hyperref[eq-loss]{(16)} for GSPO + SeqSC (stop-and-mask, \(g_t \equiv 1\)) from top-\(k\) sampler probabilities on a single sequence (chunked sequence-parallel implementations produce identical gradients by carrying \(\log M_t\), \(S_t\), and \(n_t\) across chunk boundaries).

\begin{lstlisting}
import jax
import jax.numpy as jnp
from jax.lax import stop_gradient as sg

def seqsc_gspo_loss(train_logp, samp_logp, topk_ids, tokens, samp_token_logp, mask,
                  advantage, low=0.9997, high=1.0004, widen=1.0, L=512):
    # train_logp [T, V]; samp_logp, topk_ids [T, k]; tokens, samp_token_logp, mask [T]
    a = 1.0 / L
    head_logp = jnp.take_along_axis(train_logp, topk_ids, -1)
    token_logp = jnp.take_along_axis(train_logp, tokens[:, None], -1)[:, 0]
    p_head, q_head = sg(jnp.exp(head_logp)), jnp.exp(samp_logp)
    q_tail = jnp.maximum(1 - q_head.sum(-1), 1e-30)
    beta = q_tail / jnp.maximum(1 - p_head.sum(-1), 1e-6)  # tail of q modeled as beta * p
    # k head tokens plus rescaled vocabulary tail (tail importance ratio 1 / beta)
    cand_logq = jnp.concatenate([samp_logp, jnp.log(q_tail)[:, None]], -1)
    cand_lr = jnp.concatenate([sg(head_logp) - samp_logp, -jnp.log(beta)[:, None]], -1)
    log_mu = jax.nn.logsumexp(cand_logq + a * cand_lr, -1)  # log E_q[r^a]
    cand_q = jnp.exp(cand_logq)
    var = jnp.maximum((cand_q * cand_lr**2).sum(-1) - (cand_q * cand_lr).sum(-1)**2, 0.0)
    step = jnp.where(mask, a * sg(token_logp - samp_token_logp) - log_mu, 0.0)
    log_m = jnp.cumsum(step)  # log M_t
    n = jnp.cumsum(mask)
    S = jnp.cumsum(jnp.where(mask, var, 0.0))
    width = widen * a * jnp.sqrt(jnp.maximum(L - n, 0) * S / jnp.maximum(n, 1))
    def inside(log_m, width):  # PPO's one-sided rule
        return jnp.where(advantage >= 0, log_m <= jnp.log(high) + width,
                         (log_m >= jnp.log(low) - width) & (log_m <= jnp.log(3.0)))
    kept = jnp.cumprod((inside(log_m, width) | ~mask).astype(jnp.float32))
    reached = jnp.concatenate([jnp.ones(1), kept[:-1]])
    cand_log_m = (log_m - step)[:, None] + a * cand_lr - log_mu[:, None]
    cand_w = jnp.where(inside(cand_log_m, width[:, None]), jnp.exp(cand_log_m), 0.0)
    alpha = beta * cand_w[:, -1]
    residual = q_head * cand_w[:, :-1] - alpha[:, None] * p_head
    correction = (sg(residual) * head_logp).sum(-1)
    m_stop = jnp.exp(jnp.where(kept[-1] > 0, log_m[-1], log_m[jnp.argmin(kept)]))
    score = m_stop * (kept * mask * token_logp).sum() - (reached * mask * correction).sum()
    return -advantage * score
\end{lstlisting}
   
\section{Experimental Setup and Protocol}\label{sec-experimental_details}

This appendix details the training setup, mismatch settings, evaluation protocol, and method configurations supporting \hyperref[sec-setup]{Section~5.1}.

\subsection{Training Setup}\label{sec-14}

All methods optimize the group-centered REINFORCE objective of \hyperlink{ref-score_centering}{Marek \& Ryabinin (2026}):

\begin{equation}
J(\theta) \;=\; \frac{\sum_i A_i \sum_{t=1}^{T_i} \log p_\theta(y_{i,t} \mid y_{i,<t})}{\sum_i T_i},
\qquad A_i \;=\; R_i - \bar{R}_{\mathrm{group}}, \qquad R_i \in \{-1, +1\},
\tag{17}\label{eq-batch_obj}
\end{equation}

with each importance-weighting and centering rule applied to the token gradients (whereas \hyperref[thm-exact]{Theorem~1} applies to the unnormalized rollout sum or any fixed divisor, dividing a batch gradient sum \(G = \sum_i \hat{g}_i\) by the realized batch token count \(N = \sum_i T_i > 0\) gives constant-advantage expectation \(\mathbb{E}_q[G / N] = \mathrm{Cov}_q(G, N^{-1})\) when \(T_i\) varies; \hyperref[sec-proofs]{Appendix~A}). Following \hyperlink{ref-rl_sgd}{Mukherjee et~al. (2026}) and \hyperlink{ref-score_centering}{Marek \& Ryabinin (2026}), we train every model with plain SGD at a fixed learning rate of \(10^{-2}\), one gradient step per batch, and 8 rollouts per prompt on single 8-GPU nodes logging top-128 sampler token log-probabilities.

\textbf{Dense Countdown benchmarks.} Qwen3-0.6B uses 64 prompts per batch (512 rollouts) with maximum sequence length \(L = 512\) and chat template formatting; Qwen3-4B and Qwen3-8B use 64 prompts per batch (512 rollouts) with maximum combined prompt-and-completion length \(L = 1{,}024\).

\textbf{MoE mathematics benchmark.} Qwen3-30B-A3B on INTELLECT-2 mathematics uses 16 prompts per batch (128 rollouts), maximum length \(L = 1{,}024\), plain-text formatting, strict answer verification on problems with reference solve rates in \([0.125, 0.875]\), and tensor-parallel inference (\(TP = 4\)) without routing replay~(\hyperlink{ref-score_centering}{Marek \& Ryabinin, 2026}).

\subsection{Mismatch Settings and Evaluation Protocol}\label{sec-15}

\textbf{Sampler weight noise.} At the start of each run, sampler weights are perturbed by fixed relative Gaussian noise of scale \(\sigma\). Qwen3-0.6B is trained for 300 steps at \(\sigma \in \{0.01, 0.02, 0.05\}\)~(\hyperlink{ref-score_centering}{Marek \& Ryabinin, 2026}); Qwen3-4B and Qwen3-8B are trained for 300 steps under KL-calibrated mild and strong weight noise (\(\sigma \in \{0.012, 0.087\}\) at 4B and \(\sigma \in \{0.015, 0.12\}\) at 8B, where the mild level matches the per-token KL of \(\sigma = 0.01\) at 0.6B and the strong level reaches 0.18 and 0.17 nats, roughly \(3\times\) the KL of \(\sigma = 0.05\) at 0.6B).

\textbf{Quantization and policy staleness.} On Qwen3-0.6B, Qwen3-4B, and Qwen3-8B, we train for 1,200 steps under an int8 sampler (int8 weights, activations, and fake-quantized int8 KV cache) and under a stale bf16 sampler refreshed every 64 steps (period of 65 steps, matching \hyperlink{ref-score_centering}{Marek \& Ryabinin (2026})). On Qwen3-30B-A3B, we train for 800 steps under FP8 dense and expert weights and dense activations with a fake-quantized FP4 KV cache, and under INT8 weights and activations with an INT4 KV cache (keeping embedding and output heads in 8-bit precision in both settings). \hyperref[tab-settings]{Table~7} summarizes the fifteen mismatch settings and their early-training per-token KL divergences.

\begin{table}[t]
\caption{\textbf{Fifteen mismatch settings span noisy, quantized, and stale samplers from 0.6B to 30B.} Early-training per-token \(\mathrm{KL}(q \,\|\, p)\) measures mismatch strength; stale-sampler rows report the range across methods between refreshes.}\label{tab-settings}
\centering
\begin{tabular}{llll}
\toprule
\lxBeginTableHead
\lxTableColumnHead \textbf{Model} & \lxTableColumnHead \textbf{Task} & \lxTableColumnHead \textbf{Mismatch} & \lxTableColumnHead \textbf{Per-token KL} \\
\lxEndTableHead
\midrule
Qwen3-0.6B & Countdown & noise 0.01 & 0.002 \\
 &  & noise 0.02 & 0.009 \\
 &  & noise 0.05 & 0.063 \\
 &  & int8 & 0.024 \\
 &  & stale & 0.003 to 1.82 \\
\midrule
Qwen3-4B & Countdown & mild noise & 0.002 \\
 &  & strong noise & 0.18 \\
 &  & int8 & 0.027 \\
 &  & stale & 0.001 to 0.46 \\
\midrule
Qwen3-8B & Countdown & mild noise & 0.002 \\
 &  & strong noise & 0.17 \\
 &  & int8 & 0.022 \\
 &  & stale & 0.0005 to 0.014 \\
\midrule
Qwen3-30B-A3B & INTELLECT-2 math & FP4 KV & 0.061 \\
 &  & INT4 KV & 0.27 \\
\bottomrule
\end{tabular}
\end{table}

Centered sequence-level methods and REINFORCE + SC are evaluated over 30 independent runs per setting at \(\sigma \in \{0.01, 0.02\}\) on Qwen3-0.6B, 80 at \(\sigma = 0.05\), 10 at int8, 20 under 0.6B staleness, 10 across every Qwen3-4B and Qwen3-8B setting, and 20 under both Qwen3-30B-A3B settings (3 to 30 runs per setting for uncentered sequence-level baselines), with each random seed fixing both the sampler weight-noise draw and the prompt batch order. A run is marked collapsed when its smoothed training accuracy averages below half of its peak value over the final 5\% of training steps (on Qwen3-30B-A3B, runs that reach zero solve rate across all rollouts in a batch have identically zero gradient, cannot recover, and are stopped and counted as collapsed). Because final-accuracy distributions become bimodal whenever a subset of runs collapses, \hyperref[tab-main]{Table~2} reports median final evaluation accuracy across runs, and learning curves plot the mean across runs with \(\pm 1\) standard error shading.

\subsection{Method Configurations and Hyperparameters}\label{sec-tuning}

Every base method uses its published bound throughout: upper bound \(2\) for TIS~(\hyperlink{ref-score_centering}{Marek \& Ryabinin, 2026}) and Seq-TIS~(\hyperlink{ref-verl_rollout_correction}{verl contributors, 2026}), band \([0.9997, 1.0004]\) with dual clip \(3\) for GSPO~(\hyperlink{ref-gspo}{Zheng et~al., 2025b}; \hyperlink{ref-verl}{Sheng et~al., 2024}), and negative-rollout upper bound \(1\) for TOPR~(\hyperlink{ref-topr}{Le~Roux et~al., 2025}). Each SeqSC method uses one fixed configuration across all mismatch settings of a given model (\hyperref[tab-seqsc_map]{Tables~1} and~\hyperref[tab-grid]{5}). GSPO + SeqSC uses a single configuration (\(a = 1/L\), stop-and-mask, \(g_t \equiv 1\), prefix band widening \(z = 1\)) across every model, with \(z = 1\) calibrated on Qwen3-0.6B (\hyperref[fig-grid]{Figure~10}) and applied unchanged to 4B, 8B, and 30B. For TOPR + SeqSC and Seq-TIS + SeqSC (\(a = 1\), overshoot cap \hyperref[eq-room]{Equation~(13)}), TOPR + SeqSC uses stop-and-clip on negative rollouts with per-token TIS clipping \(g_t(v) = \min(r_t(v), 2)\) on the dense models (0.6B, 4B, and 8B) and \(g_t \equiv 1\) on Qwen3-30B-A3B, while Seq-TIS + SeqSC includes per-token TIS clipping on every model with stop-and-clip on all rollouts at 4B and 8B and stop-and-mask on negative rollouts at 0.6B and 30B. Component ablations across these variants appear in \hyperref[sec-steps_ablation]{Appendix~E.3}.

\section{Complete Experimental Results}\label{sec-results_full}

This appendix reports per-setting collapse rates (\hyperref[tab-collapse]{Table~8}), paired statistical comparisons (\hyperref[tab-stats]{Table~9}), and evaluation accuracy curves across 4B, 8B, and 30B (\hyperref[fig-qwen_heldout]{Figure~9}) supporting \hyperref[sec-need]{Sections~5.2} to~\hyperref[sec-speed]{5.4}.

\subsection{Per-Setting Collapse Rates}\label{sec-all}

Across individual mismatch settings (\hyperref[tab-collapse]{Table~8}), SeqSC eliminates sequence-level collapses completely on Qwen3-4B, Qwen3-8B, and Qwen3-30B-A3B as well as across every quantized sampler from 0.6B to 30B, giving GSPO + SeqSC (0.7\%) the lowest pooled collapse rate across sequence-level methods. Remaining collapses under SeqSC occur exclusively on Qwen3-0.6B under strong weight noise (\(\sigma = 0.05\)) and, for default GSPO + SeqSC, in one run under 64-step policy staleness. Under \(\sigma = 0.05\), exact token-level REINFORCE + SC (1\%) and TIS + SC (10\%) likewise collapse on the same weight-noise draws, where early updates trap small-model rollouts in degenerate short completions peaking below 25\% training accuracy. There, GSPO + SeqSC (1\%) has no post-learning collapse, whereas TOPR + SeqSC (8\%) and Seq-TIS + SeqSC (11\%) each record one post-learning collapse alongside short-completion traps. Under 64-step staleness on Qwen3-0.6B, TOPR + SeqSC and Seq-TIS + SeqSC train with 0\% collapse, and composing GSPO + SeqSC with per-token TIS clipping (\hyperref[sec-choosing]{Section~6.3} and~\hyperref[sec-grid]{Appendix~E.2}) eliminates staleness collapses completely (0\% collapse, 75.1\% median evaluation accuracy).

\begin{table}[t]
\caption{\textbf{SeqSC achieves 0\% collapse from 4B to 30B and across every quantized sampler.} Per-setting and pooled collapse rates for Seq-TIS, GSPO, and TOPR across all fifteen mismatch settings (underlying \hyperref[fig-collapse]{Figure~4}; run counts in \hyperref[sec-experimental_details]{Appendix~C}); bold marks the lowest collapse rate in each column where methods differ, and baselines without SeqSC appear in gray.}\label{tab-collapse}
\centering
\begin{tabular}{llllllllll}
\toprule
\lxBeginTableHead
\lxTableColumnHead  & \multicolumn{5}{l}{\lxTableColumnHead \textbf{Qwen3-0.6B}} & \multicolumn{4}{l}{\lxTableColumnHead \textbf{Qwen3-4B}} \\
\lxTableColumnHead  & \multicolumn{3}{l}{\lxTableColumnHead noise} & \lxTableColumnHead  & \lxTableColumnHead  & \multicolumn{2}{l}{\lxTableColumnHead noise} & \lxTableColumnHead  & \lxTableColumnHead  \\
\lxTableColumnHead \textbf{Method} & \lxTableColumnHead 0.01 & \lxTableColumnHead 0.02 & \lxTableColumnHead 0.05 & \lxTableColumnHead int8 & \lxTableColumnHead stale & \lxTableColumnHead mild & \lxTableColumnHead strong & \lxTableColumnHead int8 & \lxTableColumnHead stale \\
\lxEndTableHead
\midrule
Seq-TIS & 70\%7\% & \textbf{73\%0\%} & 10\%50\% & \textbf{80\%0\%} & \textbf{65\%0\%} & \textbf{33\%0\%} & \textbf{100\%0\%} & 0\%0\% & 10\%0\% \\
Seq-TIS + SC & 70\%3\% & 73\%3\% & 10\%9\% & \textbf{80\%0\%} & \textbf{65\%0\%} & \textbf{33\%0\%} & \textbf{100\%0\%} & 0\%0\% & 10\%0\% \\
Seq-TIS + SeqSC & \textbf{70\%0\%} & \textbf{73\%0\%} & 10\%11\% & \textbf{80\%0\%} & \textbf{65\%0\%} & \textbf{33\%0\%} & \textbf{100\%0\%} & 0\%0\% & 10\%0\% \\
\midrule
GSPO & 70\%70\% & 73\%73\% & 10\%92\% & 80\%80\% & \textbf{65\%0\%} & 33\%33\% & 100\%100\% & 0\%0\% & 10\%0\% \\
GSPO + SC & 70\%73\% & 73\%7\% & 10\%2\% & \textbf{80\%0\%} & \textbf{65\%0\%} & \textbf{33\%0\%} & \textbf{100\%0\%} & 0\%0\% & 10\%0\% \\
GSPO + SeqSC & \textbf{70\%0\%} & \textbf{73\%0\%} & 10\%1\% & \textbf{80\%0\%} & 65\%5\% & \textbf{33\%0\%} & \textbf{100\%0\%} & 0\%0\% & 10\%0\% \\
\midrule
TOPR & 70\%93\% & 73\%67\% & 10\%77\% & 80\%50\% & \textbf{65\%0\%} & \textbf{33\%0\%} & 100\%100\% & 0\%0\% & 10\%0\% \\
TOPR + SC & 70\%20\% & \textbf{73\%0\%} & \textbf{10\%0\%} & \textbf{80\%0\%} & 65\%5\% & \textbf{33\%0\%} & \textbf{100\%0\%} & 0\%0\% & 10\%0\% \\
TOPR + SeqSC & \textbf{70\%0\%} & \textbf{73\%0\%} & 10\%8\% & \textbf{80\%0\%} & \textbf{65\%0\%} & \textbf{33\%0\%} & \textbf{100\%0\%} & 0\%0\% & 10\%0\% \\
\bottomrule
\end{tabular}
\begin{tabular}{llllllll}
\toprule
\lxBeginTableHead
\lxTableColumnHead  & \multicolumn{4}{l}{\lxTableColumnHead \textbf{Qwen3-8B}} & \multicolumn{2}{l}{\lxTableColumnHead \textbf{Qwen3-30B-A3B}} & \lxTableColumnHead \textbf{All settings} \\
\lxTableColumnHead  & \multicolumn{2}{l}{\lxTableColumnHead noise} & \lxTableColumnHead  & \lxTableColumnHead  & \multicolumn{2}{l}{\lxTableColumnHead KV cache} & \lxTableColumnHead  \\
\lxTableColumnHead \textbf{Method} & \lxTableColumnHead mild & \lxTableColumnHead strong & \lxTableColumnHead int8 & \lxTableColumnHead stale & \lxTableColumnHead FP4 & \lxTableColumnHead INT4 & \lxTableColumnHead \emph{pooled} \\
\lxEndTableHead
\midrule
Seq-TIS & \textbf{67\%0\%} & \textbf{100\%0\%} & \textbf{100\%0\%} & 0\%0\% & \textbf{100\%0\%} & \textbf{100\%0\%} & 66.0\%5.1\% \\
Seq-TIS + SC & \textbf{67\%0\%} & \textbf{100\%0\%} & \textbf{100\%0\%} & 0\%0\% & \textbf{100\%0\%} & \textbf{100\%0\%} & 66.0\%3.1\% \\
Seq-TIS + SeqSC & \textbf{67\%0\%} & \textbf{100\%0\%} & \textbf{100\%0\%} & 0\%0\% & \textbf{100\%0\%} & \textbf{100\%0\%} & 66.0\%3.1\% \\
\midrule
GSPO & 67\%67\% & 100\%100\% & 100\%100\% & 0\%0\% & 100\%100\% & 100\%100\% & 66.0\%66\%.0 \\
GSPO + SC & \textbf{67\%0\%} & \textbf{100\%0\%} & 100\%10\% & 0\%0\% & \textbf{100\%0\%} & \textbf{100\%0\%} & 66.0\%9.3\% \\
GSPO + SeqSC & \textbf{67\%0\%} & \textbf{100\%0\%} & \textbf{100\%0\%} & 0\%0\% & \textbf{100\%0\%} & \textbf{100\%0\%} & \textbf{66.0\%0.7\%} \\
\midrule
TOPR & 67\%33\% & 100\%100\% & 100\%100\% & 0\%0\% & 100\%100\% & 100\%100\% & 66.0\%54\%.0 \\
TOPR + SC & \textbf{67\%0\%} & \textbf{100\%0\%} & 100\%10\% & 0\%0\% & \textbf{100\%0\%} & \textbf{100\%0\%} & 66.0\%2.8\% \\
TOPR + SeqSC & \textbf{67\%0\%} & \textbf{100\%0\%} & \textbf{100\%0\%} & 0\%0\% & \textbf{100\%0\%} & \textbf{100\%0\%} & 66.0\%2.1\% \\
\bottomrule
\end{tabular}
\end{table}
  
\subsection{Paired Statistical Comparisons}\label{sec-stats}

Because evaluation runs share random seeds across methods, we compute paired differences in final evaluation accuracy per seed between each sequence-level method with SeqSC and the same base method with token-level SC (\hyperref[tab-stats]{Table~9}), reporting the median paired difference, a 10,000-resample bootstrap 95\% confidence interval, and a two-sided Wilcoxon signed-rank \(p\)-value. For Seq-TIS and GSPO, paired median differences are strictly positive across all fifteen mismatch settings: Seq-TIS + SeqSC achieves statistically significant gains over Seq-TIS + SC at \(p < 0.01\) in 14 settings (\(p < 0.05\) in all fifteen), and GSPO + SeqSC improves significantly over GSPO + SC at \(p < 0.01\) in 13 settings (every setting from 4B to 30B, with non-significant differences only on Qwen3-0.6B at \(\sigma = 0.05\) and under policy staleness).

For TOPR, TOPR + SeqSC achieves statistically significant gains over TOPR + SC at \(p < 0.01\) in 11 settings, including mild weight noise at 4B (+5.4 points, \(p = 0.002\)) and 8B (+5.2 points, \(p = 0.004\)). Of the remaining four settings, three show no statistically significant difference (\(\sigma = 0.05\) at 0.6B: +2.1 points, \(p = 0.647\); strong noise at 8B: \(-\)0.7 points, \(p = 0.492\); and INT4 KV at 30B: +1.2 points, \(p = 0.467\)), whereas int8 quantization at 0.6B shows a significant negative difference of \(-\)2.1 points (\(p = 0.004\)), reflecting the fixed dense-model per-token TIS clipping \(g_t(v) = \min(r_t(v), 2)\) analyzed in \hyperref[sec-choosing]{Section~6.3} and \hyperref[sec-steps_ablation]{Appendix~E.3}.

\begin{table}[t]
\caption{\textbf{Paired comparisons confirm consistent evaluation accuracy gains of SeqSC over SC.} Paired differences in final evaluation accuracy (percentage points, \(+\) SeqSC over \(+\) SC), bootstrap 95\% confidence interval, and two-sided Wilcoxon signed-rank \(p\)-value.}\label{tab-stats}
\centering
\begin{tabular}{llllllll}
\toprule
\lxBeginTableHead
\lxTableColumnHead  & \lxTableColumnHead  & \multicolumn{2}{l}{\lxTableColumnHead \textbf{Seq-TIS (\(+\) SeqSC vs. \(+\) SC)}} & \multicolumn{2}{l}{\lxTableColumnHead \textbf{GSPO (\(+\) SeqSC vs. \(+\) SC)}} & \multicolumn{2}{l}{\lxTableColumnHead \textbf{TOPR (\(+\) SeqSC vs. \(+\) SC)}} \\
\lxTableColumnHead \textbf{Model} & \lxTableColumnHead \textbf{Mismatch} & \lxTableColumnHead median [95\% CI] & \lxTableColumnHead \(p\) & \lxTableColumnHead median [95\% CI] & \lxTableColumnHead \(p\) & \lxTableColumnHead median [95\% CI] & \lxTableColumnHead \(p\) \\
\lxEndTableHead
\midrule
Qwen3-0.6B & noise 0.01 & +6.1 [+3.9, +8.8] & \(<\)0.001 & +51.3 [+48.3, +56.7] & \(<\)0.001 & +18.7 [+16.4, +26.1] & \(<\)0.001 \\
 & noise 0.02 & +9.7 [+6.1, +18.4] & \(<\)0.001 & +20.6 [+16.3, +22.9] & \(<\)0.001 & +8.7 [+8.3, +9.4] & \(<\)0.001 \\
 & noise 0.05 & +17.1 [+13.9, +24.2] & \(<\)0.001 & +2.6 [+0.0, +4.1] & 0.636 & +2.1 [+1.0, +4.3] & 0.647 \\
 & int8 & +38.2 [+28.9, +44.7] & 0.002 & +3.5 [+1.4, +9.0] & 0.006 & \(-\)2.1 [\(-\)5.4, \(-\)1.3] & 0.004 \\
 & stale & +10.4 [+7.8, +12.0] & \(<\)0.001 & +2.9 [\(-\)3.8, +12.1] & 0.341 & +32.8 [+26.8, +41.1] & \(<\)0.001 \\
\midrule
Qwen3-4B & mild noise & +3.6 [\(-\)0.8, +6.8] & 0.027 & +18.9 [+12.1, +25.4] & 0.002 & +5.4 [+3.9, +7.0] & 0.002 \\
 & strong noise & +27.7 [+24.6, +30.3] & 0.002 & +9.6 [+4.3, +17.8] & 0.002 & +2.8 [+1.0, +6.0] & 0.0098 \\
 & int8 & +21.9 [+20.0, +31.6] & 0.002 & +22.0 [+10.2, +62.4] & 0.002 & +4.8 [+2.3, +6.6] & 0.002 \\
 & stale & +4.6 [+2.3, +7.8] & 0.002 & +9.2 [+7.0, +12.1] & 0.002 & +2.8 [+1.1, +6.4] & 0.008 \\
\midrule
Qwen3-8B & mild noise & +4.9 [+2.1, +7.1] & 0.004 & +7.6 [+5.7, +15.4] & 0.002 & +5.2 [+2.5, +6.4] & 0.004 \\
 & strong noise & +14.9 [+14.3, +17.0] & 0.002 & +4.7 [+2.7, +5.9] & 0.004 & \(-\)0.7 [\(-\)3.3, +1.8] & 0.492 \\
 & int8 & +22.3 [+20.3, +23.8] & 0.002 & +10.0 [+8.2, +14.6] & 0.002 & +6.9 [+2.8, +14.1] & 0.004 \\
 & stale & +3.6 [+2.6, +5.5] & 0.002 & +11.0 [+9.4, +14.1] & 0.002 & +6.8 [+5.3, +8.2] & 0.002 \\
\midrule
Qwen3-30B-A3B & FP4 KV & +5.8 [+5.1, +6.9] & \(<\)0.001 & +2.4 [+1.3, +2.8] & \(<\)0.001 & +1.0 [\(-\)0.1, +2.4] & 0.005 \\
 & INT4 KV & +6.2 [+5.7, +7.4] & \(<\)0.001 & +7.0 [+5.6, +8.8] & \(<\)0.001 & +1.2 [\(-\)1.8, +4.1] & 0.467 \\
\bottomrule
\end{tabular}
\end{table}
   
\subsection{Evaluation Accuracy Curves Across Settings}\label{sec-heldout}

Across Qwen3-4B, Qwen3-8B, and Qwen3-30B-A3B (\hyperref[fig-qwen_heldout]{Figure~9}), GSPO + SeqSC and TOPR + SeqSC match or outperform their + SC counterparts throughout training. Under int8 quantization at 4B (\hyperref[fig-qwen_heldout]{Figure~9}c) and INT4 KV-cache quantization at 30B (\hyperref[fig-qwen_heldout]{Figure~9}j), GSPO + SC drops substantially late in training (16.1 points from peak at 4B and 7.5 points at 30B) even while training accuracy stays flat, whereas GSPO + SeqSC preserves evaluation accuracy (1.5 and 1.8 points drop from peak).

\begin{figure}[t]
\centering
\includegraphics[width=\linewidth,alt={From 4B to 30B, SeqSC improves evaluation accuracy and curbs late-training degradation.}]{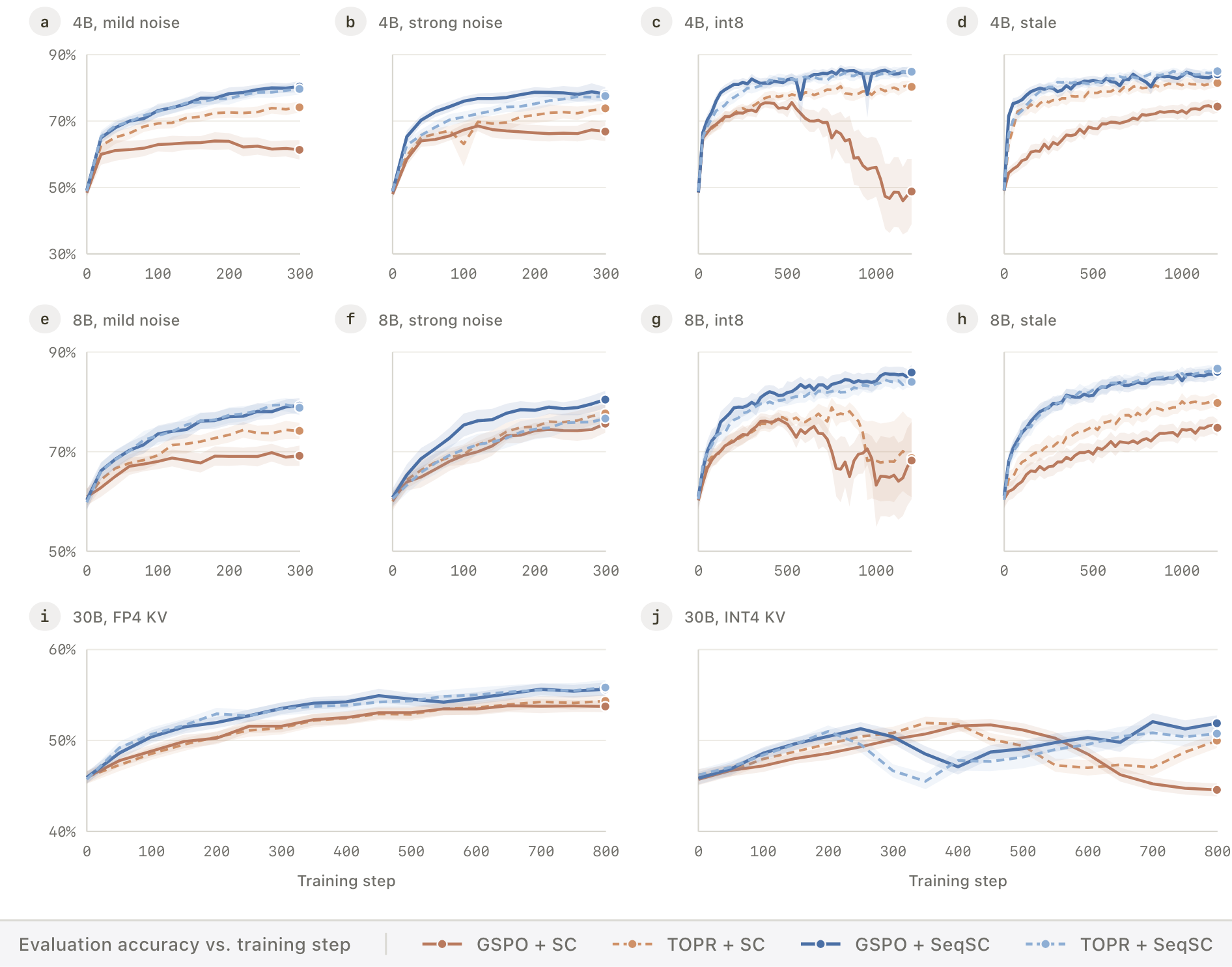}
\caption{\textbf{From 4B to 30B, SeqSC improves evaluation accuracy and curbs late-training degradation.} Mean evaluation accuracy over training (\(\pm 1\) standard error) for GSPO and TOPR with SC and with SeqSC across Qwen3-4B \textbf{(a--d)}, Qwen3-8B \textbf{(e--h)}, and Qwen3-30B-A3B without routing replay \textbf{(i--j)}.}\label{fig-qwen_heldout}
\end{figure}
    
\section{Extended Analysis and Ablations}\label{sec-analysis_full}

This appendix presents ablations separating optional stopping from score centering (\hyperref[sec-exactness]{Appendix~E.1}), prefix band-widening robustness (\hyperref[sec-grid]{Appendix~E.2}), and component ablations for TOPR + SeqSC and Seq-TIS + SeqSC (\hyperref[sec-steps_ablation]{Appendix~E.3}) supporting \hyperref[sec-analysis]{Section~6}.

\subsection{Complementary Roles of Stopping and Centering}\label{sec-exactness}

To separate the two parts of GSPO + SeqSC during language model training, we first compare its stopped mean-one ratio paired with standard token-level SC (\(c_t = w_t\, \bar{s}_t\)) against GSPO + SeqSC across shared seeds at \(\sigma \in \{0.01, 0.02\}\) on Qwen3-0.6B (\hyperref[tab-ladder]{Table~3}). Stopping the mean-one ratio eliminates collapses at both noise levels, and replacing token-level SC with SeqSC's exact centering raises final-10\% training accuracy by 0.9 \(\pm\) 0.1 points (\(\sigma = 0.01\)) and 0.8 \(\pm\) 0.2 points (\(\sigma = 0.02\)) and evaluation accuracy by 0.5 \(\pm\) 0.4 and 0.2 \(\pm\) 0.3 points.

Conversely, optional stopping without any score centering (\(c_t = 0\)) fails completely under mismatch (\hyperref[tab-halves]{Table~10}), collapsing in 100\% of runs across quantization and staleness settings, whereas unweighted REINFORCE + SC (\(a = 0\)) trains stably under quantization yet collapses under 0.6B policy staleness. Optional stopping and score centering thus play complementary roles: stopping bounds off-policy sequence ratios in a prefix form that admits closed-form expectations, and score centering cancels mismatch drift.

\begin{table}[t]
\caption{\textbf{Combining optional stopping and exact centering stabilizes GSPO across mismatch settings.} Median final evaluation accuracy (\%, with collapse rate in parentheses) for GSPO alone, GSPO + SeqSC's stopped ratio without centering (\(c_t = 0\)), unweighted REINFORCE + SC (\(a = 0\)), and GSPO + SeqSC; bold marks the highest accuracy in each row.}\label{tab-halves}
\centering
\begin{tabular}{llllll}
\toprule
\lxBeginTableHead
\lxTableColumnHead \textbf{Model} & \lxTableColumnHead \textbf{Mismatch} & \lxTableColumnHead \textbf{GSPO} & \lxTableColumnHead \textbf{Stopped ratio (no SC)} & \lxTableColumnHead \textbf{REINFORCE + SC (\(a = 0\))} & \lxTableColumnHead \textbf{GSPO + SeqSC} \\
\lxEndTableHead
\midrule
0.6B & int8 & 16.4 (80\%) & 10.9 (100\%) & 68.2 (0\%) & \textbf{70.7 (0\%)} \\
0.6B & stale & \textbf{57.3 (0\%)} & 0.0 (100\%) & 0.0 (65\%) & 56.6 (5\%) \\
4B & stale & 68.8 (0\%) & 0.0 (100\%) & 80.1 (10\%) & \textbf{85.1 (0\%)} \\
8B & stale & 71.9 (0\%) & 0.0 (100\%) & \textbf{87.6 (0\%)} & 84.9 (0\%) \\
30B & FP4 KV & 1.5 (100\%) & 0.0 (100\%) & \textbf{56.6 (0\%)} & 56.5 (0\%) \\
30B & INT4 KV & 7.8 (100\%) & 1.8 (100\%) & 52.2 (0\%) & \textbf{53.1 (0\%)} \\
\bottomrule
\end{tabular}
\end{table}
  
\subsection{Prefix Band Widening and Robustness of GSPO + SeqSC}\label{sec-grid}

Without prefix band widening (\(z = 0\)), GSPO's narrow full-sequence band \([0.9997, 1.0004]\) stops prefixes prematurely on early-token fluctuations, whereas \(z \ge 1\) is insensitive to exact hyperparameter choice (\hyperref[fig-grid]{Figure~10}, evaluated over three runs per cell on Qwen3-0.6B). Under strong weight noise (\(\sigma = 0.05\)), setting \(z = 1\) raises final training accuracy from 48\% (\(z = 0\)) to 65\%, and larger \(z \in \{1.65, 3\}\) or a wider base band \([0.999, 1.001]\) perform similarly across noise, int8 quantization, and policy staleness. On Qwen3-30B-A3B, widening GSPO's base band to \([0.999, 1.001]\) likewise leaves training accuracy unchanged (\(-\)0.3 points difference under FP4 KV and +0.8 points under INT4 KV across shared seeds). Under 64-step policy staleness on Qwen3-0.6B, composing GSPO + SeqSC with per-token TIS clipping (\(\min(r_t, 2)\)) raises median final evaluation accuracy from 56.6\% to 75.1\% (\hyperref[sec-choosing]{Section~6.3}), whereas across non-stale settings from 4B to 30B default GSPO + SeqSC (\(g_t \equiv 1, z = 1\)) requires no modification.

\begin{figure}[t]
\centering
\includegraphics[width=\linewidth,alt={Prefix band widening (z=1z = 1) prevents premature stopping in GSPO + SeqSC.}]{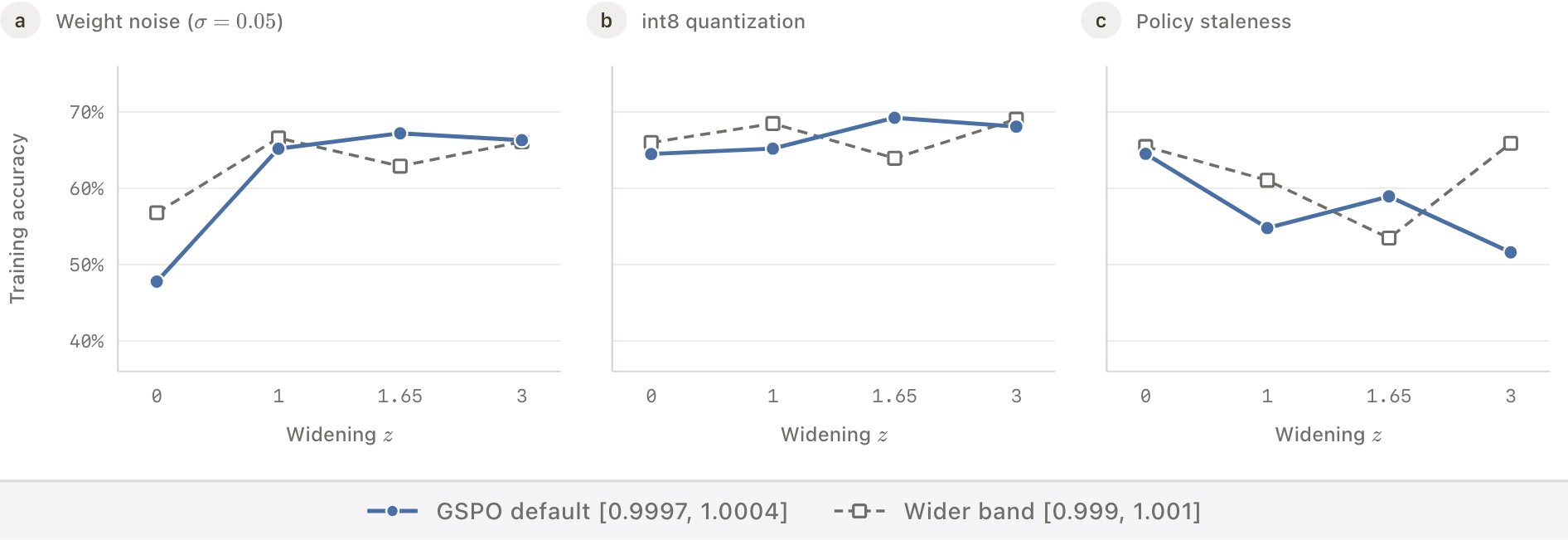}
\caption{\textbf{Prefix band widening (\(z = 1\)) prevents premature stopping in GSPO + SeqSC.} Mean final training accuracy of GSPO + SeqSC on Qwen3-0.6B across prefix-widening \(z\) and base bands under \(\sigma = 0.05\) weight noise \textbf{(a)}, int8 quantization \textbf{(b)}, and policy staleness \textbf{(c)}.}\label{fig-grid}
\end{figure}
  
\subsection{Component Ablations of TOPR + SeqSC and Seq-TIS + SeqSC}\label{sec-steps_ablation}

For clipping-based base methods (\(a = 1\)), holding tokens after \(\tau\) via stop-and-clip and bounding single-token shifts via per-token TIS clipping drive accuracy and stability across scales (\hyperref[tab-steps_ablation]{Table~11}). In TOPR, because the negative-rollout upper bound \(c = 1\) equals the initial value \(M_0 = 1\), 77 to 89\% of negative rollouts in the tabular MDP (45 to 61\% at \(t = 1\), masking 68 to 80\% of negative tokens under stop-and-mask) and 85 to 98\% on Qwen3 (49 to 84\% at \(t = 1\)) cross the bound early. Stop-and-clip preserves unit mean negative token weight (0.96 to 1.00) and outperforms stop-and-mask across every noise and quantization column (67.0\%, 82.2\%, and 54.6\% vs. 62.5\%, 75.1\%, and 51.9\%). Adding per-token TIS clipping (\(\min(r_t, 2)\)) eliminates collapses under policy staleness (75.8\% at 0.6B and 85.9\% across 4B and 8B) at a small cost under dense noise and quantization (1.9 points at 0.6B and 1.6 points across 4B and 8B), whereas omitting per-token clipping remains stronger on 30B (54.6\% vs. 52.2\%).

In Seq-TIS (\(c = 2\), reached by 35 to 45\% of negative and 24 to 48\% of positive rollouts), stop-and-clip improves accuracy over both Seq-TIS + SC and stop-and-mask across 4B, 8B, and 30B. Composing with per-token TIS clipping reduces collapse rates under noise and quantization from 17\% to 4.0\% at 0.6B and from 7.5\% to 2.5\% at 30B, while reaching 79.1\% under noise and quantization and 85.5\% under policy staleness with zero collapses across 4B and 8B. Using stop-and-mask on negative rollouts (masking 24 to 44\% of negative tokens) yields the strongest Seq-TIS accuracy at 0.6B and 30B (63.8\% and 53.2\% under noise and quantization; 71.1\% under 0.6B staleness).

\begin{table}[t]
\caption{\textbf{Stop-and-clip and per-token clipping drive SeqSC accuracy and stability on TOPR and Seq-TIS.} Group-averaged median final evaluation accuracy (\%, with pooled collapse rate in parentheses) under noise and quantization (top) and dense-model policy staleness (bottom); blue marks each model's active configuration in \hyperref[tab-grid]{Table~5}, and bold marks the highest accuracy in each method group.}\label{tab-steps_ablation}
\centering
\begin{tabular}{llll}
\toprule
\lxBeginTableHead
\lxTableColumnHead \textbf{Noise and quantization} & \lxTableColumnHead \textbf{0.6B} & \lxTableColumnHead \textbf{4B \& 8B} & \lxTableColumnHead \textbf{30B} \\
\lxEndTableHead
\midrule
TOPR + SC & 58.5 (4.0\%) & 76.9 (1.7\%) & 52.5 (0\%) \\
TOPR + SeqSC (stop-and-mask) & 62.5 (0\%) & 75.1 (1.7\%) & 51.9 (0\%) \\
TOPR + SeqSC (stop-and-clip) & \textbf{67.0 (4.7\%)} & \textbf{82.2 (0\%)} & \textbf{54.6 (0\%)} \\
TOPR + SeqSC (stop-and-clip) + TIS & 65.1 (4.0\%) & 80.6 (0\%) & 52.2 (0\%) \\
\midrule
Seq-TIS + SC & 42.2 (6.0\%) & 63.1 (0\%) & 46.5 (0\%) \\
Seq-TIS + SeqSC (stop-and-mask) & 48.6 (10\%) & 66.6 (0\%) & 48.1 (0\%) \\
Seq-TIS + SeqSC (stop-and-clip) & 48.4 (17\%) & \textbf{80.8 (1.7\%)} & 52.3 (7.5\%) \\
Seq-TIS + SeqSC (stop-and-clip) + TIS & 63.0 (4.0\%) & 79.1 (0\%) & 52.9 (2.5\%) \\
Seq-TIS + SeqSC (clip on \(A \ge 0\), mask on \(A < 0\)) + TIS & \textbf{63.8 (6.0\%)} & 76.5 (0\%) & \textbf{53.2 (0\%)} \\
\bottomrule
\end{tabular}
\begin{tabular}{lll}
\toprule
\lxBeginTableHead
\lxTableColumnHead \textbf{Policy staleness} & \lxTableColumnHead \textbf{0.6B} & \lxTableColumnHead \textbf{4B \& 8B} \\
\lxEndTableHead
\midrule
TOPR + SC & 40.6 (5.0\%) & 80.3 (0\%) \\
TOPR + SeqSC (stop-and-mask) & 45.2 (15\%) & 80.9 (5.0\%) \\
TOPR + SeqSC (stop-and-clip) + TIS & \textbf{75.8 (0\%)} & \textbf{85.9 (0\%)} \\
\midrule
Seq-TIS + SC & 59.3 (0\%) & 80.0 (0\%) \\
Seq-TIS + SeqSC (stop-and-mask) & 62.5 (5.0\%) & 80.4 (0\%) \\
Seq-TIS + SeqSC (stop-and-clip) + TIS & 69.3 (0\%) & \textbf{85.5 (0\%)} \\
Seq-TIS + SeqSC (clip on \(A \ge 0\), mask on \(A < 0\)) + TIS & \textbf{71.1 (0\%)} & 82.6 (0\%) \\
\bottomrule
\end{tabular}
\end{table}
    
\section{Related Work}\label{sec-related}

This appendix surveys related work on training-inference mismatch, sequence-level RL, and sequential importance ratios and baselines expanding \hyperref[sec-intro]{Sections~1} and~\hyperref[sec-background]{2}.

\textbf{Training-inference mismatch and token-level corrections.} Differences between rollout generation and gradient evaluation arise across modern LLM RL systems from kernel non-determinism~(\hyperlink{ref-speed_kills_stability}{Liu et~al., 2025a}; \hyperlink{ref-thinky_nondeterminism}{He \& Thinking Machines Lab, 2025}; \hyperlink{ref-flashinfer_sentinel}{FlashInfer contributors, 2026}), low-precision weights and KV caches~(\hyperlink{ref-flashrl}{Liu et~al., 2025b}; \hyperlink{ref-fp8_rl}{Qiu et~al., 2026}; \hyperlink{ref-jet_rl}{Xi et~al., 2026}), numerical precision~(\hyperlink{ref-fp16_rl}{Qi et~al., 2025}), MoE routing differences~(\hyperlink{ref-r3}{Ma et~al., 2026}), and asynchronous pipelines~(\hyperlink{ref-areal}{Fu et~al., 2025}; \hyperlink{ref-pipelineRL}{Piché et~al., 2025}; \hyperlink{ref-single_rollout}{Hou et~al., 2026}). Token-level importance-sampling remedies clip or mask per-token ratios~(\hyperlink{ref-ppo}{Schulman et~al., 2017}; \hyperlink{ref-dapo}{Yu et~al., 2025}; \hyperlink{ref-tis}{Yao et~al., 2025}; \hyperlink{ref-cispo}{MiniMax, 2025}; \hyperlink{ref-icepop}{Ling Team, 2025}; \hyperlink{ref-dppo}{Qi et~al., 2026}; \hyperlink{ref-alp}{Ye et~al., 2026}), which leaves truncation bias that compounds over training~(\hyperlink{ref-probing}{Dong et~al., 2026}; \hyperlink{ref-mai_1}{Microsoft AI Team, 2026}). \hyperlink{ref-score_centering}{Marek \& Ryabinin (2026}) instead cancel drift additively by subtracting the expected score under the sampler at each token; SeqSC generalizes exact score centering to sequence-level RL methods~(\hyperlink{ref-gspo}{Zheng et~al., 2025b}; \hyperlink{ref-topr}{Le~Roux et~al., 2025}).

\textbf{MoE routing divergence and sequence-level RL.} In mixture-of-experts models, small numerical differences can route tokens to different experts during inference and training, widening the mismatch and collapsing training~(\hyperlink{ref-r3}{Ma et~al., 2026}; \hyperlink{ref-deepseek_v32}{DeepSeek-AI, 2025}; \hyperlink{ref-vexact}{Zhong et~al., 2026}). System-level approaches replay recorded expert routing assignments during training~(\hyperlink{ref-r3}{Ma et~al., 2026}; \hyperlink{ref-deepseek_v32}{DeepSeek-AI, 2025}; \hyperlink{ref-gspo}{Zheng et~al., 2025b}), which adds communication and memory overhead and alters the training objective~(\hyperlink{ref-gspo}{Zheng et~al., 2025b};\hyperlink{ref-stabilizing_rl}{a}), while numerical-alignment approaches match kernels and precision across engines~(\hyperlink{ref-cispo}{MiniMax, 2025}; \hyperlink{ref-scaleRL}{Khatri et~al., 2026}; \hyperlink{ref-thinky_nondeterminism}{He \& Thinking Machines Lab, 2025}; \hyperlink{ref-fp16_rl}{Qi et~al., 2025}). Algorithmic approaches instead weight responses at the sequence level: GSPO filters rollouts using geometric-mean ratios~(\hyperlink{ref-gspo}{Zheng et~al., 2025b}), TOPR clips sequence ratios on negative rollouts~(\hyperlink{ref-topr}{Le~Roux et~al., 2025}), SAPO replaces hard bounds with smooth gates~(\hyperlink{ref-sapo}{Gao et~al., 2025}), GMPO optimizes a geometric-mean token objective~(\hyperlink{ref-gmpo}{Zhao et~al., 2026}), and DeepSeek-V3.2 masks off-policy negative rollouts~(\hyperlink{ref-deepseek_v32}{DeepSeek-AI, 2025}), alongside analyses of sequence truncation and rejection~(\hyperlink{ref-speed_kills_stability}{Liu et~al., 2025a}; \hyperlink{ref-trm}{Li et~al., 2026}; \hyperlink{ref-vexact}{Zhong et~al., 2026}). Prior rollout-correction implementations restricted score centering to token-level weights~(\hyperlink{ref-score_centering}{Marek \& Ryabinin, 2026}; \hyperlink{ref-verl_rollout_correction}{verl contributors, 2026}), whereas enforcing sequence bounds via optional stopping also retains prefix tokens before \(\tau\) that whole-rollout rejection discards~(\hyperlink{ref-sapo}{Gao et~al., 2025}).

\textbf{Sequential importance ratios, optional stopping, and baselines.} Classical off-policy RL controls products of step ratios through per-decision importance sampling~(\hyperlink{ref-precup_traces}{Precup et~al., 2000}), Retrace~(\hyperlink{ref-retrace}{Munos et~al., 2016}), and V-trace~(\hyperlink{ref-impala}{Espeholt et~al., 2018}), trading variance for truncation bias~(\hyperlink{ref-ionides}{Ionides, 2008}). Whereas Retrace and V-trace cap each step factor at a constant and turn the product into a supermartingale, SeqSC normalizes step factors to mean one and halts updates at a stopping time, drawing on sequential analysis~(\hyperlink{ref-wald_sprt}{Wald, 1945}) and anytime-valid martingale inference~(\hyperlink{ref-safe_anytime}{Ramdas et~al., 2023}) so optional stopping~(\hyperlink{ref-williams_martingales}{Williams, 1991}) keeps prefix expectations in closed form. From a variance-reduction perspective, the drift covariance in \hyperref[eq-residual]{Equation~(4)} is the sequence-level counterpart of the bias introduced by action-dependent control variates in policy-gradient estimation~(\hyperlink{ref-mirage_baselines}{Tucker et~al., 2018}; \hyperlink{ref-greensmith}{Greensmith et~al., 2004}; \hyperlink{ref-bbvi}{Ranganath et~al., 2014}). Concurrent work by \hyperlink{ref-baselines_sc}{Han \& Hu (2026}) frames policy gradients under regularized importance ratios as reward-score covariances, showing that token-level regularization requires prefix score centering even with a group-mean reward baseline whereas the unconditional mean of a post-hoc sequence-level weighted score is intractable. For reward-independent post-hoc sequence bounds, they further note that subtracting a single prompt-level expected weighted score cancels algebraically against a group-mean reward baseline. SeqSC instead enforces sequence bounds via optional stopping and subtracts the prefix-conditional expected weighted score in closed form at every prefix, which removes prefix-level drift across trajectories (\hyperref[thm-exact]{Theorem~1} and~\hyperref[cor-signal]{Corollary~1}) and handles the advantage-sign-dependent bounds of GSPO and TOPR, whose sign-dependent expected weighted scores do not cancel against a prompt-level reward baseline.

\else
\includepdf[pages=-,noautoscale=true,scale=1,offset=0 0]{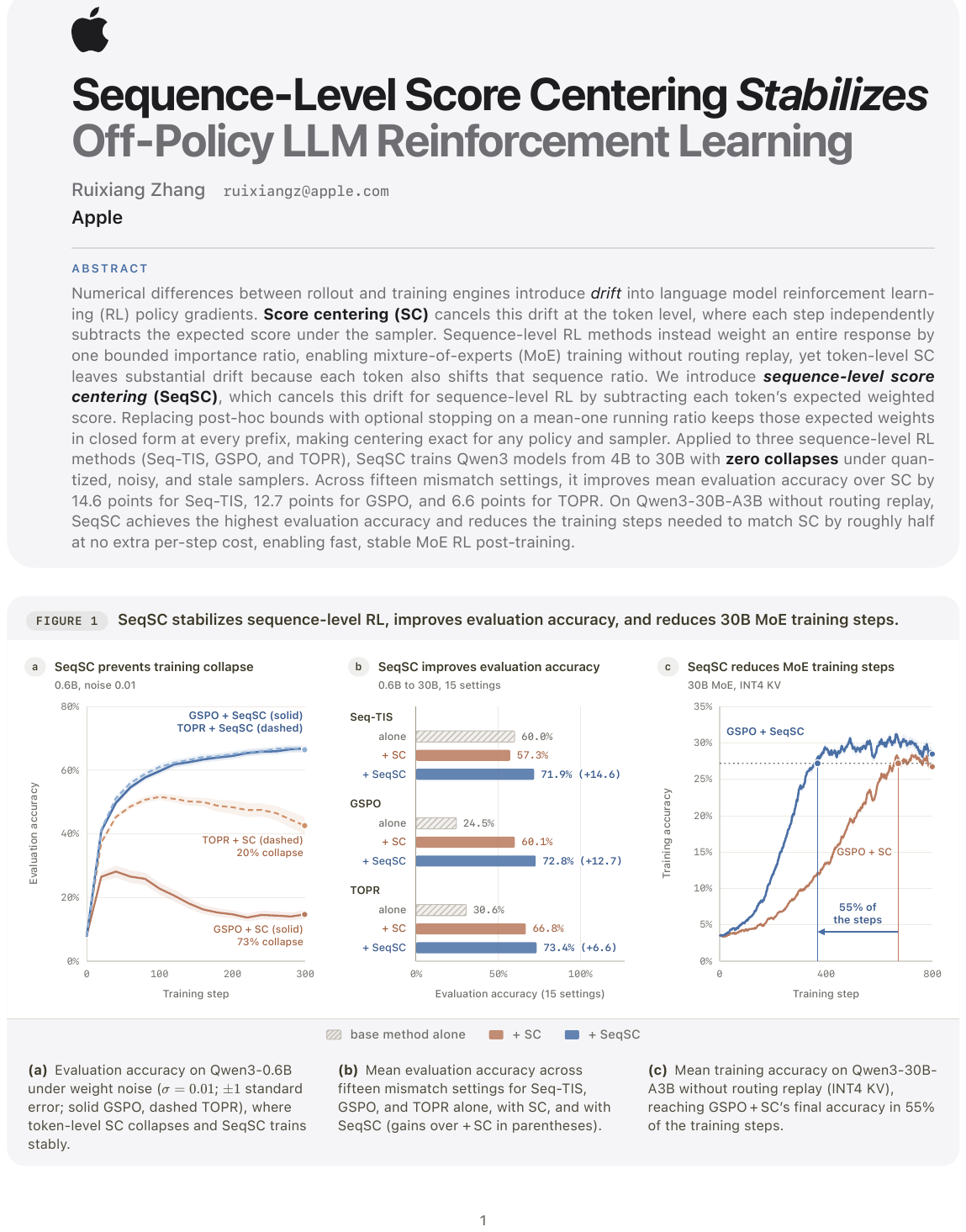}
\bookmark[page=1,level=0]{Sequence-Level Score Centering Stabilizes Off-Policy LLM Reinforcement Learning}
\bookmark[page=1,level=1]{Abstract}
\bookmark[page=2,level=1]{1 Introduction}
\bookmark[page=3,level=1]{2 Preliminaries}
\bookmark[page=3,level=2]{2.1 Policy Gradient Drift and Score Centering}
\bookmark[page=3,level=2]{2.2 Token-Level and Sequence-Level Methods}
\bookmark[page=4,level=1]{3 Why Sequence-Level Weights Break Score Centering}
\bookmark[page=5,level=1]{4 Sequence-Level Score Centering}
\bookmark[page=5,level=2]{4.1 Optional Stopping on Running Ratios}
\bookmark[page=6,level=2]{4.2 Exactness Guarantee}
\bookmark[page=7,level=2]{4.3 Applying SeqSC to Sequence-Level RL Methods}
\bookmark[page=7,level=2]{4.4 Practical Implementation}
\bookmark[page=8,level=1]{5 Experiments}
\bookmark[page=9,level=2]{5.1 Experimental Setup}
\bookmark[page=9,level=2]{5.2 Training Stability Under Mismatch}
\bookmark[page=10,level=2]{5.3 Evaluation Accuracy Across Models and Samplers}
\bookmark[page=11,level=2]{5.4 Mixture-of-Experts Training Without Routing Replay}
\bookmark[page=13,level=1]{6 How and Why SeqSC Works}
\bookmark[page=13,level=2]{6.1 SeqSC Keeps Negative Rollouts and Sequence Weights Active}
\bookmark[page=14,level=2]{6.2 Optional Stopping Prevents Collapse and Exact Centering Removes Drift}
\bookmark[page=15,level=2]{6.3 Prefix Widening Prevents Premature Stopping and Token Clipping Curbs Staleness}
\bookmark[page=15,level=1]{7 Conclusion}
\bookmark[page=16,level=1]{References}
\bookmark[page=18,level=1]{A Formal Proofs and Exact Tabular Drift}
\bookmark[page=18,level=2]{A.1 Token-Level SC Drift on Sequence-Level Weights}
\bookmark[page=18,level=2]{A.2 Exactness of SeqSC and Special Cases}
\bookmark[page=21,level=2]{A.3 Exact Drift in a Tabular MDP}
\bookmark[page=21,level=1]{B Method Configurations and Implementation}
\bookmark[page=21,level=2]{B.1 Prefix Calibration and Complete Method Comparison}
\bookmark[page=23,level=2]{B.2 Top-k Approximation and Computational Overhead}
\bookmark[page=23,level=2]{B.3 Surrogate Loss and Reference Implementation}
\bookmark[page=25,level=1]{C Experimental Setup and Protocol}
\bookmark[page=26,level=2]{C.1 Training Setup}
\bookmark[page=26,level=2]{C.2 Mismatch Settings and Evaluation Protocol}
\bookmark[page=26,level=2]{C.3 Method Configurations and Hyperparameters}
\bookmark[page=27,level=1]{D Complete Experimental Results}
\bookmark[page=27,level=2]{D.1 Per-Setting Collapse Rates}
\bookmark[page=27,level=2]{D.2 Paired Statistical Comparisons}
\bookmark[page=29,level=2]{D.3 Evaluation Accuracy Curves Across Settings}
\bookmark[page=29,level=1]{E Extended Analysis and Ablations}
\bookmark[page=30,level=2]{E.1 Complementary Roles of Stopping and Centering}
\bookmark[page=30,level=2]{E.2 Prefix Band Widening and Robustness of GSPO + SeqSC}
\bookmark[page=30,level=2]{E.3 Component Ablations of TOPR + SeqSC and Seq-TIS + SeqSC}
\bookmark[page=32,level=1]{F Related Work}

\clearpage
\ifprintbib\newgeometry{margin=20mm}\else\dropshipouttrue\fi
\nocite{*}
\bibliographystyle{plainnat}
\bibliography{seqsc}
\fi
\end{document}